\documentclass[letterpaper]{article} 
\usepackage[preprint]{aaai2027}
\usepackage[hyphens]{url}  
\usepackage{graphicx} 
\usepackage{natbib}  
\usepackage{caption} 
\usepackage{subcaption}
\usepackage{amsmath}
\usepackage{enumitem}
\usepackage{amssymb}
\usepackage{multirow}

\usepackage{algorithm}
\usepackage{algorithmic}

\usepackage{newfloat}
\usepackage{listings}
\DeclareCaptionStyle{ruled}{labelfont=normalfont,labelsep=colon,strut=off} 
\floatstyle{ruled}
\newfloat{listing}{tb}{lst}{}
\floatname{listing}{Listing}

\usepackage{booktabs}

\title{\textsc{PrimAsm}: A Benchmark and Learning Framework for Primitive Geometric Constraint Prediction in CAD Assembly}
\author{
    Zhen Xia\textsuperscript{\rm 1},
    Shuai Zhao\textsuperscript{\rm 1}\corresponding,
    Chenyang Du\textsuperscript{\rm 1},
    Lin Luo\textsuperscript{\rm 1},
    Zhaorui Xiang\textsuperscript{\rm 1},
    Ziyue Zhu\textsuperscript{\rm 1},
    Yuli Chen\textsuperscript{\rm 2}
}
\affiliations{
    \textsuperscript{\rm 1}State Key Laboratory of Networking and Switching Technology,\\
    Beijing University of Posts and Telecommunications, Beijing, 100876, China\\
    \textsuperscript{\rm 2}Laboratory of Data Science and Information Studies,\\
    Beijing Information Science and Technology University, Beijing, 102206, China\\
    \{zhenxia41, zhaoshuaiby, duchenyang, luolin, xiangzhaorui2022, zyzhu\}@bupt.edu.cn,\\
    chenyuli@bistu.edu.cn
}

\begin{document}

\maketitle

\begin{abstract}
In parametric CAD, assembly intent is specified through \emph{primitive geometric constraints}, such as \emph{coincident} and \emph{concentric} relations between boundary-representation (B-Rep) entities.
Existing learning-based assembly methods predict either global part poses or joint or mate labels, rather than primitive relations between specific B-Rep entities used by geometric constraint solvers.
We introduce \emph{primitive geometric constraint prediction}, a structured task that takes two B-Rep parts in their local coordinate systems, without access to their assembled relative pose, and predicts a set of typed cross-part face-pair constraints with associated alignment attributes.
We construct \textsc{PrimAsm}, a large-scale benchmark comprising 884K CAD part instances exported to STEP and 1.8M native, designer-authored inter-part constraints across seven primitive types.
We further propose \textsc{GeCoNet}, which combines a topology-aware B-Rep encoder, a learned type-agnostic Top-$K$ face proposal, and a type-aware relational decoder to predict constraint types and associated alignment attributes for candidate cross-part face pairs.
On the face-level evaluation track of \textsc{PrimAsm}, \textsc{GeCoNet} with AAGNet achieves 73.02\% recall and 54.48\% CoverAcc.
At inference, \textsc{GeCoNet} is nearly unaffected by independent rotations of the input parts and degrades only modestly under additional random translations, without retraining or fine-tuning.
\end{abstract}


\section{Introduction}
\label{sec:intro}
\begin{figure}
	\centering
	\includegraphics[width=\columnwidth]{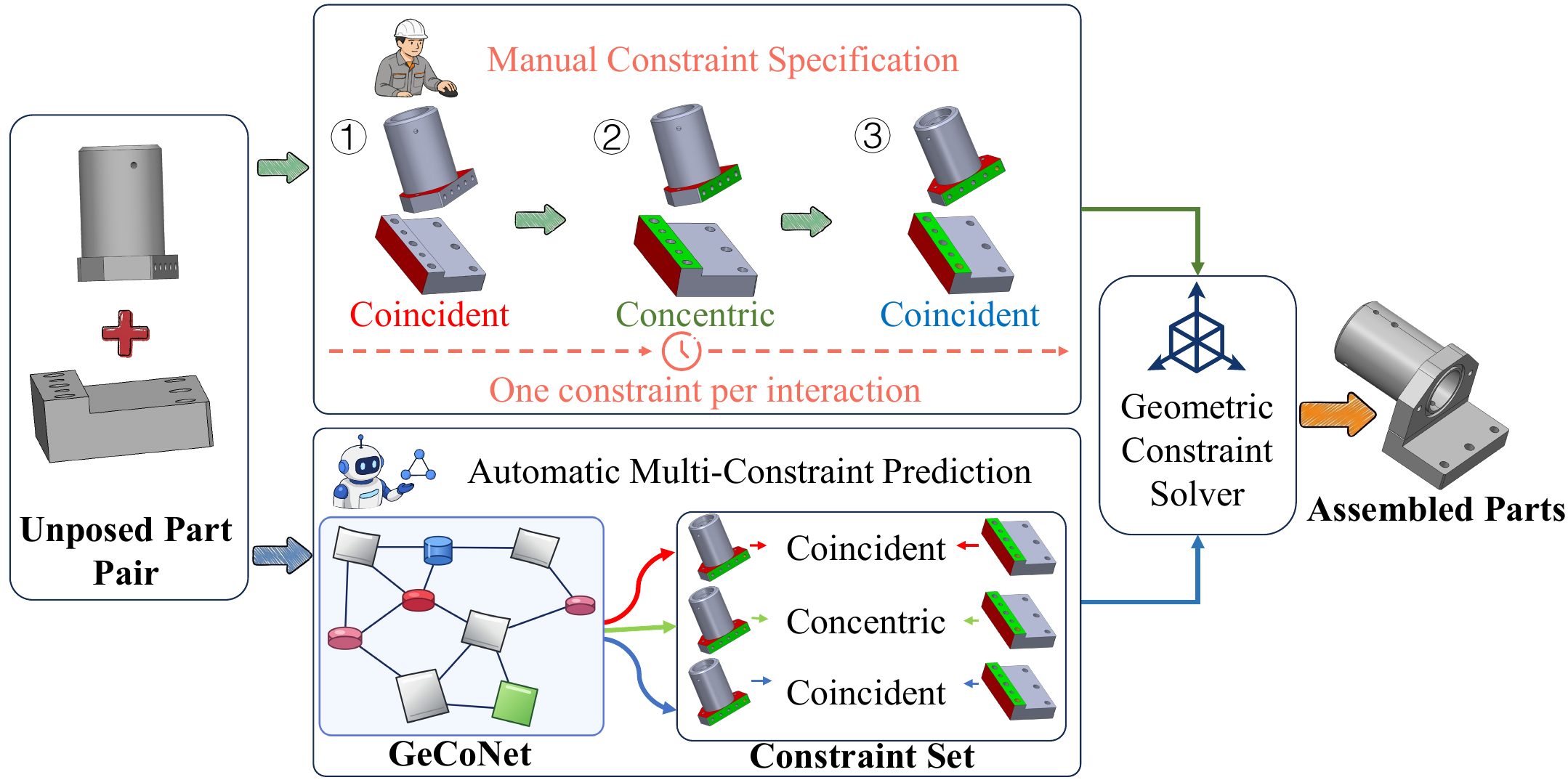}
	\caption{\textbf{Manual versus automatic constraint specification.}
		Engineers add each constraint, whereas \textsc{GeCoNet} predicts a constraint set from an unposed part pair in one pass.
	}
	\label{fig:intro}
\end{figure}

Computer-aided design (CAD) underpins the development of modern mechanical parts and products.
Assembly modeling specifies how individual parts are constrained together and accounts for roughly one-third of the CAD design workflow~\cite{Jones2021AutoMate}.
In parametric CAD systems, part geometry is typically represented as a boundary representation (B-Rep), which encodes faces, edges, and vertices together with their topology and analytic geometry~\cite{Jayaraman2021UvNet,Heidari2025Geometric,Xu2025AutoBrep}.
Rather than specifying absolute part poses, engineers assemble parts by defining primitive geometric constraints, such as \emph{coincident}, \emph{concentric}, and \emph{parallel} relations between B-Rep entities.
The downstream geometric constraint solver (GCS) takes these declared constraints as input and computes a consistent spatial configuration of the parts~\cite{zou2022review}, enabling a declarative assembly workflow driven by symbolic relations rather than prescribed numerical poses~\cite{Willis2022Joinable,Jones2021AutoMate}.
As illustrated in Figure~\ref{fig:intro}, industrial CAD relies on a constraint-driven workflow in which engineers specify constraints one at a time, whereas our framework predicts a ranked set of candidate constraints from an unposed part pair in a single pass.

In recent years, there has been growing interest in applying deep learning to assembly tasks.
Most existing methods fall into two lines according to their prediction targets.
The first line represents rigid parts as point clouds and predicts per-part poses in $\mathrm{SE}(3)$ using graph neural networks~\cite{Huang2020Generative,Du2024Generative}, transformers~\cite{Xu2025SPAFormer}, or diffusion models~\cite{Scarpellini2024DiffAssemble,Wang2025Puzzlefusion,Li2025GARF}.
Large-scale benchmarks provide ground-truth part arrangements for training and evaluation~\cite{Mo2019PartNet,Silvia2022Breaking}.
The second line operates directly on parametric CAD B-Reps and predicts a single joint or mate label, such as \emph{revolute}, for each part pair, together with its realizing face pair~\cite{Jones2021AutoMate,Willis2022Joinable,Vergez2024Interface,Vergez2025MultiPart}.
Recent LLM-based methods instead address instruction-level assembly planning~\cite{Chen2026CADMate}, which is complementary to but distinct from predicting primitive constraints between B-Rep entities.
However, none of these methods predicts a set of primitive geometric constraints that a downstream solver consumes as input.

The two geometric prediction lines remain insufficient for primitive constraint prediction, but for different reasons.
The first line predicts only a pose in $\mathrm{SE}(3)$ for each part, specifying a numerical arrangement without recovering the symbolic inter-part relations used as input by a geometric constraint solver.
The second line assigns a single joint or mate label to each part pair, rather than predicting the set of typed face-pair constraints that may coexist between the two parts.
As a result, neither output provides the entity-level constraint specification that a GCS requires as input.

Motivated by this gap, we formalize \emph{primitive geometric constraint prediction} as a structured set prediction task over pairs of unposed B-Rep parts.
For each part pair, the model predicts a set of constraint instances, each comprising a constraint type, a cross-part B-Rep face pair, and an associated alignment attribute.
To support this task, we construct \textsc{PrimAsm}, a large-scale benchmark comprising 884K CAD part instances and 1.8M native, designer-authored inter-part constraints spanning seven primitive types, from which we derive the face-level evaluation track.
We further propose \textsc{GeCoNet}, which combines topology-aware B-Rep encoding, learned type-agnostic Top-$K$ face proposal, and type-aware relational decoding to predict typed face-pair constraints and their alignment attributes.
The predicted candidates are serialized as solver tuples, from which a geometrically consistent subset is selected and passed to a downstream GCS for assembly.

Our main contributions are summarized as follows:
\begin{itemize}
	\item \textbf{Task.}
	We formalize primitive geometric constraint prediction as a structured set prediction task over pairs of unposed B-Rep parts, where each output constraint specifies a type, a cross-part face pair, and an alignment attribute.
	\item \textbf{Dataset.}
	We construct \textsc{PrimAsm}, a large-scale benchmark comprising 884K CAD part instances and 1.8M native, designer-authored inter-part constraints across seven primitive types, with referenced B-Rep entities and alignment states preserved from source assemblies, together with a face-level evaluation protocol and metrics.
	\item \textbf{Method.}
	We propose \textsc{GeCoNet}, which combines topology-aware B-Rep encoder, type-agnostic Top-$K$ proposal, and type-aware relational decoder to predict sets of typed face-pair constraints with alignment attributes.
\end{itemize}

\section{Related Work}
\label{sec:rela}

\subsection{3D Shape Assembly}
\label{subsec:3D}
3D shape assembly seeks to recover or generate part arrangements, typically using point clouds or meshes rather than native CAD representations~\cite{chaudhuri2011probabilistic}.
Recent methods infer part arrangements using graph neural networks~\cite{Huang2020Generative,Li2024Category,Du2024Generative}, transformers~\cite{Xu2025SPAFormer,Zhang2022Part}, or diffusion models~\cite{Scarpellini2024DiffAssemble,Chen2025PartGen,Lei2023NAP}.
Related work addresses self-supervised shape mating~\cite{Chen2022Neural}, fracture reassembly~\cite{Wang2025Puzzlefusion,Li2025GARF}, and instruction-guided part assembly~\cite{Zhao2025Assembler,Zhang2025Manual}.
Training and evaluation use canonically posed, part-segmented shapes~\cite{Mo2019PartNet}, synthetic fracture data~\cite{Silvia2022Breaking}, and real-world reassembly benchmarks~\cite{Tsesmelis2024Reassembling}.
These methods primarily predict part poses or assembled configurations, whereas our task predicts typed constraints on cross-part B-Rep face pairs together with their alignment attributes.

\subsection{CAD Part Assembly}
\label{subsec:CAD}
Learning-based CAD assembly uses B-Rep encoders combining topology with geometric attributes or surface samples~\cite{Jayaraman2021UvNet,Lambourne2021BrepNET,Colligan2022Hierarchical,Wu2024AAGNet,Zou2025Bringing,Kumar2026SLOT-GNN}.
Existing methods generally predict a joint or mate relation and associated B-Rep entities per part pair, rather than primitive-constraint sets~\cite{Jones2021AutoMate,Willis2022Joinable,Vergez2024Interface,Vergez2025MultiPart}.
Engineers instead express assembly intent through primitive constraints, such as \emph{coincident} planar faces and \emph{concentric} cylindrical faces.
For 2D sketches, SketchGraphs~\cite{Seff2020SketchGraphs} provides large-scale constraint graphs between sketch primitives, while Vitruvion~\cite{Seff2022Vitruvion} jointly generates sketch geometry and constraints.
Geometric constraint solvers compute configurations from specified constraints but do not infer them from part geometry~\cite{fu2015computational,Pan2016Approach,Hu2021Geometric,zou2022review}.
To our knowledge, large-scale 3D CAD assembly benchmarks focus on joint or mate annotations rather than native primitive constraints grounded on B-Rep entities, a gap addressed by \textsc{PrimAsm}.

\begin{figure}
	\centering
	\includegraphics[width=\columnwidth]{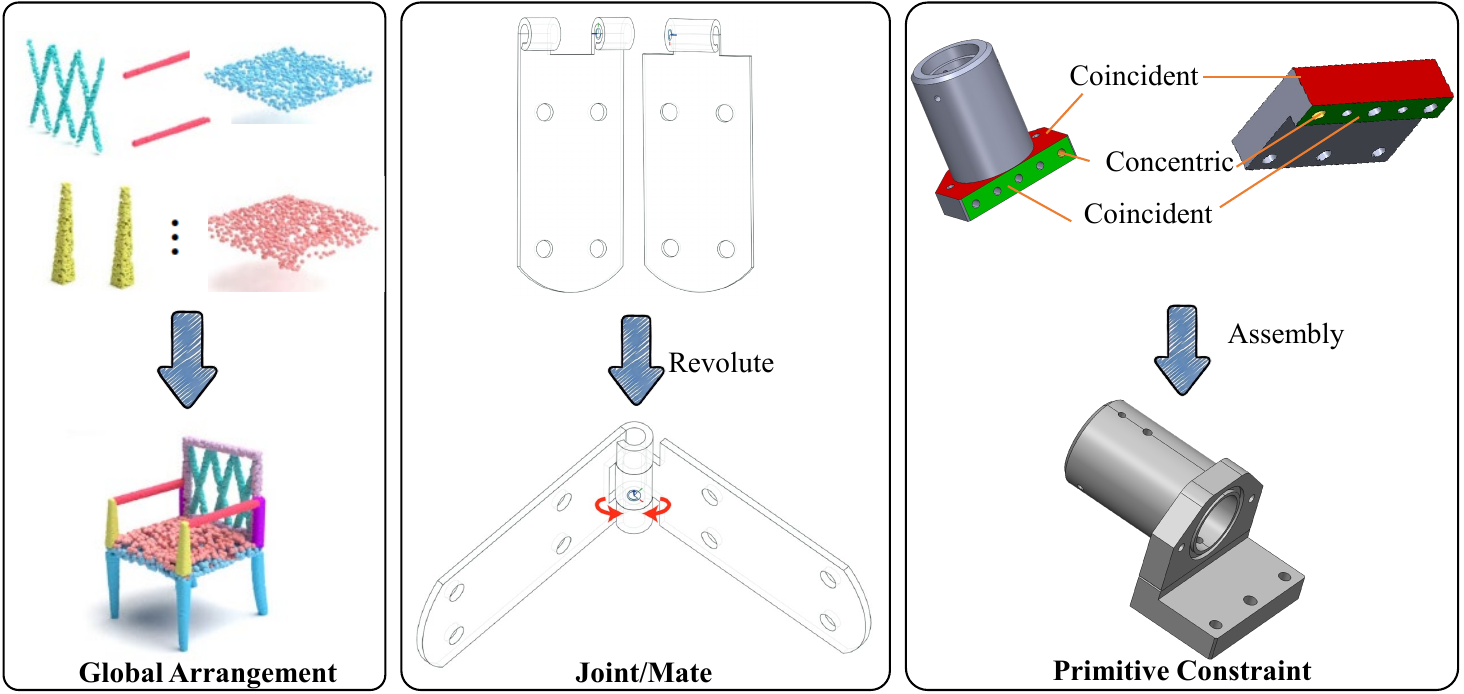}
	\caption{Prediction targets in assembly: from point-cloud arrangement~\cite{Du2024Generative}, to part-pair joints~\cite{Jones2021AutoMate}, to primitive constraints on B-Rep face pairs.}
	\label{fig:prediction-targets}
\end{figure}

\begin{figure*}[t]
	\centering
	\begin{subfigure}{0.13\linewidth}
		\centering
		\includegraphics[width=\linewidth]{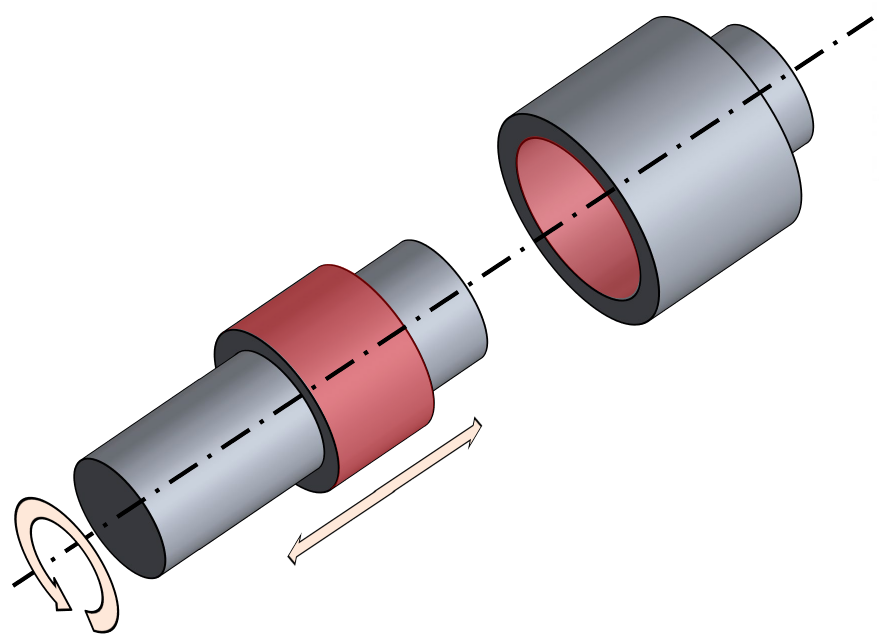}
		\caption{Concentric}
		\label{fig:concentric}
	\end{subfigure}
	\hfill
	\begin{subfigure}{0.13\linewidth}
		\centering
		\includegraphics[width=\linewidth]{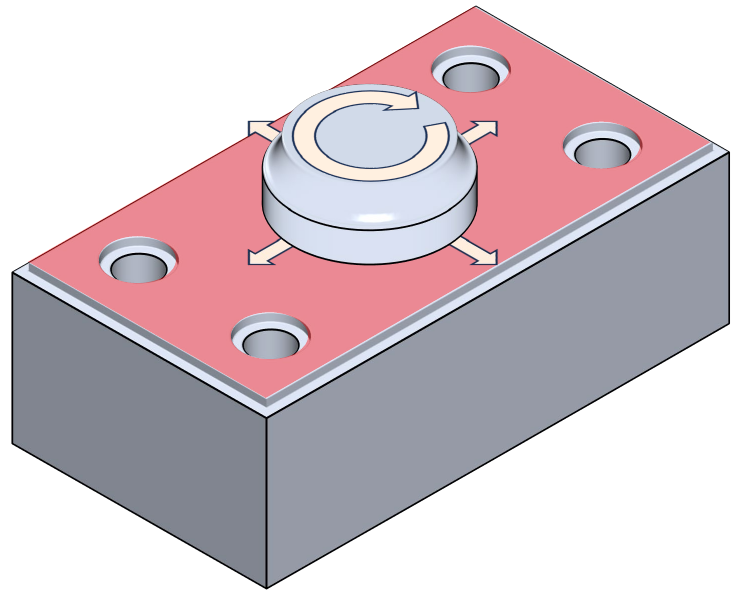}
		\caption{Coincident}
		\label{fig:coincident}
	\end{subfigure}
	\hfill
	\begin{subfigure}{0.13\linewidth}
		\centering
		\includegraphics[width=\linewidth]{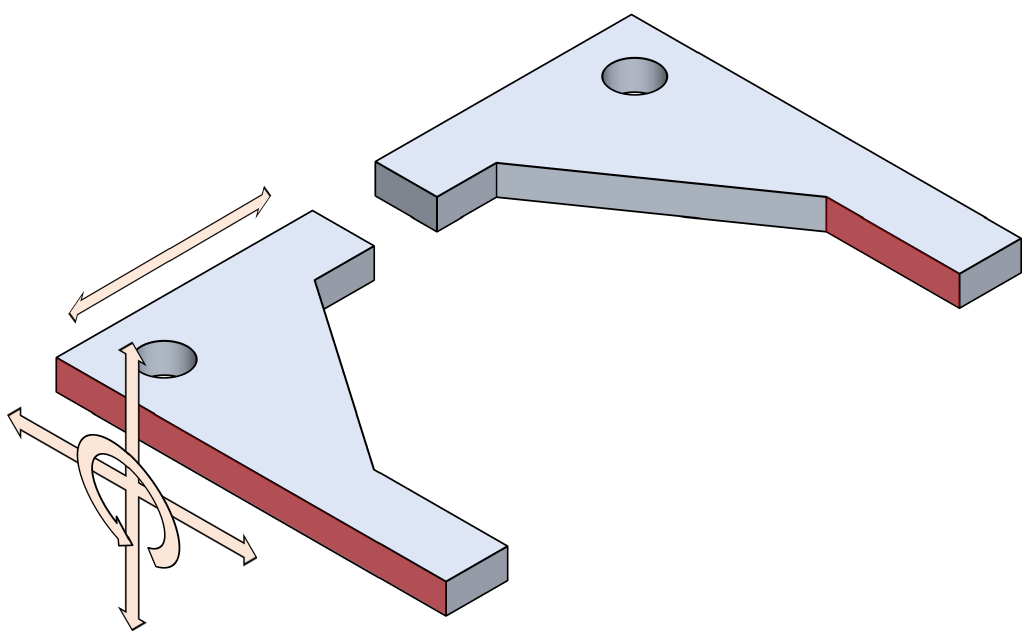}
		\caption{Parallel}
		\label{fig:parallel}
	\end{subfigure}
	\hfill
	\begin{subfigure}{0.13\linewidth}
		\centering
		\includegraphics[width=\linewidth]{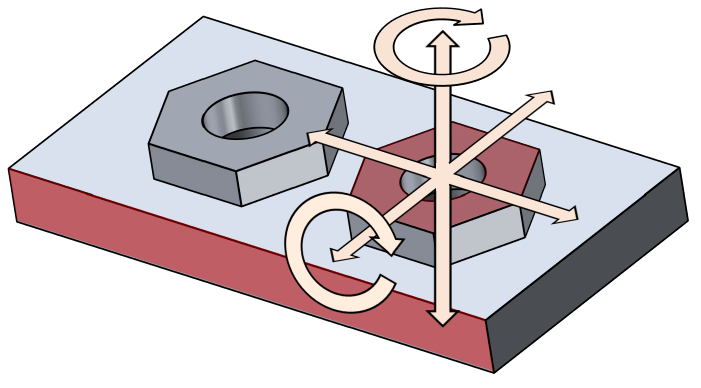}
		\caption{Perpendicular}
		\label{fig:perpendicular}
	\end{subfigure}
	\hfill
	\begin{subfigure}{0.13\linewidth}
		\centering
		\includegraphics[width=\linewidth]{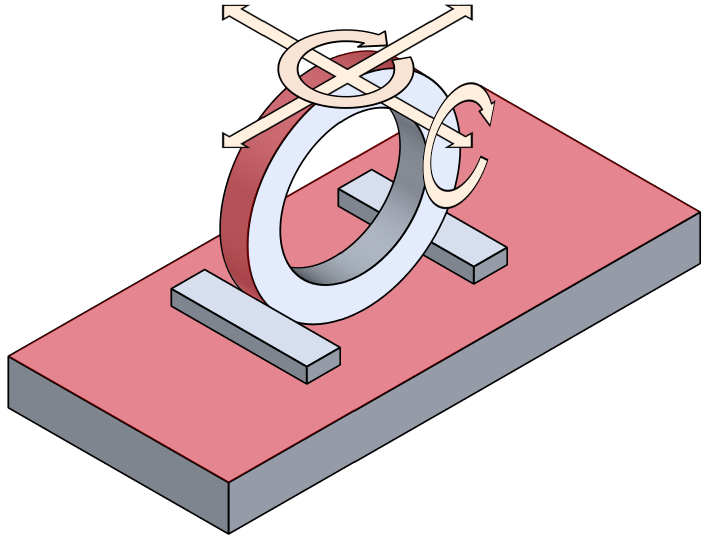}
		\caption{Tangent}
		\label{fig:tangent}
	\end{subfigure}
	\hfill
	\begin{subfigure}{0.13\linewidth}
		\centering
		\includegraphics[width=\linewidth]{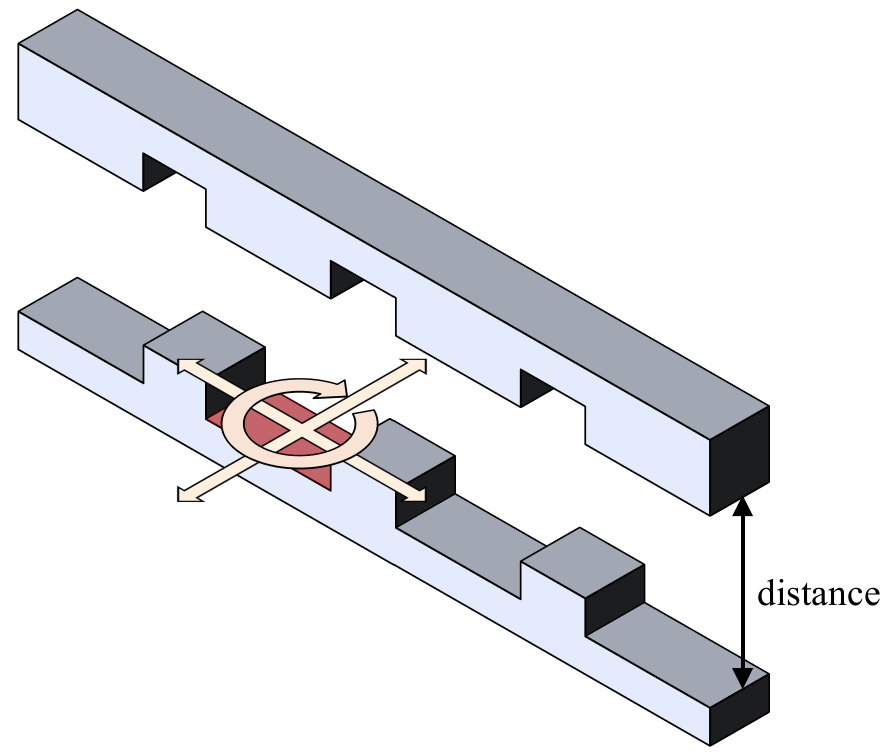}
		\caption{Distance}
		\label{fig:distance}
	\end{subfigure}
	\hfill
	\begin{subfigure}{0.13\linewidth}
		\centering
		\includegraphics[width=\linewidth]{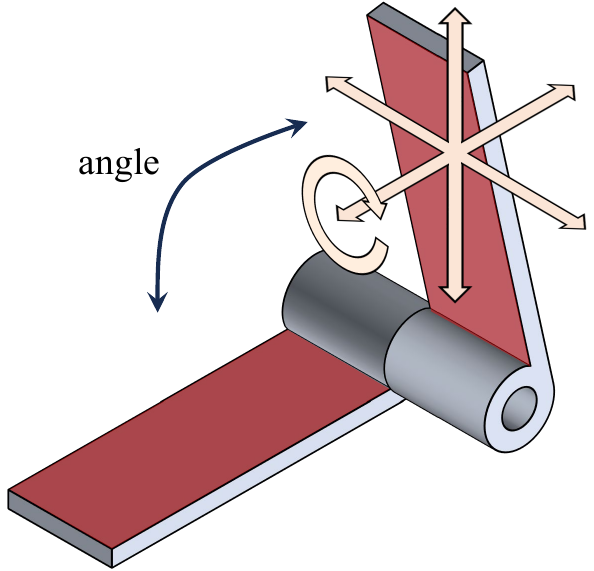}
		\caption{Angle}
		\label{fig:angle}
	\end{subfigure}
	\begin{subfigure}{0.49\textwidth}
		\centering
		\includegraphics[width=\linewidth]{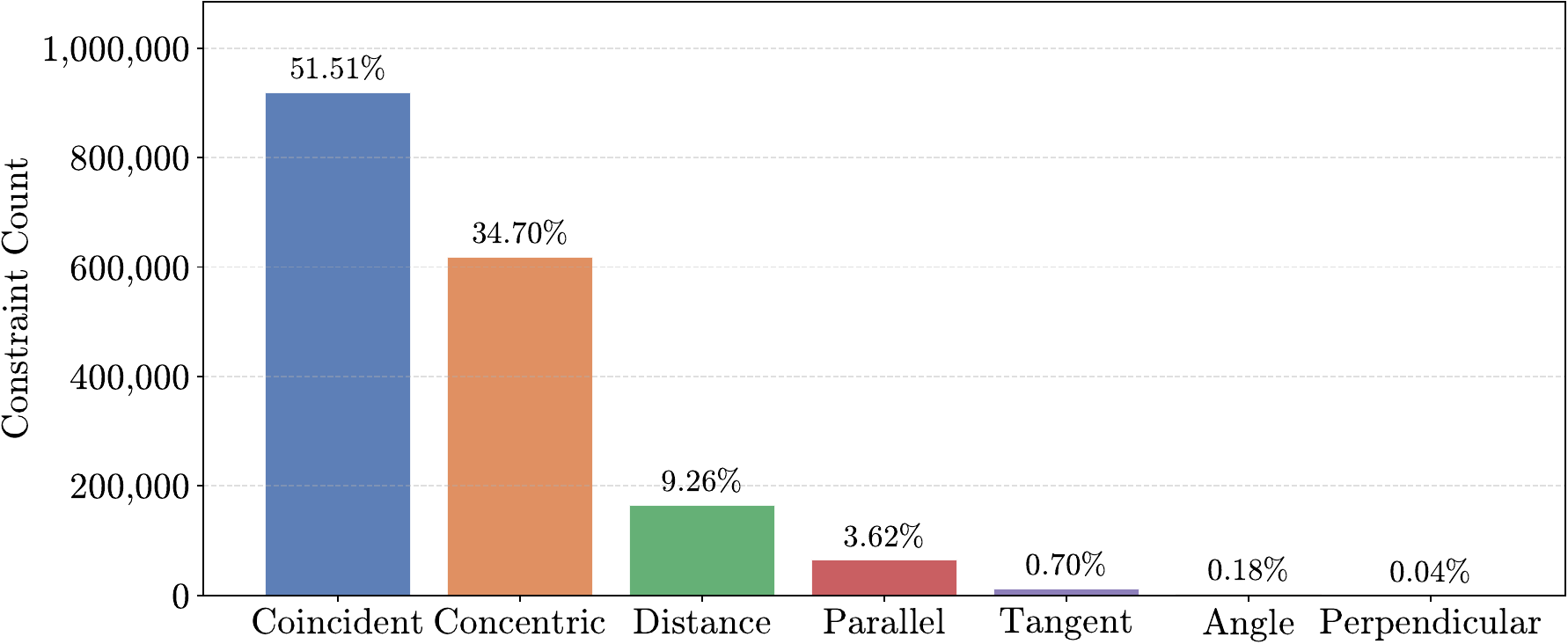}
		\caption{Constraint type distribution}
		\label{fig:stats_constraints}
	\end{subfigure}
	\hfill
	\begin{subfigure}{0.49\textwidth}
		\centering
		\includegraphics[width=\linewidth]{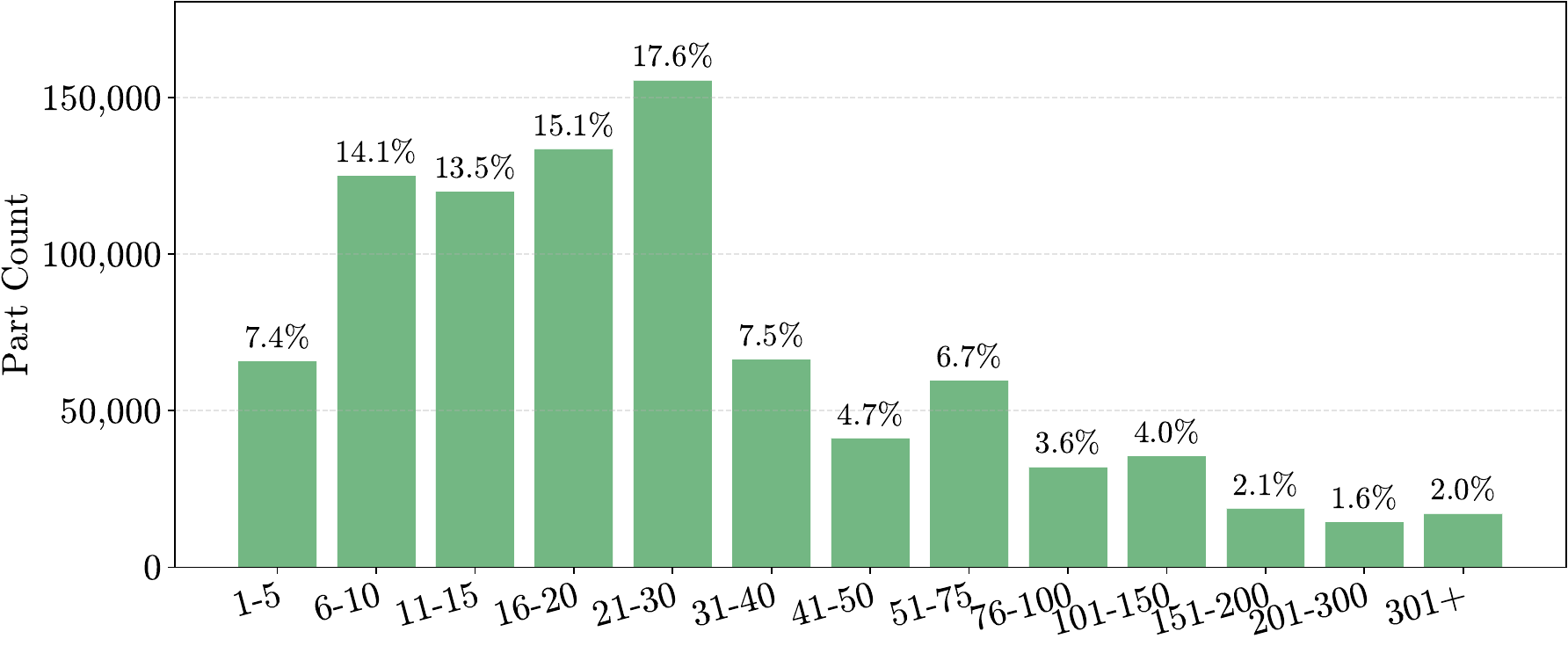}
		\caption{Face count distribution}
		\label{fig:stats_parts}
	\end{subfigure}
	\caption{Primitive geometric constraints and statistics of \textsc{PrimAsm}: (a)--(g) the seven constraint types with participating B-Rep faces highlighted, (h) the constraint-type distribution, and (i) the face-count distribution across parts in the benchmark.}
	\label{fig:stats_distribution}
\end{figure*}

\section{Primitive Geometric Constraint Prediction}

Figure~\ref{fig:prediction-targets} contrasts primitive geometric constraint prediction, which identifies constrained cross-part B-Rep face pairs and predicts their types and alignment attributes, with global part arrangement and joint/mate prediction.

\subsection{B-Rep and Assembly Formulation}
We consider a two-part assembly $\mathcal{P}=\{P_A,P_B\}$, where each part is represented by a B-Rep providing its faces, edges, vertices, and topological adjacency.
The complete \textsc{PrimAsm} annotations may reference B-Rep faces or edges, and the face-level task retains the 98.13\% face--face instances while excluding those involving at least one edge.
We denote the complete ordered B-Rep face set of each part $P_i$ by
\begin{equation}
	\label{eq:face-set}
	\mathcal{F}_i
	=
	\bigl\{
	f_{i,1},\;
	f_{i,2},\;
	\ldots,\;
	f_{i,|\mathcal{F}_i|}
	\bigr\},
	\quad
	i\in\{A,B\},
\end{equation}
where $|\mathcal{F}_i|\in\mathbb{N}_{>0}$ varies across parts.
The candidate space of cross-part face pairs is the full Cartesian product
\begin{equation}
	\label{eq:pair-space}
	\begin{aligned}
		\Omega
		&=
		\mathcal{F}_A\times\mathcal{F}_B
		\\
		&=
		\bigl\{\,
		(f_{A,u},f_{B,v})
		:
		1\leq u\leq|\mathcal{F}_A|,
		\;
		1\leq v\leq|\mathcal{F}_B|
		\,\bigr\}.
	\end{aligned}
\end{equation}

\subsection{Primitive Geometric Constraints}
The complete \textsc{PrimAsm} vocabulary $\mathcal{T}$ comprises seven types: \emph{concentric}, \emph{coincident}, \emph{parallel}, \emph{perpendicular}, \emph{tangent}, \emph{distance}, and \emph{angle}, shown in Figure~\ref{fig:stats_distribution}.
A primitive geometric constraint defines the exact geometric relationship that must hold between two faces from different parts, thereby eliminating a subset of their relative degrees of freedom.
Constraint types empirically favor specific entity-type combinations without being exclusive to one category.
\emph{Coincident}, \emph{parallel}, \emph{perpendicular}, \emph{distance}, and \emph{angle} are dominated by planar face pairs, \emph{concentric} by cylindrical pairs, and \emph{tangent} commonly involves planar--curved and curved--curved face pairs.
Because \emph{distance} and \emph{angle} additionally require continuous scalar regression, the current prediction task uses the five-type subset $\mathcal{T}_{\mathrm{task}} \triangleq \mathcal{T} \setminus \{\textit{distance},\textit{angle}\}$.

\subsection{Problem Statement}
\label{sec:problem-statement}
Given a pair of B-Rep parts $\mathcal{P}=\{P_A,P_B\}$ under unknown relative poses, the task is to determine which primitive geometric constraints hold between their cross-part face pairs and to predict the alignment attribute associated with each active constraint.
A part pair may contain multiple constraint instances on different face pairs, while each cross-part face pair is associated with at most one non-null constraint type.

We augment the task vocabulary with a special symbol $\varnothing$ for the unconstrained case and define $\mathcal{T}_{\mathrm{task},\varnothing}\triangleq\mathcal{T}_{\mathrm{task}}\cup\{\varnothing\}$.
For each non-null type $t\in\mathcal{T}_{\mathrm{task}}$, the retained face-level instances use the binary alignment state space
$\mathcal{D}_t=\{\textsc{Aligned},\textsc{Anti-Aligned}\}$, while
$\mathcal{D}_{\varnothing}=\{\varnothing\}$.
The alignment attribute records, for each constraint, the native binary relation between the referenced entities rather than a world-space direction.
For each face pair $(f_{A,u},f_{B,v})\in\Omega$, the model predicts a type $\hat{t}_{u,v}\in\mathcal{T}_{\mathrm{task},\varnothing}$ and its associated alignment attribute $\hat{d}_{u,v}\in\mathcal{D}_{\hat{t}_{u,v}}$.
Aggregating the non-null predictions yields the predicted constraint set,
\begin{equation}
	\label{eq:pred-set}
	\begin{aligned}
		\hat{\mathcal{C}}
		=
		\bigl\{\,
		& (f_{A,u},f_{B,v},\hat{t}_{u,v},\hat{d}_{u,v})
		\;\big|\; \\[-2pt]
		& (f_{A,u},f_{B,v})\in\Omega,\quad
		\hat{t}_{u,v}\neq\varnothing
		\,\bigr\}.
	\end{aligned}
\end{equation}
We evaluate $\hat{\mathcal{C}}$ against the ground-truth set $\mathcal{C}^*$.

At the task level, the objective is to maximize a weighted agreement between the predicted and ground-truth sets:
\begin{equation}
	\label{eq:eval-objective}
	\mathcal{J}
	\bigl(
	\hat{\mathcal{C}}
	\,\big|\,
	\mathcal{C}^{*}
	\bigr)
	=
	\alpha_{\mathrm{type}}
	\mathcal{S}_{\mathrm{Type}}
	\bigl(
	\hat{\mathcal{C}}
	\,\big|\,
	\mathcal{C}^{*}
	\bigr)
	+
	\alpha_{\mathrm{ali}}
	\mathcal{S}_{\mathrm{Ali}}
	\bigl(
	\hat{\mathcal{C}}
	\,\big|\,
	\mathcal{C}^{*}
	\bigr),
\end{equation}
where $\alpha_{\mathrm{type}},\alpha_{\mathrm{ali}}\geq0$ weight type and alignment-attribute agreement, measured by $\mathcal{S}_{\mathrm{Type}}$ over cross-part face pairs and $\mathcal{S}_{\mathrm{Ali}}$ over constrained pairs.
This abstract task objective is distinct from the differentiable training loss and the set-matching metrics used for evaluation.

\section{\textsc{PrimAsm} Dataset}
\label{subsec:data_pipeline}

To support this task, we construct \textsc{PrimAsm} from native SolidWorks assemblies collected from public CAD repositories.
Using the SolidWorks API, we extract each constraint's type, referenced B-Rep entities, parameters, and native alignment state, preserve reference order, and export parts to STEP.
The face-level track retains only binary alignment states and maps them to the labels above.
The authoring system is used only to extract native annotations, whereas the prediction interface uses B-Rep face identifiers and typed constraint tuples.
For large assemblies, distance- and constraint-aware graph partitioning produces bounded-size subassemblies while preserving local assembly relationships, as detailed in the technical appendix.
We remove duplicate part-pair instances within one source assembly before splitting by source assembly into 80\%/10\%/10\% training, validation, and test sets, preventing related subassemblies from crossing subsets.
After processing, \textsc{PrimAsm} contains 884K part instances and 1.8M designer-defined constraints across seven types, averaging 2.02 constraints per part instance.
The face-level learning track covers five non-parametric types: \emph{Coincident}, \emph{Concentric}, \emph{Parallel}, \emph{Tangent}, and \emph{Perpendicular}.
\emph{Distance} and \emph{Angle} are excluded because they require continuous parameter regression.
We will release the complete data-construction code and a processed example subset containing STEP geometry, face-level constraint annotations, and native-to-STEP entity mappings. 
Native SolidWorks files will not be redistributed and remain subject to the terms of their source repositories.

Table~\ref{tab:dataset_comparison} shows that \textsc{PrimAsm} has the highest constraint density among the three datasets and an absolute scale between JoinABLe and AutoMate.
Figure~\ref{fig:stats_distribution} shows the constraint-type and per-part face-count distributions.
\emph{Coincident} and \emph{Concentric} dominate, whereas \emph{Tangent}, \emph{Angle}, and \emph{Perpendicular} form the long tail, and the broad face-count range reflects the diversity of B-Rep complexity in the benchmark.

\begin{table}
	\centering
	\resizebox{\columnwidth}{!}{
		\begin{tabular}{lccc}
			\toprule
			\textbf{Metric} & \textbf{AutoMate} & \textbf{JoinABLe} & \textbf{\textsc{PrimAsm}} \\
			\midrule
			\# Parts                       & 3.6M & 154K & 884K   \\
			\# Constraints                 & 3.9M & 32K  & 1.8M \\
			Constraint Density          & 1.07 & 0.21 & 2.02      \\
			\bottomrule
		\end{tabular}
	}
	\caption{A quantitative comparison between \textsc{PrimAsm} and existing learning-based CAD assembly datasets.}
	\label{tab:dataset_comparison}
\end{table}
\section{Methodology}
\subsection{Overview}
\begin{figure*}[t]
	\centering
	\includegraphics[width=\textwidth]{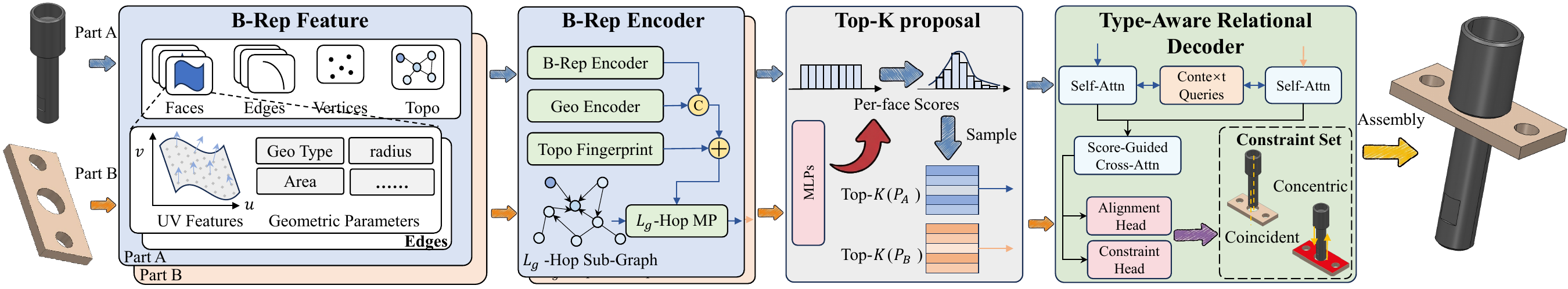}
	\caption{\textbf{Overview of \textsc{GeCoNet}.}
		A type-agnostic Top-$K$ proposal selects candidate faces from the B-Rep encoder, and a type-aware relational decoder uses context queries and score-guided cross-attention to predict constraint types and alignment attributes for candidate face pairs.
		A geometrically consistent subset of the predicted constraint tuples is passed to a downstream GCS for assembly.}
	\label{fig:method} 
\end{figure*}

We propose \textsc{GeCoNet} to predict a set of typed face-pair constraints and their associated alignment attributes from two unposed B-Rep parts in one pass using a replaceable \emph{B-Rep Encoder}, a type-agnostic \emph{Top-$K$ Proposal}, and a \emph{Type-Aware Relational Decoder}, as shown in Figure~\ref{fig:method}.

\subsection{B-Rep Encoder}

The encoder maps each part $P\in\{P_A,P_B\}$ to per-face embeddings by combining, for each face $f_i$, a B-Rep backbone feature $\mathbf{b}_i\in\mathbb{R}^{d_b}$, a geometric embedding $\mathbf{g}_i\in\mathbb{R}^{d_g}$ derived from its analytic surface type and intrinsic parameters, and a topological fingerprint $\mathbf{t}_i\in\mathbb{R}^{d_t}$.
AAGNet~\cite{Wu2024AAGNet} is the default backbone.
The topological fingerprint $\mathbf{t}_i$ distinguishes faces with identical local geometry but different assembly roles.
Let $\mathcal{N}(i)$ contain the faces sharing an edge with $f_i$, and let
$\mathbf{h}_i=\operatorname{hist}(\{\tau(f_j):j\in\mathcal{N}(i)\})$
be their normalized surface-type histogram.
The fingerprint is
\begin{equation}
	\label{eq:topo-fingerprint}
	\mathbf{t}_i
	=
	\bigl[\,
	|u_1(i)|,\ldots,|u_r(i)|
	\;\big\|\;
	\mathbf{h}_i
	\,\bigr].
\end{equation}
Here, $\tau(f_j)$ is the analytic surface type of $f_j$, and $u_k(i)$ is the component at $f_i$ of the eigenvector for the $k$-th smallest nonzero eigenvalue of the symmetric normalized Laplacian.
We retain $r$ eigenvectors and take their absolute values to remove sign ambiguity.
The fused representation is
\begin{equation}
	\label{eq:fusion}
	\mathbf{h}_i^{(0)}
	=
	\operatorname{LN}
	\left(
	\phi_{\mathrm{fuse}}
	\bigl(
	[\mathbf{b}_i\|\mathbf{g}_i]
	\bigr)
	+
	\mathbf{W}_{\mathrm{topo}}\mathbf{t}_i
	\right),
\end{equation}
where the zero-initialized $\mathbf{W}_{\mathrm{topo}}$ introduces the topological fingerprint gradually as training progresses.

To provide assembly context, we run $L_g$ hops of edge-gated message passing on the part adjacency graph $\mathcal{G}=(\mathcal{F},\mathcal{E}_{\mathcal{F}})$, whose nodes are faces and whose edges are the B-Rep edges shared between faces.
Each edge is encoded as
\begin{equation}
	\label{eq:edge-feature}
	\mathbf{e}_{ij}
	=
	[\mathbf{c}_{ij}\|\ell_{ij}\|\mathbf{q}_{ij}]
	\in\mathbb{R}^{d_e},
\end{equation}
where $\mathbf{c}_{ij}$ is its one-hot convexity, $\ell_{ij}$ its length, and $\mathbf{q}_{ij}$ its one-hot curve type.
At each hop $\ell$, the edge feature gates messages passed from neighboring face $j$ to face $i$, which then aggregates them by mean and max pooling,
\begin{equation}
	\label{eq:gate}
	\begin{aligned}
		\mathbf{m}_{j \to i}^{(\ell)} &= \bigl(1 + \tanh(\phi_{\mathrm{gate}}(\mathbf{e}_{ij}))\bigr) \odot \phi_{\mathrm{msg}}\!\bigl(\mathbf{h}_j^{(\ell)}\bigr),
		\\
		\mathbf{a}_i^{(\ell)} &= \operatorname*{mean}_{j \in \mathcal{N}(i)} \mathbf{m}_{j \to i}^{(\ell)} \;\big\|\; \operatorname*{max}_{j \in \mathcal{N}(i)} \mathbf{m}_{j \to i}^{(\ell)} \in \mathbb{R}^{2d}.
	\end{aligned}
\end{equation}
Node $i$ then updates its representation through a residual MLP with Layer Normalization,
\begin{equation}
	\label{eq:update}
	\mathbf{h}_i^{(\ell+1)} = \operatorname{LN}\!\Bigl(\mathbf{h}_i^{(\ell)} + \phi_{\mathrm{upd}}\bigl(\mathbf{h}_i^{(\ell)} \,\big\|\, \mathbf{a}_i^{(\ell)}\bigr)\Bigr) \in \mathbb{R}^{d},
\end{equation}
and after $L_g$ hops, the per-face matrix $\tilde{\mathbf{H}}\in\mathbb{R}^{|\mathcal{F}|\times d}$ is passed to the Top-$K$ proposal for subsequent face selection.

\subsection{Top-$K$ Proposal}
\label{sec:proposal}
A constraint links a face on $P_A$ with a face on $P_B$, but only a small fraction of the $|\mathcal{F}_A| \cdot |\mathcal{F}_B|$ pairs in $\Omega$ carry a constraint.
Therefore, performing dense classification on every face pair is both wasteful and severely imbalanced, so we first select a small set of candidate faces for each part.
The selection is type-agnostic: a proposal head $\phi_{\mathrm{prop}}$ takes each encoded face representation $\tilde{\mathbf{h}}_i$ and predicts an objectness logit
\begin{equation}
	\label{eq:objectness}
	s_i = \phi_{\mathrm{prop}}(\tilde{\mathbf{h}}_i) \in \mathbb{R},
\end{equation}
leaving the constraint type and the pairing to the decoder.

Selection is performed per part because each constraint requires one face from each part, whereas global top-$K$ selection could select all candidates from a single part.
Using a shared budget $K$, for each $P\in\{A,B\}$ we define
\begin{equation}
	\label{eq:topk-pools}
	\begin{aligned}
		K_P &= \min(K,|\mathcal{F}_P|),\\
		\mathcal{S}_P
		&= \operatorname{TopK}_{K_P}(\mathcal{F}_P;s),
	\end{aligned}
\end{equation}
where $\operatorname{TopK}_{K_P}(\mathcal{F}_P;s)$ returns the $K_P$ faces in $\mathcal{F}_P$ with the highest objectness scores.
When $K_P<K$, the remaining slots are padded and excluded by a validity mask.
The budget $K$ trades candidate recall against decoding cost: increasing $K$ reduces missed constrained faces but enlarges the cross-part candidate matrix, while a fixed $K$ enables constant-shaped batching.
Ordering the selected faces by decreasing objectness, for each $P\in\{A,B\}$ we construct
\begin{equation}
	\label{eq:candidate-tensor}
	\begin{aligned}
		\mathbf{H}_P^{\mathrm{cand}}
		&=
		\operatorname{Pad}_K
		\bigl([\tilde{\mathbf{h}}_i]_{f_i\in\mathcal{S}_P}\bigr),\\
		m_{P,k}
		&=
		\mathbf{1}\{k\le K_P\},
		\quad k=1,\ldots,K,
	\end{aligned}
\end{equation}
where $\mathbf{H}_P^{\mathrm{cand}}\in\mathbb{R}^{K\times d}$ and $\mathbf{m}_P\in\{0,1\}^{K}$ are the padded candidate tensor and its validity mask.
The tensors and masks for both parts are passed to the type-aware relational decoder.

\subsection{Type-Aware Relational Decoder}
\label{sec:decoder}
Given $\mathbf{H}_A^{\mathrm{cand}},\mathbf{H}_B^{\mathrm{cand}}\in\mathbb{R}^{K\times d}$, the decoder predicts cross-part face pairs and their constraint types and alignment attributes.
This is a set-to-set matching problem in which candidates within each part compete.
Each pool is independently refined by $L_s$ intra-part self-attention layers, with a zero-initialized geometric bias in the first layer.
The pools then interact through $L_c$ rounds of \emph{score-guided} cross-attention, each recomputing the type logits in Eq.~\eqref{eq:match-logit} and passing the maximum type probability to the next round through a zero-initialized attention bias for iterative refinement,
\begin{equation}
	\label{eq:attn}
	\begin{aligned}
		\bar{\mathbf{H}}_P
		&=
		\operatorname{SelfAttn}_{L_s}
		(\mathbf{H}_P^{\mathrm{cand}}),
		\quad P\in\{A,B\},\\
		(\hat{\mathbf{H}}_A,\hat{\mathbf{H}}_B)
		&=
		\operatorname{CrossAttn}_{L_c}
		(\bar{\mathbf{H}}_A,\bar{\mathbf{H}}_B).
	\end{aligned}
\end{equation}
Here $\hat{\mathbf{H}}_P\in\mathbb{R}^{K\times d}$ for $P\in\{A,B\}$.
Between stages, $N_q$ learnable context queries attend to the union of both pools and inject assembly context into each pool via cross-attention.

Because types differ in class balance and admissible surface combinations, each $t\in\mathcal{T}_{\mathrm{task}}$ uses a head with type-specific parameters.
For each $(i,j)\in[K]\times[K]$, the type-$t$ logit combines a relational score with a zero-initialized geometric prior, using the pair feature defined below:
\begin{equation}
	\label{eq:match-logit}
	\begin{aligned}
		M^{(t)}_{ij}
		&=
		\phi_{\mathrm{match}}^{(t)}
		\!\bigl(
		\psi(\hat{\mathbf{h}}_{A,i},
		\hat{\mathbf{h}}_{B,j})
		\bigr)
		+
		\beta_t(\mathbf{z}_{ij}),\\
		\psi(\mathbf{a},\mathbf{b})
		&=
		[\,\mathbf{a}\|\mathbf{b}\|
		\mathbf{a}\odot\mathbf{b}\|
		\mathbf{a}-\mathbf{b}\,].
	\end{aligned}
\end{equation}
The type-specific MLP $\beta_t$ maps $\mathbf{z}_{ij}$, comprising both faces' raw intrinsic descriptors and invariant pairwise comparisons, to a geometric bias reflecting geometric compatibility.
Each constraint type permits specific surface-type combinations, so we mask inadmissible pairs at every refinement round,
\begin{equation}
	\label{eq:type-mask}
	\tilde{M}^{(t)}_{ij}
	=
	\begin{cases}
		M^{(t)}_{ij},
		& (\tau_{A,i},\tau_{B,j})\in\mathcal{A}_t,\\[2pt]
		-\infty,
		& \text{otherwise},
	\end{cases}
\end{equation}
where $\tau_{A,i}$ and $\tau_{B,j}$ denote surface types, and $\mathcal{A}_t$ contains admissible combinations.
For example, $\mathcal{A}_{\mathrm{conc}}$ excludes planar faces because concentric almost exclusively involve axial surfaces.
Complete sets are given in the technical appendix.

In parallel, a type-shared alignment head $\phi_{\mathrm{ali}}$ predicts a logit for each candidate face pair $(i,j)\in[K]\times[K]$,
\begin{equation}
	\label{eq:ali-logit}
	D_{ij}
	=
	\phi_{\mathrm{ali}}
	\bigl(
	\psi(\hat{\mathbf{h}}_{A,i},
	\hat{\mathbf{h}}_{B,j})
	\bigr),
\end{equation}
where $D_{ij}$ is the \textsc{Anti-Aligned} logit, yielding $\hat{d}_{ij}=\textsc{Aligned}$ if $D_{ij}<0$ and $\textsc{Anti-Aligned}$ otherwise.
The decoder outputs a masked logit matrix $\tilde{\mathbf{M}}^{(t)}\in\mathbb{R}^{K\times K}$ for each $t\in\mathcal{T}_{\mathrm{task}}$, together with an alignment-logit matrix $\mathbf{D}\in\mathbb{R}^{K\times K}$.
For each valid pair, inference selects the highest-scoring admissible type and applies the threshold $\theta$,
\begin{equation}
	\label{eq:type-selection}
		\hat{t}_{ij}
		=
		\begin{cases}
			\underset{t\in\mathcal{T}_{\mathrm{task}}}
			{\operatorname{arg\,max}}\;
			\tilde{M}^{(t)}_{ij},
			& \sigma\!\left(
			\tilde{M}^{(t^\star_{ij})}_{ij}
			\right)\ge\theta,\\
			\varnothing,
			& \text{otherwise}.
		\end{cases}
\end{equation}
This produces at most one non-null candidate type per valid pair. 
Padded entries are ignored, and pairs outside the candidate product $\mathcal{S}_A \times \mathcal{S}_B$ are assigned $\varnothing$.
Each non-null prediction is serialized as $\hat{c}_{ij}=(f_{A,i},f_{B,j},\hat{t}_{ij},\hat{d}_{ij})$ using the solver's B-Rep face identifiers and added to the candidate pool. 
The resulting candidate set $\hat{\mathcal C}$ is passed to the GCS through its constraint-construction interface after a constraint-set selection step (Appendix~\ref{sec:app-solver}) that retains a geometrically consistent subset.
\subsection{Training Objective}
\label{sec:training}
\textsc{GeCoNet} is trained end-to-end with a weighted sum of three loss terms for proposal, constraint, and alignment prediction,
\begin{equation}
	\label{eq:total-loss-main}
	\mathcal{L}_{\mathrm{total}}
	=
	w_{\mathrm{prop}}\mathcal{L}_{\mathrm{prop}}
	+
	w_{\mathrm{cstr}}\mathcal{L}_{\mathrm{cstr}}
	+
	w_{\mathrm{ali}}\mathcal{L}_{\mathrm{ali}},
\end{equation}
whose weights $w_{\mathrm{prop}},w_{\mathrm{cstr}},w_{\mathrm{ali}}$ are given in the appendix.
The proposal loss $\mathcal{L}_{\mathrm{prop}}$ is a positive-weighted binary cross-entropy on each face's objectness logit $s_i$, encouraging faces that participate in any ground-truth constraint to receive high scores.
The constraint loss $\mathcal{L}_{\mathrm{cstr}}$ operates on the masked matching matrices $\tilde{\mathbf{M}}^{(t)}$, combining a positive BCE term on ground-truth face pairs with a focal-weighted negative term on high-scoring non-constraint pairs.
The alignment loss $\mathcal{L}_{\mathrm{ali}}$ applies BCE to $D_{ij}$ for ground-truth pairs retained in the candidate pools, distinguishing \textsc{Aligned} from \textsc{Anti-Aligned}.
Complete definitions of the three loss terms are provided in the technical appendix.

\begin{table*}[t]
	\centering
	\begin{tabular*}{\textwidth}{@{\extracolsep{\fill}}lccc ccccc@{}}
		\toprule
		\multirow{2}{*}{\textbf{Method}} & \multicolumn{3}{c}{\textbf{Architecture}} & \multicolumn{5}{c}{\textbf{Metrics}} \\
		\cmidrule(lr){2-4}
		\cmidrule(l){5-9}
		& \textbf{Encoder} & \textbf{Candidate} & \textbf{Relation} & \textbf{CoverAcc} & \textbf{P} & \textbf{R} & \textbf{micro-F1} & \textbf{macro-F1} \\
		\midrule
		\multicolumn{9}{@{}l}{\textit{Geometry-based baselines}} \\
		Geom.-compat. random & --- & Compat. & Random & \phantom{0}0.17 & \phantom{0}1.30 & \phantom{0}3.54 & \phantom{0}1.89 & \phantom{0}1.87 \\
		Surface-type heuristic & --- & Compat. & Rules & \phantom{0}0.04 & \phantom{0}6.94 & \phantom{0}3.59 & \phantom{0}4.73 & \phantom{0}2.86 \\
		Frequency prior & --- & Compat. & Prior & \phantom{0}0.64 & \phantom{0}3.73 & \phantom{0}9.39 & \phantom{0}5.34 & \phantom{0}5.28 \\
		Geometric $k$-NN & Geom. & Compat. & $k$-NN & 14.33 & \underline{18.56} & 38.55 & 25.06 & 23.73 \\
		\midrule
		\multicolumn{9}{@{}l}{\textit{Learning-based task baselines}} \\
		Dense geometric MLP & Geom. & Dense & Pair MLP & 14.72 & \phantom{0}7.62 & 35.89 & 12.57 & 13.56 \\
		Dense AAGNet MLP & AAGNet & Dense & Pair MLP & 35.28 & 13.78 & 59.75 & 22.39 & 25.47 \\
		Top-$K$ pairwise classifier & AAGNet & Top-$K$ & Pair MLP & 35.20 & 12.15 & 60.35 & 20.23 & 23.51 \\
		Adapted JoinABLe & JoinABLe & Learned & JoinABLe & 33.83 & 10.64 & 56.71 & 17.92 & 21.06 \\
		\midrule
		\multicolumn{9}{@{}l}{\textit{\textsc{GeCoNet} with different B-Rep encoders}} \\
		\textsc{GeCoNet} & JoinABLe & Top-$K$ & Type-aware & 47.82 & 13.79 & 66.78 & 22.87 & 28.07 \\
		\textsc{GeCoNet} & BRT & Top-$K$ & Type-aware & 49.15 & 15.16 & 68.02 & 24.79 & 30.20 \\
		\textsc{GeCoNet} & BRepNet & Top-$K$ & Type-aware & 49.32 & \textbf{18.61} & 68.02 & \textbf{29.23} & \underline{33.95} \\
		\textsc{GeCoNet} & HCADNet & Top-$K$ & Type-aware & 52.69 & 12.76 & 70.06 & 21.60 & 28.07 \\
		\textsc{GeCoNet} & UV-Net & Top-$K$ & Type-aware & \underline{53.63} & 15.41 & \underline{72.78} & 25.43 & 31.07 \\
		\textsc{GeCoNet} & AAGNet & Top-$K$ & Type-aware & \textbf{54.48} & 17.73 & \textbf{73.02} & \underline{28.53} & \textbf{34.19} \\
		\midrule
		\textsc{GeCoNet} (oracle) & AAGNet & Oracle & Type-aware & 54.82 & 17.76 & 73.20 & 28.59 & 34.27 \\
		\bottomrule
	\end{tabular*}
	\caption{Main results on \textsc{PrimAsm}. Macro-F1 averages per-assembly F1. Best/second-best non-oracle results are \textbf{bold}/\underline{underlined}. The oracle proposal is diagnostic only. Geom. and Compat. denote geometric attributes and surface-compatible pairs.}
	\label{tab:main-results}
\end{table*}

\begin{table*}[t]
	\centering
	\begin{tabular*}{\textwidth}{@{\extracolsep{\fill}}lcccccc@{}}
		\toprule
		\shortstack{\textbf{Method}\\ \quad}
		& \shortstack{\textbf{Coincident}\\F1 / CA@3}
		& \shortstack{\textbf{Concentric}\\F1 / CA@3}
		& \shortstack{\textbf{Tangent}\\F1 / CA@3}
		& \shortstack{\textbf{Parallel}\\F1 / CA@3}
		& \shortstack{\textbf{Perpendicular}\\F1 / CA@3}
		& \shortstack{\textbf{Average}\\F1 / CA@3} \\
		\midrule
		Geometric $k$-NN & 29.18 / 68.18 & 24.77 / 61.48 & \phantom{0}8.40 / 56.79 & \phantom{0}8.87 / 27.05 & \phantom{0}0.00 / \phantom{0}0.00 & 14.24 / 42.70 \\
		Dense AAGNet MLP & \textbf{38.45} / \underline{77.13} & 14.65 / 53.12 & \textbf{38.85} / \textbf{74.07} & \textbf{10.94} / 27.38 & \phantom{0}4.82 / 22.22 & \underline{21.54} / 50.78 \\
		Top-$K$ pairwise classifier & 35.50 / 76.98 & 14.19 / 51.59 & 26.45 / 70.37 & \phantom{0}8.30 / \textbf{28.82} & \phantom{0}7.14 / \underline{33.33} & 18.32 / \underline{52.22} \\
		Adapted JoinABLe & 28.80 / 66.79 & 15.87 / 32.38 & \phantom{0}8.64 / 67.07 & \phantom{0}6.17 / 21.54 & \phantom{0}2.17 / \textbf{62.50} & 12.33 / 50.06 \\
		\textsc{GeCoNet} + JoinABLe & 28.92 / 69.52 & 28.80 / 61.15 & 16.21 / 48.78 & \phantom{0}6.86 / 19.94 & \underline{13.04} / 12.50 & 18.77 / 42.38 \\
		\textsc{GeCoNet} + UV-Net & 33.13 / 76.57 & \underline{31.54} / \textbf{63.96} & 24.32 / 54.88 & \phantom{0}8.30 / \underline{28.14} & \phantom{0}1.41 / 13.35 & 19.74 / 47.38 \\
		\textsc{GeCoNet} + AAGNet & \underline{36.98} / \textbf{80.34} & \textbf{32.59} / \underline{63.93} & \underline{33.15} / \underline{72.84} & \underline{\phantom{0}9.40} / 27.38 & \textbf{24.00} / 22.22 & \textbf{27.22} / \textbf{53.34} \\
		\bottomrule
	\end{tabular*}
	\caption{Per-type F1/CA@3 on \textsc{PrimAsm} with Type+Face+Alignment matching. F1 uses $\theta=0.7$ and CA@3 uses the top three predictions per type. Averages are unweighted, and best/second-best results are \textbf{bold}/\underline{underlined}.}
	\label{tab:per-type-results}
\end{table*}
\section{Experiments and Analysis}
\label{sec:Experi}
\subsection{Experimental Setup}
\label{sec:Experi_setup}

\paragraph{Task and data split.}
We evaluate \textsc{GeCoNet} on five non-parametric \textsc{PrimAsm} constraint types: \emph{coincident}, \emph{concentric}, \emph{parallel}, \emph{perpendicular}, and \emph{tangent}.
Given two unposed B-Rep parts, each method predicts typed face-pair constraints and alignment attributes.
\emph{Distance} and \emph{angle} are excluded because they require continuous parameter regression.
Data are split by source assembly into 80\%/10\%/10\% training, validation, and test sets.
Prediction thresholds are selected on validation and fixed for test evaluation.

\paragraph{Implementation details.}
\textsc{GeCoNet} and all controlled learning-based baselines are implemented in PyTorch and trained on an NVIDIA A800 80\,GB GPU.
Using AAGNet as the default B-Rep encoder, we optimize these models with AdamW (learning rate $10^{-4}$ and batch size 256).
Further implementation details are provided in the technical appendix.

\paragraph{Evaluation metrics.}
Predictions are matched one-to-one by constraint type, geometrically equivalent face pair, and alignment attribute.
We report micro-precision, micro-recall, micro-F1, assembly-macro F1 (macro-F1), CoverAcc for complete ground-truth coverage without penalizing extra predictions, and per-type CA@3 for ground-truth retrieval among top-three same-type predictions per part pair.

\paragraph{Compared methods.}
We compare four non-learning baselines (geometry-compatible random, surface-type heuristic, frequency prior, and geometric $k$-NN) and four learned baselines (two dense MLPs, a Top-$K$ classifier, and adapted JoinABLe).
We test six B-Rep encoders in \textsc{GeCoNet} and report the oracle proposal only as a diagnostic upper bound.

\begin{figure*}[t]
	\centering
	\begin{subfigure}[b]{0.33\linewidth}
		\centering
		\includegraphics[width=\linewidth]{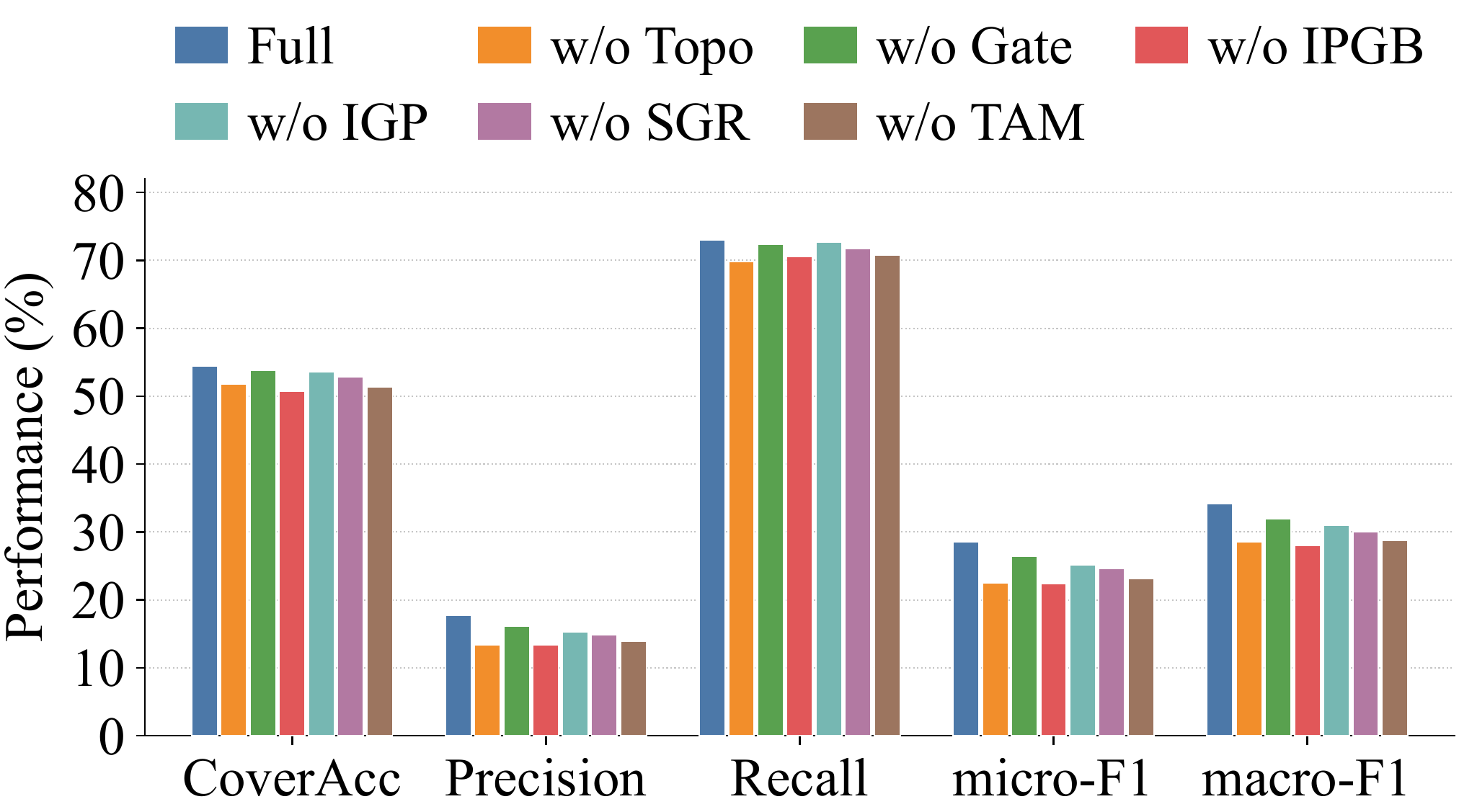}
		\subcaption{Overall component ablation of \textsc{GeCoNet}.}
		\label{fig:abl-ablation}
	\end{subfigure}
	\hfill
	\begin{subfigure}[b]{0.33\linewidth}
		\centering
		\includegraphics[width=\linewidth]{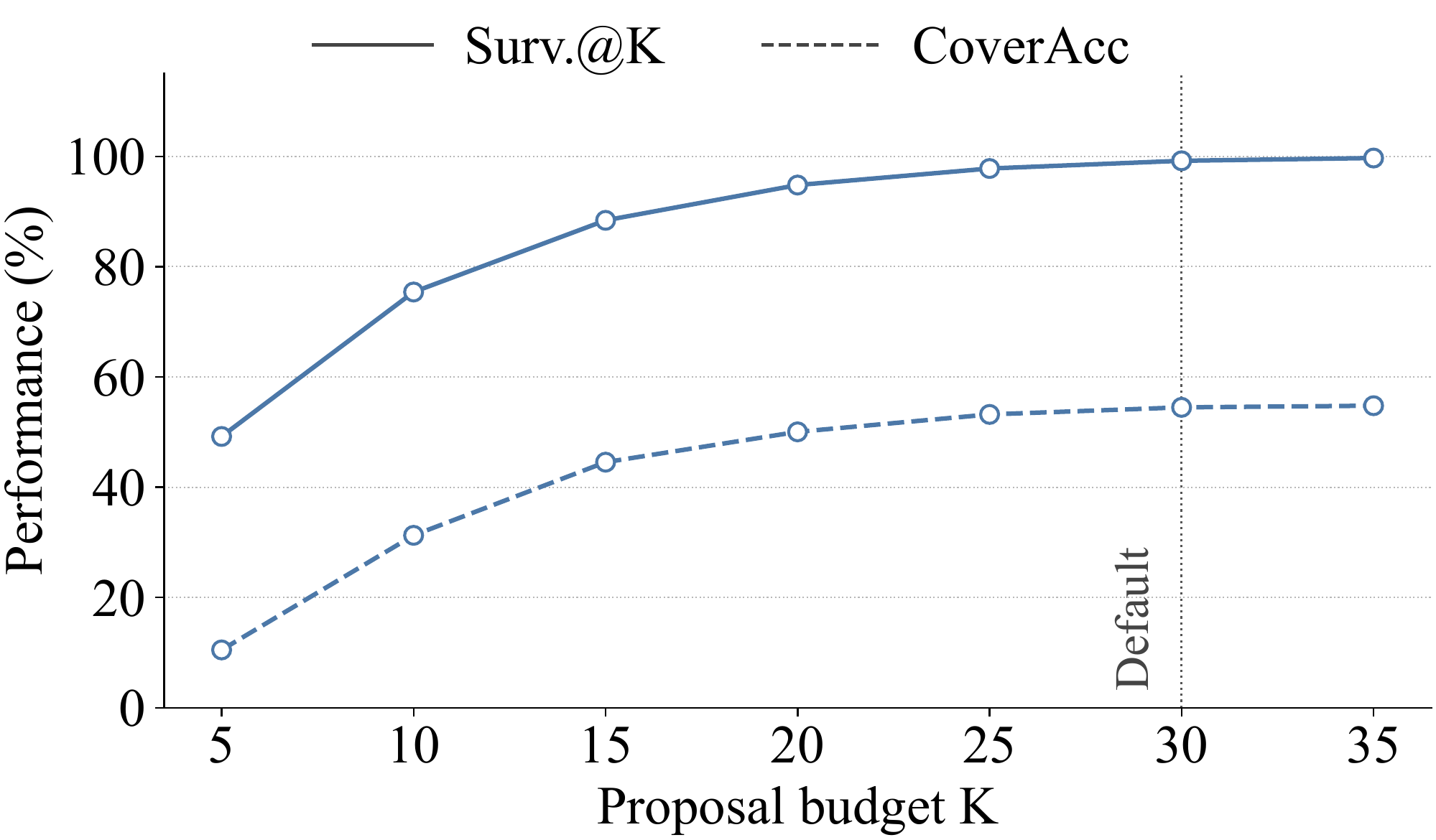}
		\caption{Face proposal budget}
		\label{fig:abl-proposal}
	\end{subfigure}
	\hfill
	\begin{subfigure}[b]{0.33\linewidth}
		\centering
		\includegraphics[width=\linewidth]{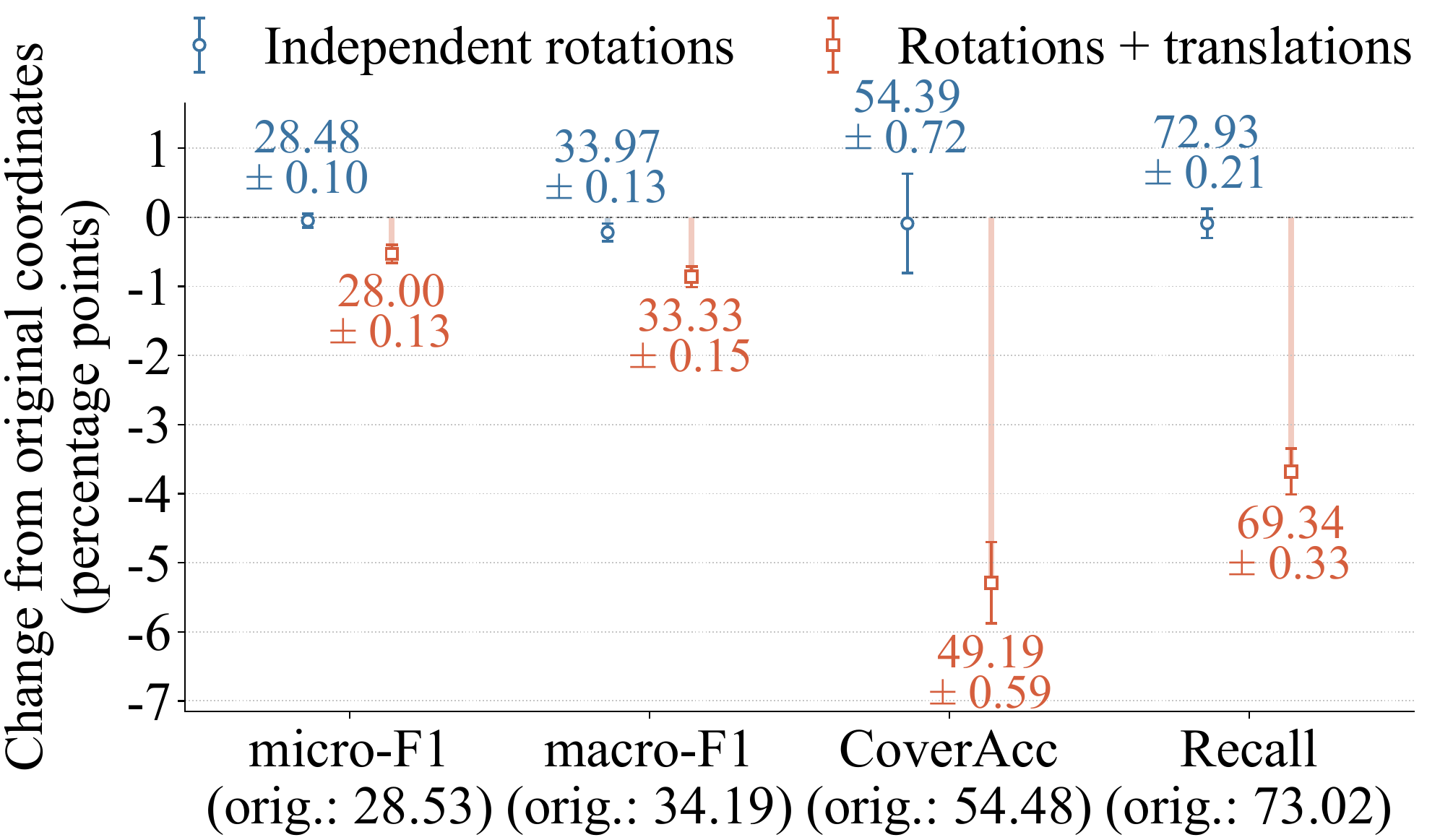}
		\caption{Coordinate robustness}
		\label{fig:abl-coordinate}
	\end{subfigure}
	\caption{\textbf{Ablation and sensitivity analyses.}
		(a) Overall component ablation. Topo, Gate, IPGB, IGP, SGR, and TAM denote the topology fingerprint, edge-gated message passing, intra-part geometric bias, intrinsic geometric prior, score-guided refinement, and type admissibility mask, respectively.
		(b) Candidate survival and CoverAcc under different face proposal budgets.
		(c) Sensitivity to independent coordinate perturbations.}
	\label{fig:ablation}
\end{figure*}

\begin{figure}[t]
	\centering
	\includegraphics[width=\linewidth]{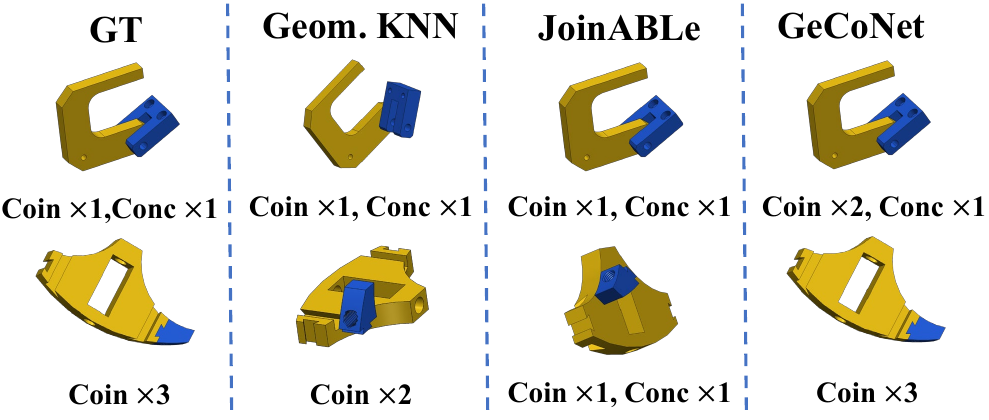}
	\caption{
		\textbf{Qualitative comparison on \textsc{PrimAsm}.}
		Columns show ground truth and predictions from geometric $k$-NN, adapted JoinABLe, and \textsc{GeCoNet}.
		Coin and Conc denote coincident and concentric constraints.
	}
	
	\label{fig:qualitative}
\end{figure}
\subsection{Main Results}

Table~\ref{tab:main-results} shows that geometric $k$-NN is the strongest non-learning baseline, yet reaches only 14.33\% CoverAcc and 25.06\% micro-F1.
Replacing geometric inputs with AAGNet features raises Dense MLP CoverAcc from 14.72\% to 35.28\%, whereas Top-$K$ pruning retains similar recall but lowers micro-F1, showing that pruning alone does not resolve pair ambiguity.
With AAGNet and Top-$K$ fixed, the type-aware decoder raises CoverAcc from 35.20\% to 54.48\%, micro-F1 from 20.23\% to 28.53\%, and macro-F1 from 23.51\% to 34.19\%.
The JoinABLe-backed variant also gains 13.99 CoverAcc over Adapted JoinABLe, showing that the framework extends beyond the default encoder.
All six encoder variants exceed the strongest baseline in CoverAcc and macro-F1; AAGNet leads in CoverAcc, recall, and macro-F1, while BRepNet leads in precision and micro-F1.

Table~\ref{tab:per-type-results} shows that GeCoNet+AAGNet achieves the best average F1 and CA@3, with its F1 gains concentrated on \emph{concentric} and the rare \emph{perpendicular} type.
Dense AAGNet MLP remains stronger on \emph{coincident}, \emph{tangent}, and \emph{parallel} F1.
The higher average CA@3 than F1 suggests that correct constraints are often ranked highly but are not always retained in the thresholded set.
Finally, the oracle adds only 0.34 CoverAcc and 0.06 micro-F1, indicating that proposal recall is not the dominant bottleneck and that relation scoring and final set selection remain limiting.

\subsection{Ablation and Sensitivity Analysis}
\subsubsection{Overall component ablation.}
Figure~\ref{fig:abl-ablation} removes each of six components from \textsc{GeCoNet}+AAGNet while fixing the encoder, candidate budget, training schedule, and threshold.
The full model leads all five metrics, with the largest F1 losses after removing the intra-part geometric bias; the topology fingerprint and type admissibility mask also contribute substantially.
The larger precision than recall loss without topology suggests that its structural cues suppress false matches between geometrically similar faces.

\subsubsection{Sensitivity to face proposal budget.}
Figure~\ref{fig:abl-proposal} varies $K$ at a fixed checkpoint, reporting Surv.@$K$, the fraction of GT constraints retaining an equivalent candidate pair.
Surv.@$K$ nearly saturates by $K=30$ and CoverAcc plateaus, so larger budgets add decoding cost with little benefit.
Combined with the small oracle gain in Table~\ref{tab:main-results}, this suggests relational decoding is more limiting than proposal recall.

\subsubsection{Sensitivity to coordinate perturbations.}
Parts are exported in origin-aligned local frames without assembled translational offsets.
Figure~\ref{fig:abl-coordinate} applies independent post-export transformations for out-of-distribution stress testing: rotations barely affect metrics, whereas translations mainly lower CoverAcc and recall, revealing sensitivity to noncanonical origins rather than reliance on assembled translation.

\subsection{Qualitative Results}

Figure~\ref{fig:qualitative} compares \textsc{GeCoNet} with geometric $k$-NN and adapted JoinABLe on representative \textsc{PrimAsm} test examples.
In the first example, all methods recover the required constraint types, but \textsc{GeCoNet} adds an extra coincident constraint, reflecting residual over-prediction.
In the second example, \textsc{GeCoNet} recovers all three coincident constraints, whereas geometric $k$-NN misses one, and adapted JoinABLe misses one while misclassifying another as concentric.

\section{Conclusions, Limitations and Future Work}

We introduced primitive geometric constraint prediction as a new learning task for CAD assembly and constructed \textsc{PrimAsm}, a large-scale benchmark with native, designer-authored annotations across seven primitive constraint types.
Our \textsc{GeCoNet} combines a type-agnostic Top-$K$ face proposal with type-aware relational decoding and alignment-attribute prediction, and remains effective across six B-Rep encoders.
The current task focuses on five non-parametric face-level types, while extending it to parametric \emph{Distance} and \emph{Angle} constraints and constraints involving B-Rep edges remains future work.
Although automated constraint prediction can reduce manual assembly effort, its outputs should be validated before use in safety-critical applications.

\bibliography{aaai2027}

\clearpage

\section{Dataset Construction Details} 
\label{sec:app-dataset}

\begin{figure*}[!t]
	\centering
	\includegraphics[width=\textwidth]{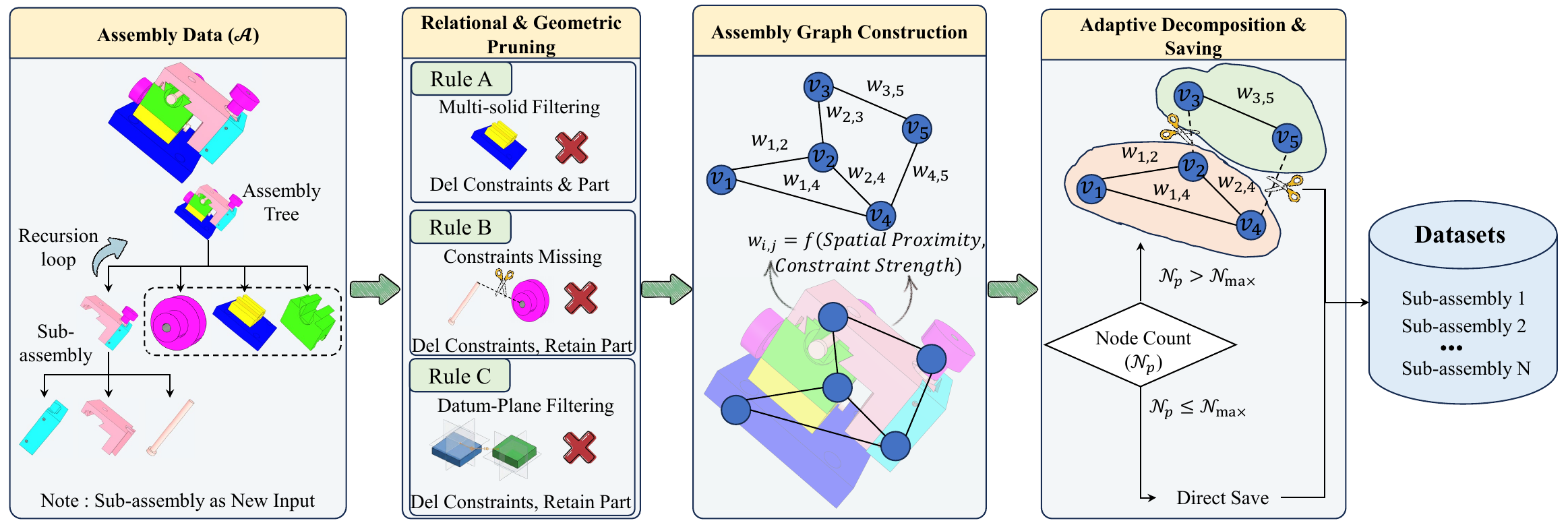}
	\caption{Overview of our data processing and subassembly mining pipeline.}
	\label{fig:data_pipeline} 
\end{figure*}

This section describes the dataset construction pipeline used to build \textsc{PrimAsm}, with an overview shown in Figure~\ref{fig:data_pipeline}.
Each source file represents a hierarchical SolidWorks assembly composed of part instances, nested subassemblies, and constraints defined by designers.
The pipeline exports each part as a STEP file and produces subassemblies that satisfy the prescribed size policy and carry retained primitive constraint annotations.
The subassembly mining procedure consists of four stages: recursive assembly-tree traversal, relational and geometric pruning, weighted constraint-graph construction, and adaptive graph decomposition.
The resulting subassemblies are subsequently converted into task instances for model training and evaluation.
Algorithm~\ref{alg:data-pipeline} summarizes the subassembly mining procedure, and the following subsections describe each stage in detail.

\subsection{Raw Data and Assembly Representation}
\label{sec:app-raw-data}

Each native SolidWorks assembly is represented by a feature tree that contains nested subassemblies, part instances, and constraints defined by designers.
For each constraint, the source file records its type, referenced boundary representation entities, and associated parameters.
The assembly placement data provide a homogeneous transformation matrix $\mathbf{T}_p \in \mathbb{R}^{4 \times 4}$ for each part instance, mapping its local coordinates to the global assembly frame.
These matrices are used only during dataset construction for subassembly mining and are never provided to the prediction model.

\paragraph{Data Availability.}
We will release the complete data-construction code and a processed example subset containing STEP geometry, face-level constraint annotations, and native-to-STEP entity mappings.
Native SolidWorks files remain subject to the terms of their original repositories and will not be redistributed.

\begin{algorithm}[t]
	\caption{Dataset construction pipeline for \textsc{PrimAsm}.}
	\label{alg:data-pipeline}
	\begin{algorithmic}[1]
		\REQUIRE Native SolidWorks assemblies $\{\mathcal{A}_i\}_{i=1}^{N_{\mathrm{asm}}}$ and size limits $N_{\min},N_{\max}$
		\ENSURE Subassemblies $\{\mathcal{S}_j\}$ with STEP geometry and retained constraint annotations
		
		\STATE \textbf{Stage 1: Recursive Assembly Tree Traversal}
		\FORALL{source assembly $\mathcal{A}_i$}
		\STATE Preserve its complete assembly tree and recursively traverse
		every assembly-tree node $n$
		\STATE Extract the directly contained part set
		$\mathcal{V}_{\mathrm{dir}}(n)$, together with its STEP geometry,
		constraints, and transformation matrices
		\IF{$\mathcal{V}_{\mathrm{dir}}(n)\neq\varnothing$}
		\STATE Register $\mathcal{V}_{\mathrm{dir}}(n)$ as a node-level graph
		input for Stages 2--4
		\ENDIF
		\ENDFOR
		
		\STATE \textbf{Stage 2: Relational and Geometric Pruning}
		\STATE Apply Rules~A, B, and C and retain only constraint types in $\mathcal{T}$
		
		\STATE \textbf{Stage 3: Weighted Constraint Graph Construction}
		\STATE Build $\mathcal{G}_{\mathrm{part}}
		=
		(\mathcal{V}_{\mathrm{part}},\mathcal{E}_{\mathrm{cstr}})$ and compute edge weights using Eq.~\eqref{eq:edge-weight}
		
		\STATE \textbf{Stage 4: Adaptive Graph Decomposition}
		\STATE Separate isolated nodes and identify connected components using breadth first search
		\FORALL{connected component $\mathcal{G}_k$ with $n_k=|\mathcal{V}_k|$}
		\IF{$n_k\leq N_{\max}$}
		\STATE Add $\mathcal{V}_k$ to the cluster set
		\ELSE
		\STATE Set $m_k=\lceil n_k/(0.8N_{\max})\rceil$ and partition $\mathcal{G}_k$ using METIS or the fallback method
		\ENDIF
		\ENDFOR
		\STATE Apply connectivity splitting, small cluster merging, recursive repartitioning, and spatial outlier reassignment
		\STATE Discard isolated parts and remove clusters without internal constraints
		\RETURN $\{\mathcal{S}_j\}$
	\end{algorithmic}
\end{algorithm}

\subsection{Subassembly Mining}
\subsubsection{Recursive Assembly Tree Traversal}
\label{sec:app-traversal}

We preserve and recursively traverse the complete tree of each source  assembly.
Every nested subassembly remains a node of this tree rather than being detached or flattened.
For graph construction and decomposition, each assembly-tree node defines a separate graph input comprising only the part instances directly contained in that node.
Its child subassemblies are subsequently visited as tree nodes and define their own graph inputs.
\subsubsection{Relational and Geometric Pruning} 
\label{sec:app-pruning}
The constraints extracted from the raw assemblies may contain invalid entries or constraint types that fall outside the scope of primitive geometric constraints.
We apply three filtering rules to remove these entries and then retain only the seven primitive constraint types in the complete \textsc{PrimAsm} vocabulary $\mathcal{T}$.

\textbf{Rule~A (Multiple Solid Body Filtering).} Each valid STEP file is expected to contain exactly one solid body representing a single mechanical part.
If an exported STEP file contains multiple disjoint solid bodies, we remove the corresponding part and all constraints involving it because the referenced entities cannot be assigned unambiguously to a single body.

\textbf{Rule~B (Missing Reference Filtering).} Each constraint is expected to reference exactly two participating parts, but assembly edits or suppressed components may leave one of these references unresolved.
If any constraint between a part pair $(P_i, P_j)$ has an unresolved reference, we discard all constraints associated with that pair because the remaining annotations may also be incomplete.

\textbf{Rule~C (Datum Plane Filtering).} CAD assemblies frequently contain datum planes such as the XY, YZ, and XZ planes, which assist the modeling process but do not correspond to physical boundary representation entities.
We remove every constraint that references at least one datum plane because these planes are construction entities rather than physical faces or edges in the exported geometry.

\textbf{Constraint Type Filtering.} After applying Rules~A, B, and C, we retain only constraints whose types belong to the seven-type vocabulary $\mathcal{T}$ of \textsc{PrimAsm}.
This step removes mate types such as \texttt{symmetric} and \texttt{linear\_coupler} because they describe compound or kinematic relations rather than a single primitive geometric relation.

\subsubsection{Weighted Constraint-Graph Construction} 
\label{sec:app-graph}
After pruning, each assembly-tree node $n$ defines an undirected weighted part-constraint graph
\begin{equation}
	\mathcal{G}_{\mathrm{part}}^{(n)}
	=
	\left(
	\mathcal{V}_{\mathrm{part}}^{(n)},
	\mathcal{E}_{\mathrm{cstr}}^{(n)}
	\right),
\end{equation}
where each node $v_i\in\mathcal{V}_{\mathrm{part}}^{(n)}$ represents a valid part instance and each edge $(v_i,v_j)\in\mathcal{E}_{\mathrm{cstr}}^{(n)}$ represents one or more retained constraints between parts $P_i$ and $P_j$.
The edge weight $w(v_i, v_j)$ combines the accumulated importance of the retained constraints with the spatial proximity of the two parts in the assembled configuration.
Let $\mathcal{C}_{(i,j)}$ denote the set of retained constraints between $P_i$ and $P_j$, let $\omega(c)$ denote the weight of constraint $c$, and let $d(v_i, v_j)$ denote the Euclidean distance between the global 3D centroids of the two parts.
For each node-level part graph $\mathcal{G}_{\mathrm{part}}^{(n)}$, we compute $l_{\mathrm{char}}$ as the median pairwise distance over all unordered pairs of valid part nodes.
\begin{equation}
	l_{\mathrm{char}}
	=
	\operatorname{median}
	\left\{
	d(v_i,v_j)
	\,\middle|\,
	v_i,v_j\in\mathcal{V}_{\mathrm{dir}}(n),
	\ i<j
	\right\}.
\end{equation}
If fewer than two valid part nodes are available or the median distance is zero, we use the numerical fallback $l_{\mathrm{char}}=1$.
The edge weight is defined as follows.
\begin{equation}
	\label{eq:edge-weight}
	w(v_i, v_j)
	=
	\underbrace{\sum_{c \in \mathcal{C}_{(i,j)}} \omega(c)}_{\text{constraint importance}}
	\cdot
	\underbrace{\exp\!\left(-\frac{d(v_i,v_j)}{l_{\text{char}}}\right)}_{\text{spatial proximity}}.
\end{equation}
The constraint weight $\omega(c)$ is assigned using a three level heuristic based on the geometric meaning of each constraint type.
The three weight levels are defined as follows.
\begin{equation}
	\label{eq:constraint-weight}
	\omega(c)
	=
	\begin{cases}
		3, & \text{if } t_c \in \{\textit{coincident},\textit{concentric},\textit{tangent}\}, \\
		2, & \text{if } t_c \in \{\textit{parallel},\textit{perpendicular}\}, \\
		1, & \text{if } t_c \in \{\textit{distance},\textit{angle}\}.
	\end{cases}
\end{equation}
Coincident, concentric, and tangent constraints receive the highest weight because they usually describe direct contact or shared geometric loci, while parallel and perpendicular constraints receive an intermediate weight and distance and angle constraints receive the base weight.
The spatial term assigns larger edge weights to nearby parts and encourages the subsequent graph decomposition to preserve spatially compact groups of related parts.

\begin{figure*}[!t]
	\centering
	\includegraphics[width=.8\textwidth]{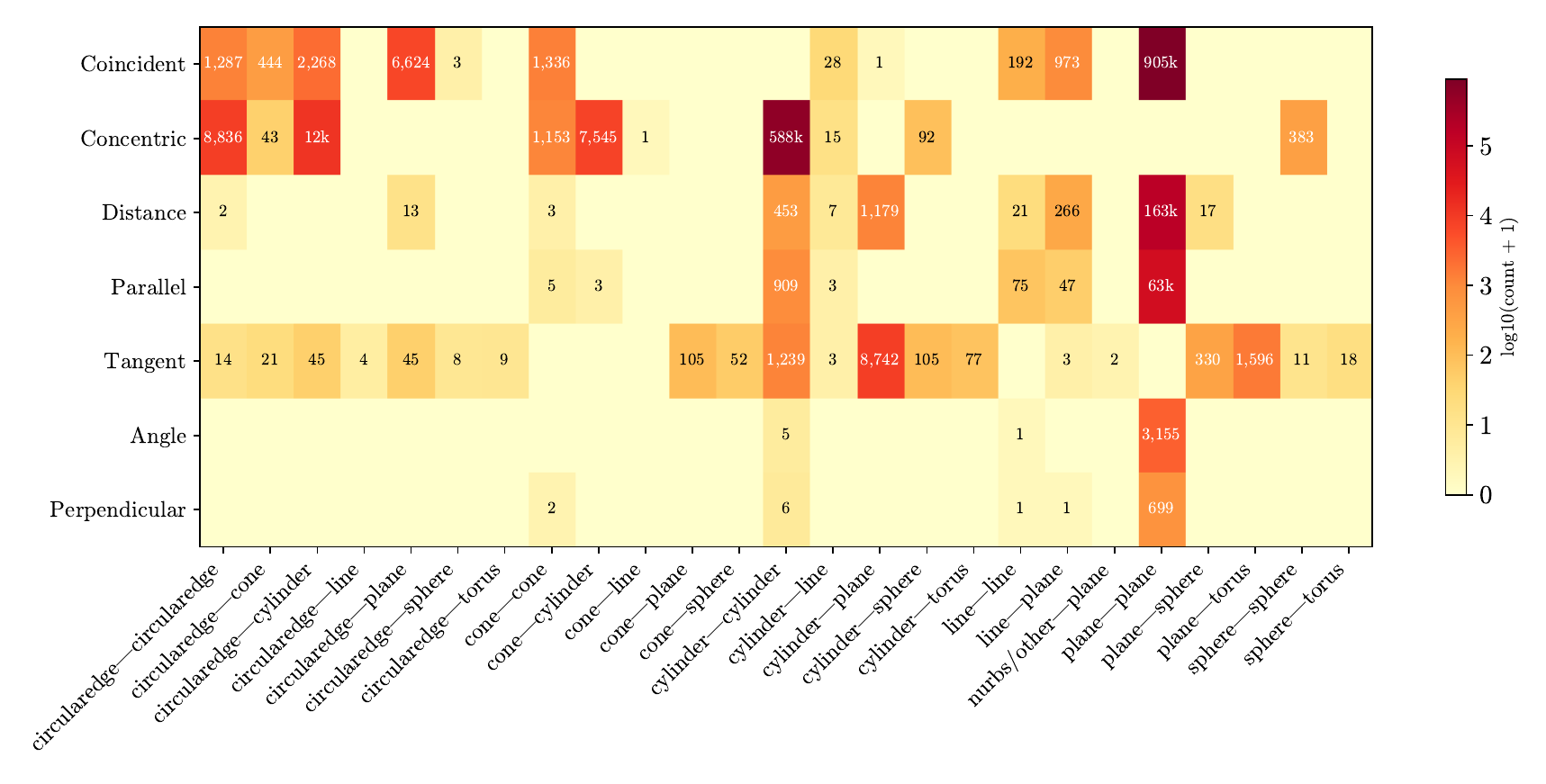}
	\caption{Log-scaled heatmap of constraint type versus entity-type pair frequency. Each cell shows the raw count; color intensity encodes $\log_{10}(\text{count}+1)$.}
	\label{fig:geo-heatmap}
\end{figure*}

\subsubsection{Adaptive Graph Decomposition} 
\label{sec:app-decomposition}
Industrial assemblies may contain hundreds or thousands of parts, which is beyond the practical input capacity of current models.
The decomposition stage partitions each weighted part-constraint graph $\mathcal{G}_{\mathrm{part}}^{(n)}$ into a collection of clusters $\{S_1,\ldots,S_m\}$ while minimizing the total weight of cut edges.
The upper bound $N_{\max}$ is treated as a hard constraint, whereas $N_{\min}$ is a preferred lower target enforced by the subsequent merging step whenever feasible.
The partition objective is defined as
\begin{equation}
	\label{eq:partition-objective}
	\begin{aligned}
		\min_{\{S_1,\ldots,S_m\}}
		\quad &
		\sum_{\substack{(v_i,v_j)\in\mathcal{E}_{\mathrm{cstr}}^{(n)} \\ \pi(v_i)\neq\pi(v_j)}}
		w(v_i,v_j), \\
		\text{subject to}
		\quad &
		1\leq |S_l|\leq N_{\max},
		\quad l\in\{1,\ldots,m\}.
	\end{aligned}
\end{equation}
Here $\pi(v_i)$ denotes the cluster assigned to node $v_i$.
We first separate isolated nodes that have no retained constraints and then identify the connected components of $\mathcal{G}_{\mathrm{part}}^{(n)}$ using breadth-first search.
For each connected component $\mathcal{G}_k$ with node set $\mathcal{V}_k$, we denote its number of parts by $n_k=|\mathcal{V}_k|$.
Each connected component with $n_k\leq N_{\max}$ is passed directly to the post-processing stage without further partitioning.
For each component with $n_k>N_{\max}$, the target number of partitions is defined as
\begin{equation}
	\label{eq:num-partitions}
	m_k
	=
	\left\lceil
	\frac{n_k}{0.8N_{\max}}
	\right\rceil.
\end{equation}
The factor $0.8$ reserves capacity for later cluster merging, after which METIS partitions $\mathcal{G}_k$ into $m_k$ clusters using the graph edge weights.

If METIS is unavailable or fails to partition a component, we use hierarchical clustering as a fallback.
The fallback algorithm initializes each part as an individual cluster and maintains a maximum heap containing the affinities between adjacent clusters.
At each iteration, the adjacent cluster pair with the highest affinity is selected, where the affinity is the total weight of the edges connecting the two clusters.
\begin{equation}
	\label{eq:cluster-affinity}
	A(S_a,S_b)
	=
	\sum_{\substack{v_i\in S_a,\;v_j\in S_b \\ (v_i,v_j)\in\mathcal{E}_{\mathrm{cstr}}^{(n)}}}
	w(v_i,v_j).
\end{equation}
The selected clusters are merged only if $|S_a|+|S_b|\leq N_{\max}$.
The fallback procedure terminates when no feasible cluster pair remains.
The partitions produced by METIS or the fallback procedure are subsequently refined through four postprocessing steps.

\textbf{Step~1 (Connectivity Enforcement).} We examine the connectivity of the constraint-bearing induced subgraph of each cluster using breadth-first search and split every disconnected constraint-bearing subgraph into its connected components.

\textbf{Step~2 (Small Cluster Merging).} For each cluster with $|S_l|<N_{\min}$, we consider the clusters connected to $S_l$ by at least one edge of $\mathcal{G}_{\mathrm{part}}^{(n)}$.
Let $\mathcal{N}(S_l)$ denote this adjacent-cluster set.
The feasible target set and the selected target cluster are defined as
\begin{equation}
	\label{eq:merge-target}
	\begin{aligned}
		\mathcal{N}_{f}(S_l)
		&=
		\left\{
		S_q\in\mathcal{N}(S_l)
		\,\middle|\,
		|S_l|+|S_q|\leq N_{\max}
		\right\}, \\
		S^\star
		&=
		\operatorname*{arg\,max}_{S_q\in\mathcal{N}_{f}(S_l)}
		A(S_l,S_q), \\
		S^\star
		&\leftarrow
		S^\star\cup S_l.
	\end{aligned}
\end{equation}
The update is applied only when $\mathcal{N}_{f}(S_l)\neq\varnothing$; otherwise, the small cluster is retained without merging.

\textbf{Step~3 (Large Cluster Repartitioning).} Any cluster that exceeds $N_{\max}$ after merging is recursively partitioned using the same decomposition procedure, with the recursion depth limited to three.
After the maximum recursion depth is reached, any cluster still exceeding $N_{\max}$ is forcibly split into groups containing at most $N_{\max}$ parts.
\begin{table}[t]
	\centering
	\resizebox{\columnwidth}{!}{
		\begin{tabular}{llrr}
			\toprule
			\textbf{Constraint Type} & \textbf{Geometry Combination} & \textbf{Count} & \textbf{Share} \\
			\midrule
			Coincident     & plane--plane                  & 905{,}968 & 98.6\% \\
			& circularedge--plane           &   6{,}624 &  0.7\% \\
			& circularedge--cylinder        &   2{,}268 &  0.2\% \\
			\midrule
			Concentric     & cylinder--cylinder            & 588{,}994 & 95.1\% \\
			& circularedge--cylinder        &  12{,}014 &  1.9\% \\
			& circularedge--circularedge    &   8{,}836 &  1.4\% \\
			\midrule
			Distance       & plane--plane                  & 163{,}203 & 98.8\% \\
			& cylinder--plane               &   1{,}179 &  0.7\% \\
			& cylinder--cylinder            &     453   &  0.3\% \\
			\midrule
			Parallel       & plane--plane                  &  63{,}602 & 98.4\% \\
			& cylinder--cylinder            &     909   &  1.4\% \\
			& line--line                    &      75   &  0.1\% \\
			\midrule
			Tangent        & cylinder--plane               &   8{,}742 & 70.3\% \\
			& plane--torus                  &   1{,}596 & 12.8\% \\
			& cylinder--cylinder            &   1{,}239 & 10.0\% \\
			\midrule
			Angle          & plane--plane                  &   3{,}155 & 99.8\% \\
			& cylinder--cylinder            &       5   &  0.2\% \\
			& line--line                    &       1   &  0.0\% \\
			\midrule
			Perpendicular  & plane--plane                  &     699   & 98.6\% \\
			& cylinder--cylinder            &       6   &  0.8\% \\
			& cone--cone                    &       2   &  0.3\% \\
			\bottomrule
	\end{tabular}}
	\caption{
		The three most frequent entity-type combinations for each constraint type in the complete seven-type annotations, before filtering to the five-type face-level experimental subset.
		Entity labels include both B-Rep faces and edges, and ``Share'' denotes the fraction within each constraint type.
	}
	\label{tab:geo-combo}
\end{table}
\textbf{Step~4 (Spatial Outlier Reassignment).} For each cluster, we define its spatial centroid and mean radial distance as follows.
For each part node $v_i$, let
$\mathbf{c}_i^{\mathrm{asm}}\in\mathbb{R}^{3}$ denote the centroid of
its corresponding part instance in the global assembly coordinate
system, obtained by transforming the part centroid from its local
coordinate system using $\mathbf{T}_{p_i}$. We define
\begin{equation}
	d(v_i,v_j)
	=
	\left\|
	\mathbf{c}_i^{\mathrm{asm}}
	-
	\mathbf{c}_j^{\mathrm{asm}}
	\right\|_2.
\end{equation}
For each cluster $S_l$, its spatial centroid and mean radial distance
are then defined as
\begin{equation}
	\label{eq:cluster-centroid}
	\begin{aligned}
		\boldsymbol{\mu}(S_l)
		&=
		\frac{1}{|S_l|}
		\sum_{v_i\in S_l}
		\mathbf{c}_i^{\mathrm{asm}}, \\
		\bar{r}(S_l)
		&=
		\frac{1}{|S_l|}
		\sum_{v_i\in S_l}
		\left\|
		\mathbf{c}_i^{\mathrm{asm}}
		-
		\boldsymbol{\mu}(S_l)
		\right\|_2.
	\end{aligned}
\end{equation}
A part $v_i\in S_l$ is identified as a spatial outlier when both of the following conditions hold:
\begin{equation}
	\label{eq:spatial-outlier}
	\begin{aligned}
		\left\|
		\mathbf{c}_i^{\mathrm{asm}}
		-
		\boldsymbol{\mu}(S_l)
		\right\|_2
		&>
		2.5\bar{r}(S_l)
		\\
		\text{and}\qquad
		\left\|
		\mathbf{c}_i^{\mathrm{asm}}
		-
		\boldsymbol{\mu}(S_l)
		\right\|_2
		&>
		\alpha_{\text{out}}l_{\text{char}}.
	\end{aligned}
\end{equation}
Among the adjacent clusters that would remain within the upper size limit after reassignment, the target cluster is selected by minimizing the distance between $\mathbf{c}_i^{\mathrm{asm}}$ and the candidate cluster centroid.
Each detected outlier is reassigned to the selected cluster.
The relative threshold identifies parts that deviate from their current clusters, whereas the absolute threshold reduces false detections in spatially compact assemblies.
After post-processing, the isolated parts separated before graph decomposition are discarded and excluded from the resulting subassemblies.
Subassemblies that contain no retained internal constraints are removed from the final dataset because they provide no positive supervision for constraint prediction.
The resulting subassemblies are subsequently used to construct the part pair samples for model training and evaluation.

\subsubsection{Part-Pair Task Deduplication and Data Splitting}
At the task-instance level, duplicate samples generated for the same unordered pair of part instances within one source assembly are removed.
Two samples are considered duplicates when they contain the same two part-instance identifiers, regardless of order.
We retain one task instance per unordered part pair and group all retained face-level constraints between the two parts into its ground-truth set $\mathcal{C}^{*}$.
Repeated occurrences of the same part file remain distinct when their part-instance identifiers differ.
Source assemblies are assigned to the training, validation, and test sets in an 80\%/10\%/10\% ratio.
Every descendant subassembly and part-pair instance inherits the split of its source assembly.

\subsection{Dataset Overview} 
\label{sec:app-overview}
After the complete processing pipeline, \textsc{PrimAsm} contains 154K subassemblies, 884K part instances, and 1.8M designer-authored primitive constraint instances across seven canonical types.
Each occurrence of a part in a source assembly is counted as a separate part instance, even when multiple occurrences reference the same underlying part geometry.
Each retained native constraint record is counted once, and all dataset statistics use these part-instance and constraint-instance counting units.

Unless stated otherwise, the statistics in this section are computed from the complete seven-type annotations, which include constraints associated with B-Rep faces and edges.
Across these annotations, 98.13\% of the retained constraint instances reference two B-Rep faces.
For the prediction experiments, we construct a face-level subset by retaining only constraints in $\mathcal{T}_{\mathrm{task}}$ whose two referenced entities are B-Rep faces.
Constraints involving circular edges, line entities, or other edge entities remain part of the complete dataset but are excluded from model training and evaluation; no edge-to-face remapping is performed.

\subsection{Constraint Type and Entity Statistics} 
\label{sec:app-cstr-stats}
\begin{figure*}[t]
	\centering
	\begin{subfigure}[t]{0.36\textwidth}
		\centering
		\includegraphics[width=\linewidth]{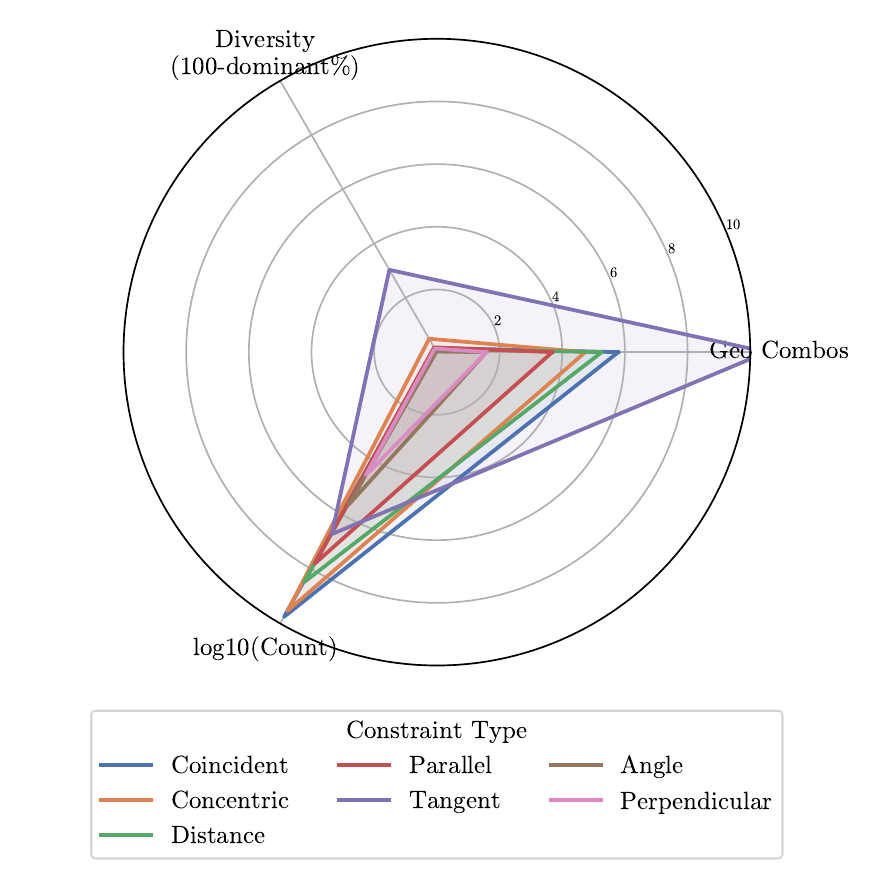}
		\caption{Geometric diversity profile.}
		\label{fig:radar-geo}
	\end{subfigure}
	\hfill
	\begin{subfigure}[t]{0.58\textwidth}
		\centering
		\includegraphics[width=\linewidth]{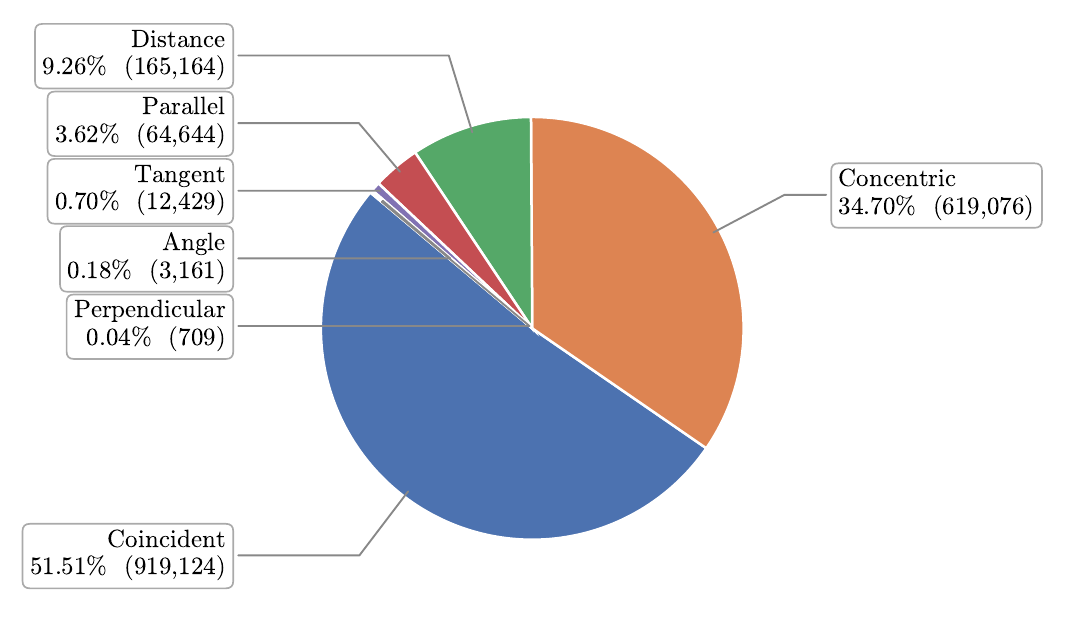}
		\caption{Constraint type distribution.}
		\label{fig:constraint-type-pie}
	\end{subfigure}
	
	\caption{Statistics of primitive constraint types in \textsc{PrimAsm}. 
		(a) compares the geometric diversity and frequency profile of each constraint type, while 
		(b) shows the overall distribution of constraint categories.}
	\label{fig:constraint-statistics}
\end{figure*}

The seven primitive constraint types in \textsc{PrimAsm} exhibit a pronounced long tail in their frequency distribution, as shown in Figure~\ref{fig:constraint-type-pie}.
Coincident and concentric constraints account for $86.21\%$ of all annotations, while distance and parallel constraints account for another $12.88\%$.
Tangent, angle, and perpendicular constraints each represent less than $1\%$ of the annotations, resulting in substantial class imbalance.
The constraint types also show clear associations with the B-Rep entity types of their participating faces and edges.
Figure~\ref{fig:geo-heatmap} presents the joint frequencies of constraint types and entity type pairs using a logarithmic color scale.
Concentric and coincident constraints are dominated by cylinder to cylinder and plane to plane pairs, respectively, while tangent constraints exhibit a more diverse entity distribution.
Table~\ref{tab:geo-combo} lists the three most frequent entity type combinations for each constraint type, while Figure~\ref{fig:radar-geo} compares their combination coverage, diversity index $1-p_{\max}$, and logarithmic total frequency.

\begin{figure*}[t]
	\centering
	\begin{subfigure}[t]{0.4\textwidth}
		\centering
		\includegraphics[width=\linewidth]{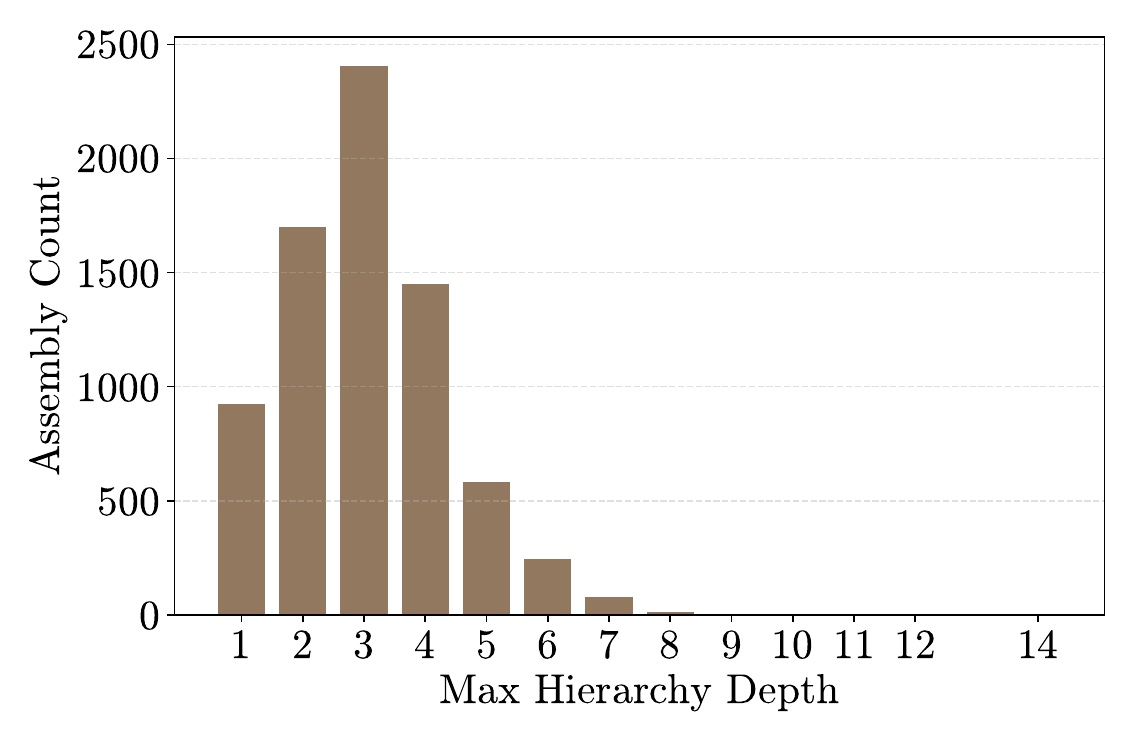}
		\caption{Maximum hierarchy depth}
		\label{fig:max-depth}
	\end{subfigure}
	\hfill
	\begin{subfigure}[t]{0.56\textwidth}
		\centering
		\includegraphics[width=\linewidth]{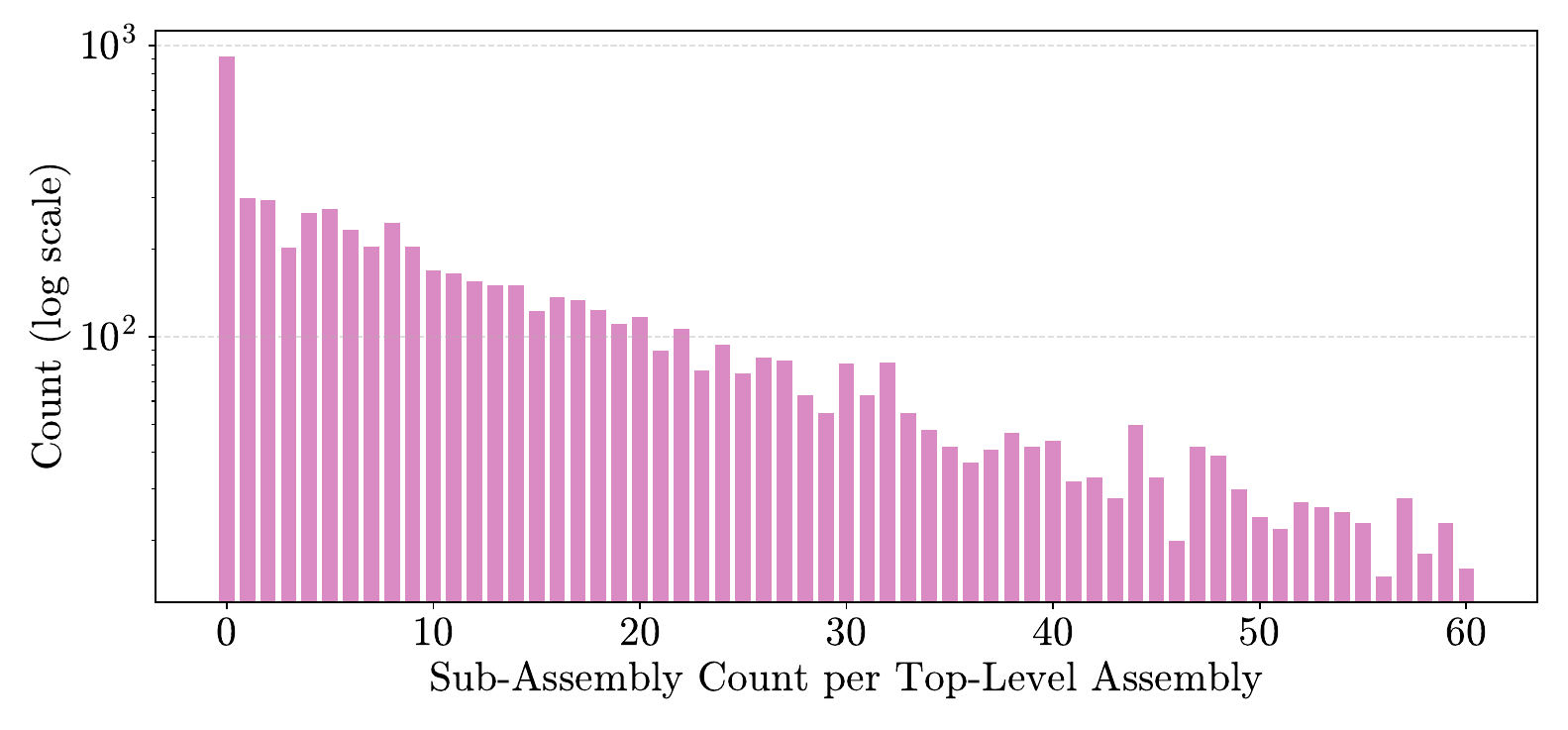}
		\caption{Subassembly count per tree}
		\label{fig:subasm-count}
	\end{subfigure}
	\caption{Assembly hierarchy statistics. (a)~Distribution of the maximum hierarchy depth of each assembly tree. (b)~Distribution of the number of sub-assembly nodes per assembly tree.}
	\label{fig:hierarchy-stats}
\end{figure*}

\subsection{Assembly Hierarchy Statistics}
\label{sec:app-hierarchy-stats}
Figure~\ref{fig:hierarchy-stats} characterizes the hierarchical structure of the source assemblies using the maximum depth of each assembly tree and the number of subassembly nodes in each tree.
Most assembly trees have a maximum depth of two to four levels, indicating that their hierarchical structures are generally shallow.
The number of subassembly nodes follows a right-skewed distribution, with most assembly trees containing fewer than ten subassemblies and a small number containing more than fifty.

\subsection{Subassembly Structure Statistics}
\label{sec:app-subasm-stats}

\begin{figure*}[t]
	\centering
	\begin{subfigure}[t]{0.3\textwidth}
		\centering
		\includegraphics[width=\linewidth]{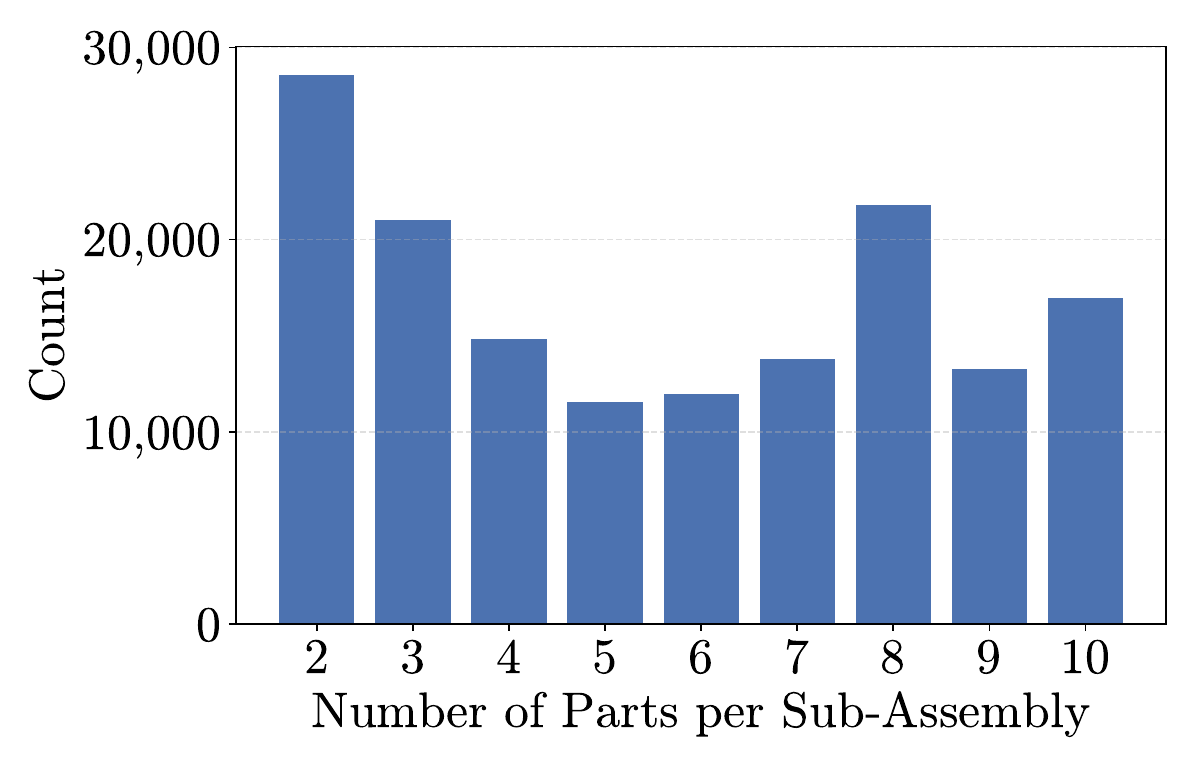}
		\caption{Part count}
		\label{fig:part-count}
	\end{subfigure}
	\hfill
	\begin{subfigure}[t]{0.36\textwidth}
		\centering
		\includegraphics[width=\linewidth]{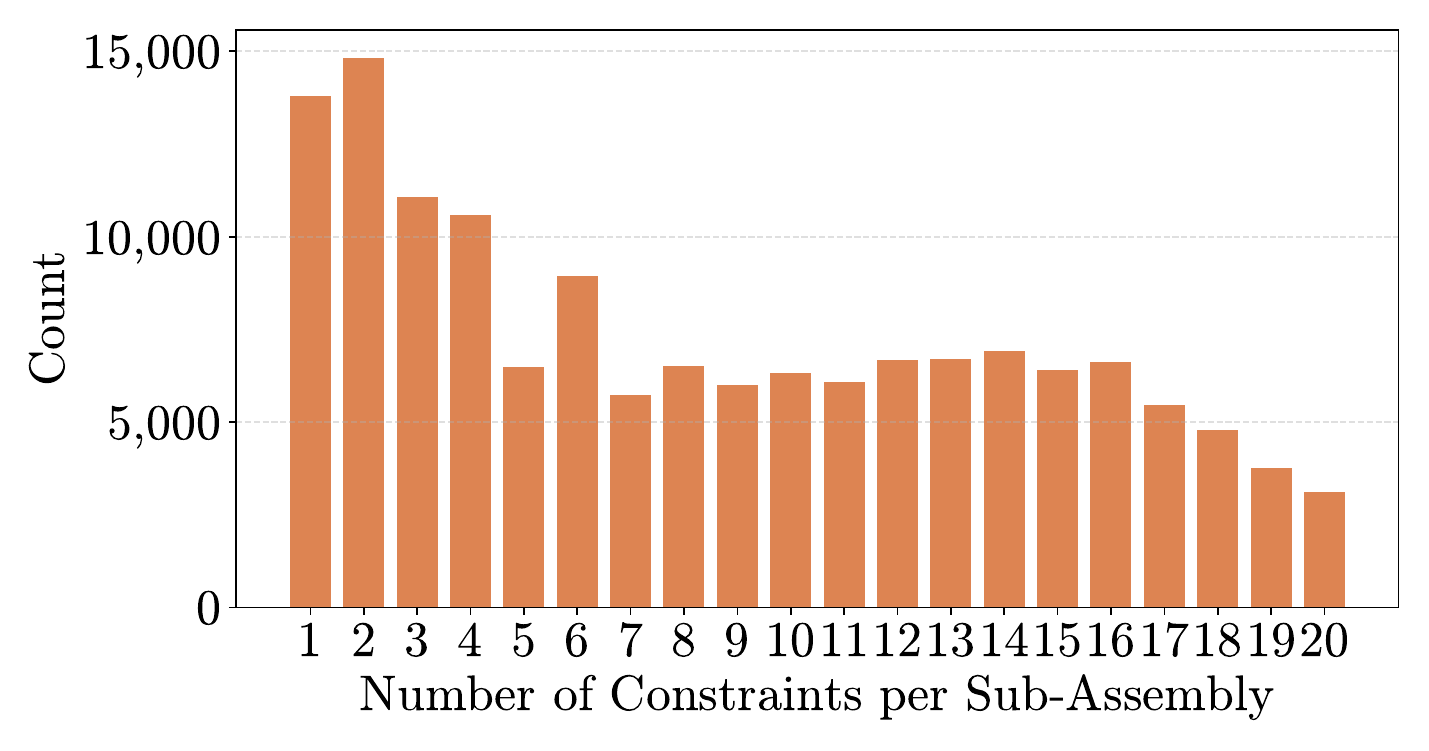}
		\caption{Constraint count}
		\label{fig:constraint-count}
	\end{subfigure}
	\hfill
	\begin{subfigure}[t]{0.3\textwidth}
		\centering
		\includegraphics[width=\linewidth]{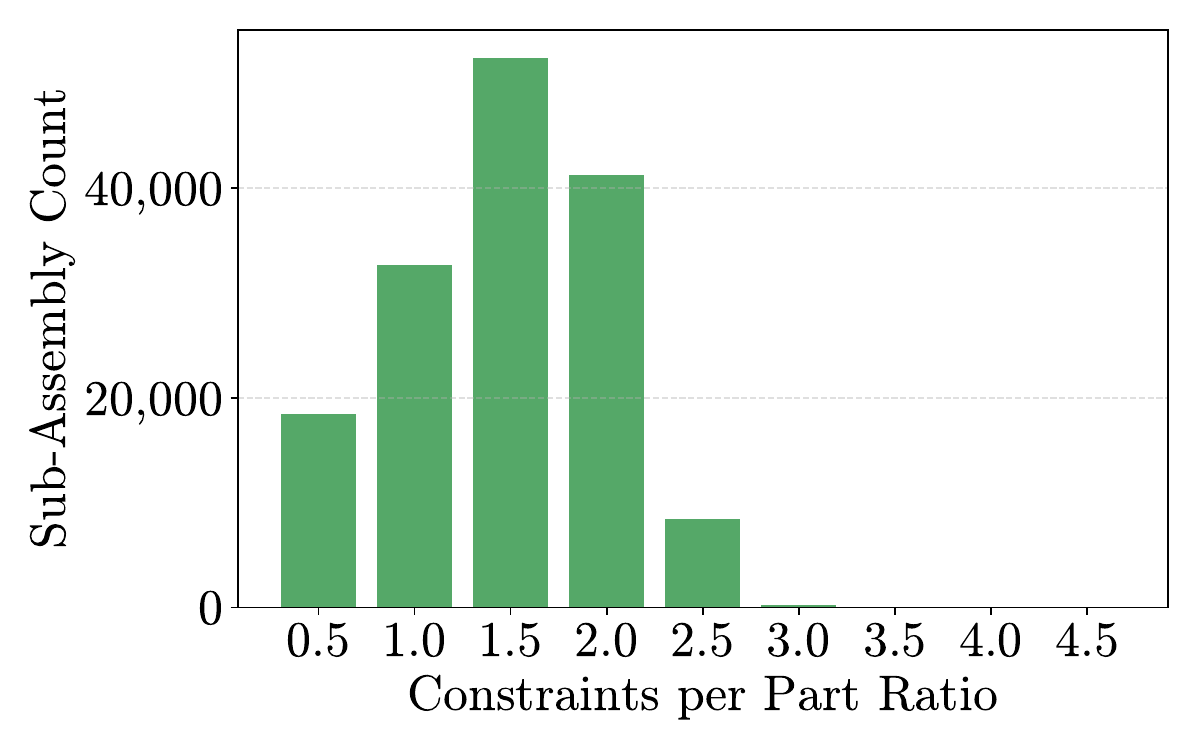}
		\caption{Constraint-to-part ratio}
		\label{fig:constraint-part-ratio}
	\end{subfigure}
	\caption{Internal structure of subassemblies in \textsc{PrimAsm}. (a)~Distribution of part counts per subassembly. (b)~Distribution of internal constraint counts (truncated at 20). (c)~Distribution of the constraint-to-part ratio.}
	\label{fig:subasm-internal}
\end{figure*}

This section characterizes the structural properties of the subassemblies produced by the decomposition pipeline.
Figure~\ref{fig:subasm-internal} reports the distributions of part count, internal constraint count, and constraint-to-part ratio for the generated subassemblies.
The part-count distribution is dominated by small subassemblies, showing that the decomposition procedure produces samples with manageable numbers of parts.
The internal-constraint-count distribution is long-tailed, with most subassemblies containing relatively few constraints and a smaller number containing more than twenty.
The constraint-to-part ratio measures annotation density, with larger values indicating that more constraints are recorded relative to the number of parts.

\begin{figure*}[t]
	\centering
	\begin{subfigure}[t]{0.51\textwidth}
		\centering
		\includegraphics[width=\linewidth]{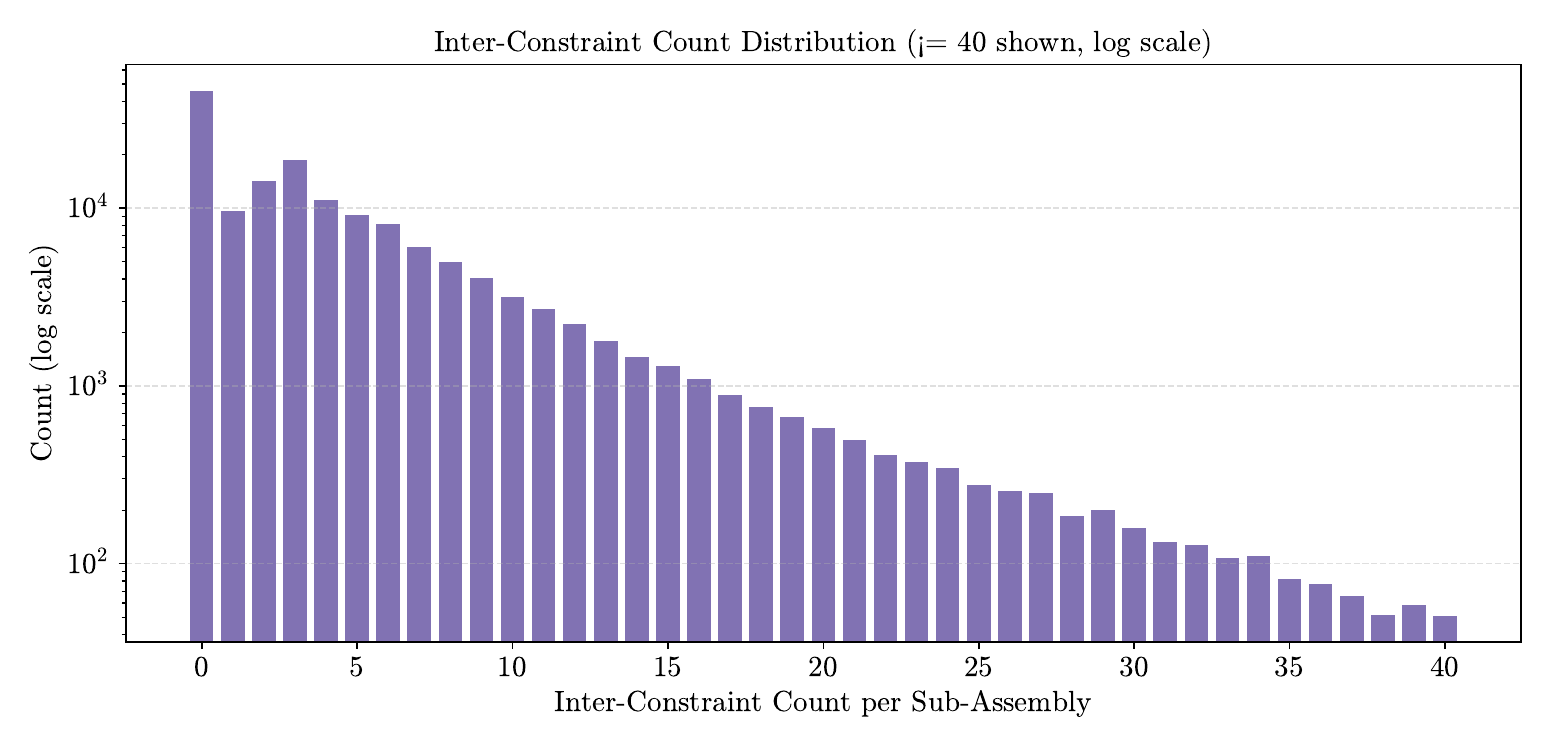}
		\caption{Cross-boundary constraint count}
		\label{fig:inter-constraint}
	\end{subfigure}
	\hfill
	\begin{subfigure}[t]{0.45\textwidth}
		\centering
		\includegraphics[width=\linewidth]{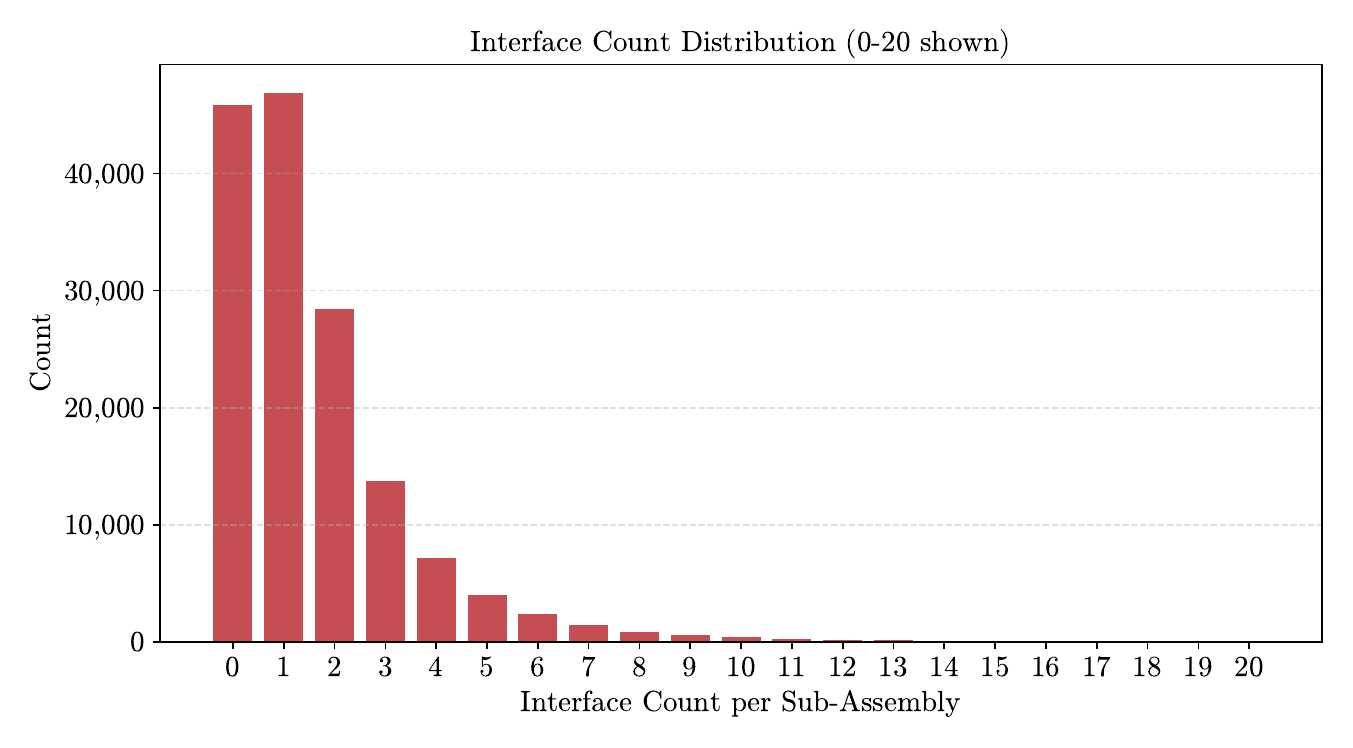}
		\caption{Interface count}
		\label{fig:interface-count}
	\end{subfigure}
	\caption{Inter-subassembly coupling in \textsc{PrimAsm}. (a)~Distribution of the number of constraints crossing subassembly boundaries. (b)~Distribution of the number of distinct neighboring subassemblies.}
	\label{fig:subasm-coupling}
\end{figure*}

Figure~\ref{fig:subasm-coupling} characterizes the coupling between subassemblies using the number of constraints that cross subassembly boundaries and the interface count.
The interface count is defined as the number of neighboring subassemblies connected to a given subassembly by at least one constraint.
Most subassemblies are connected to fewer than five neighbors, while a small fraction are connected to ten or more neighboring subassemblies.

\subsection{Constraint Graph Topology}
\label{sec:app-graph-stats}

\begin{figure*}[t]
	\centering
	\begin{subfigure}[t]{0.47\textwidth}
		\centering
		\includegraphics[width=\linewidth]{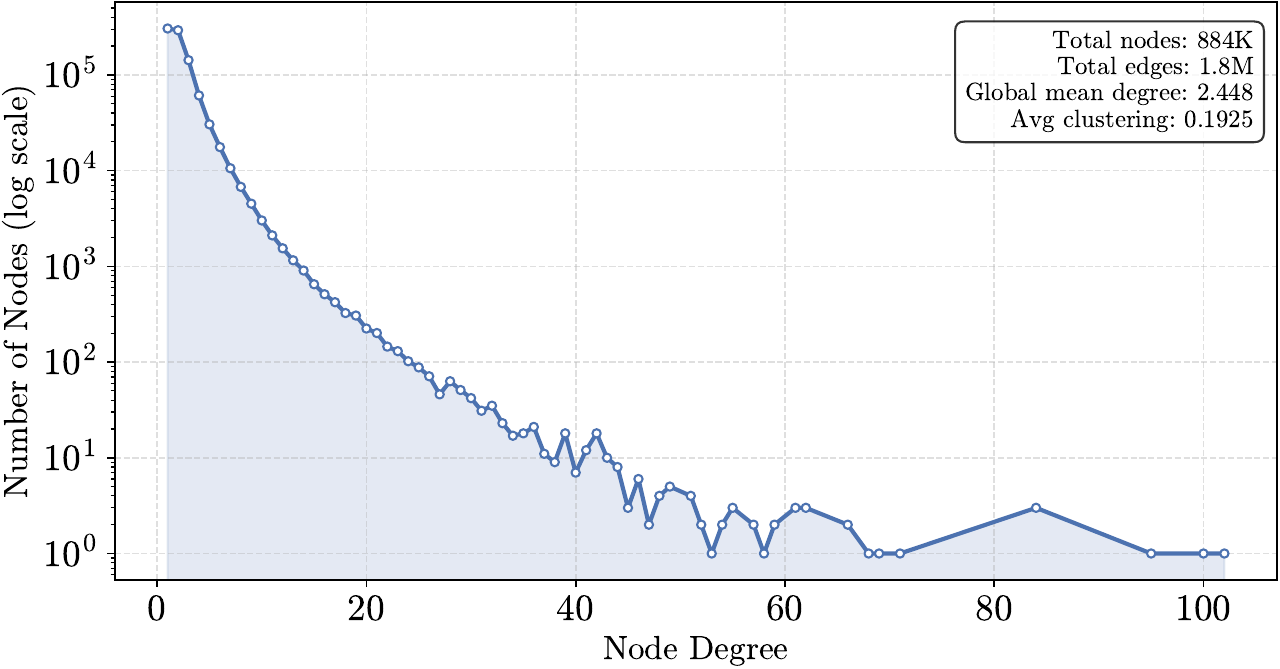}
		\caption{Overall degree distribution.}
		\label{fig:degree-dist}
	\end{subfigure}
	\hfill
	\begin{subfigure}[t]{0.49\textwidth}
		\centering
		\includegraphics[width=\linewidth]{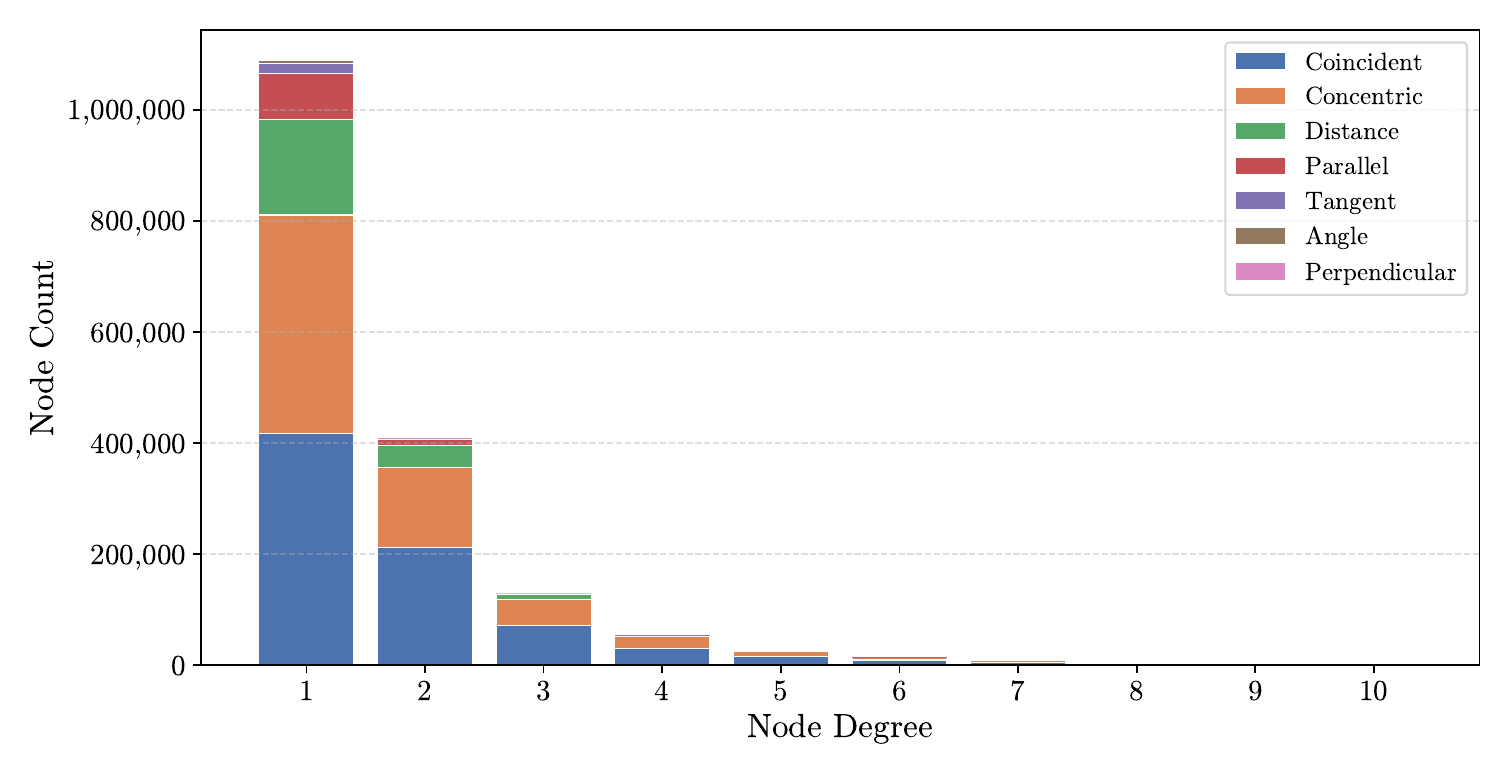}
		\caption{Per-type decomposition.}
		\label{fig:degree-by-type}
	\end{subfigure}
	\caption{
		Constraint-graph degree statistics:
		(a) overall distribution and
		(b) per-type decomposition for degrees 1--10.
	}
	\label{fig:degree-analysis}
\end{figure*}

We analyze the topology of the weighted constraint graphs, where nodes represent part instances and edges represent constrained part pairs.
Figure~\ref{fig:degree-analysis} presents the overall degree distribution and its decomposition by constraint type together with the main graph statistics.
Most parts have relatively few constrained neighbors, while a small number are connected to many other parts.

\begin{figure*}[t]
	\centering
	\begin{subfigure}[t]{0.48\textwidth}
		\centering
		\includegraphics[width=\linewidth]{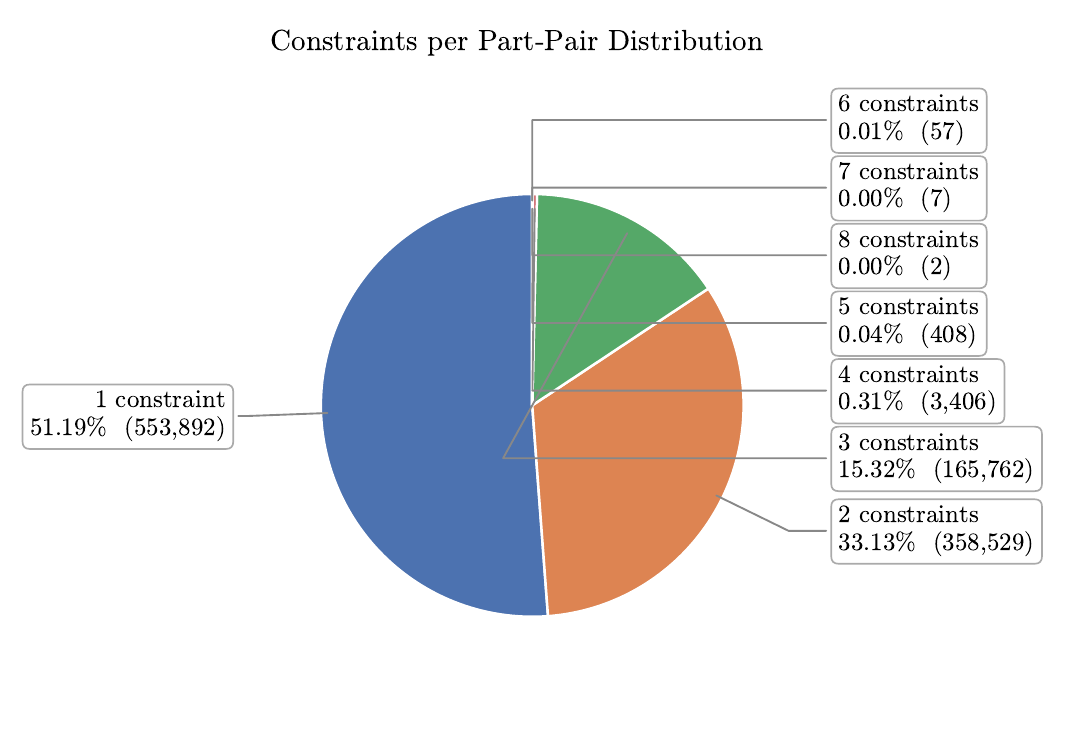}
		\caption{Constraints per pair}
		\label{fig:pair-count}
	\end{subfigure}
	\hfill
	\begin{subfigure}[t]{0.50\textwidth}
		\centering
		\includegraphics[width=\linewidth]{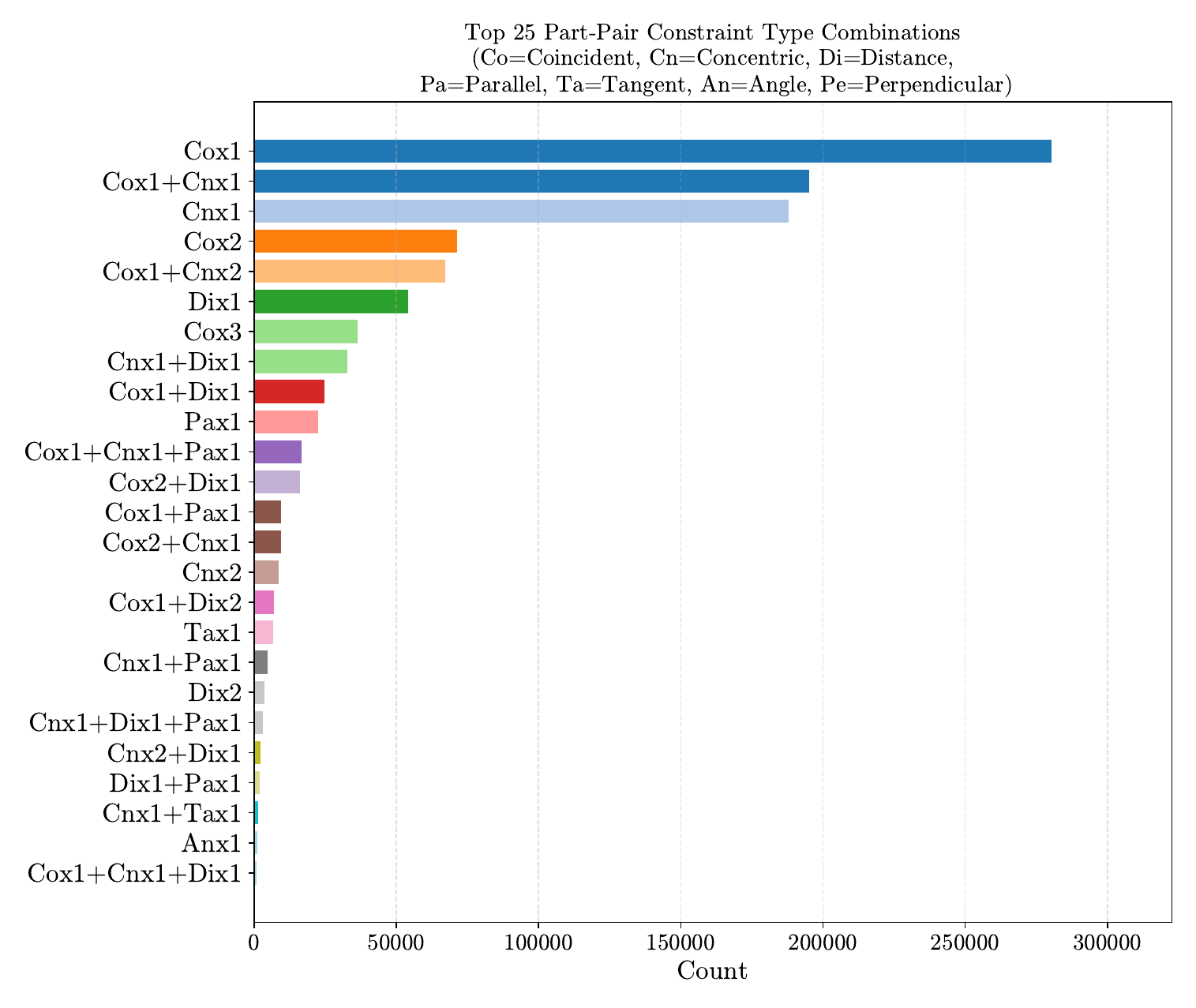}
		\caption{Top-25 type combinations}
		\label{fig:pair-combos}
	\end{subfigure}
	\caption{Constraint multiplicity between part pairs. (a)~Distribution of the number of constraints per part pair. (b)~Top-25 most frequent constraint-type combinations across all part pairs.}
	\label{fig:pair-multiplicity}
\end{figure*}

Figure~\ref{fig:pair-multiplicity} presents the number of constraints between each part pair and the most frequent constraint-type combinations.
Across the complete seven-type annotations, 51.2\% of part pairs are connected by a single constraint, 33.1\% by two, and 15.7\% by three or more.
The most frequent patterns are a single coincident constraint and the combination of coincident and concentric constraints.
The face-level evaluation track exhibits a different distribution (Table~\ref{tab:input-complexity}).

\begin{figure*}[t]
	\centering
	\begin{subfigure}[t]{0.46\textwidth}
		\centering
		\includegraphics[width=\linewidth]{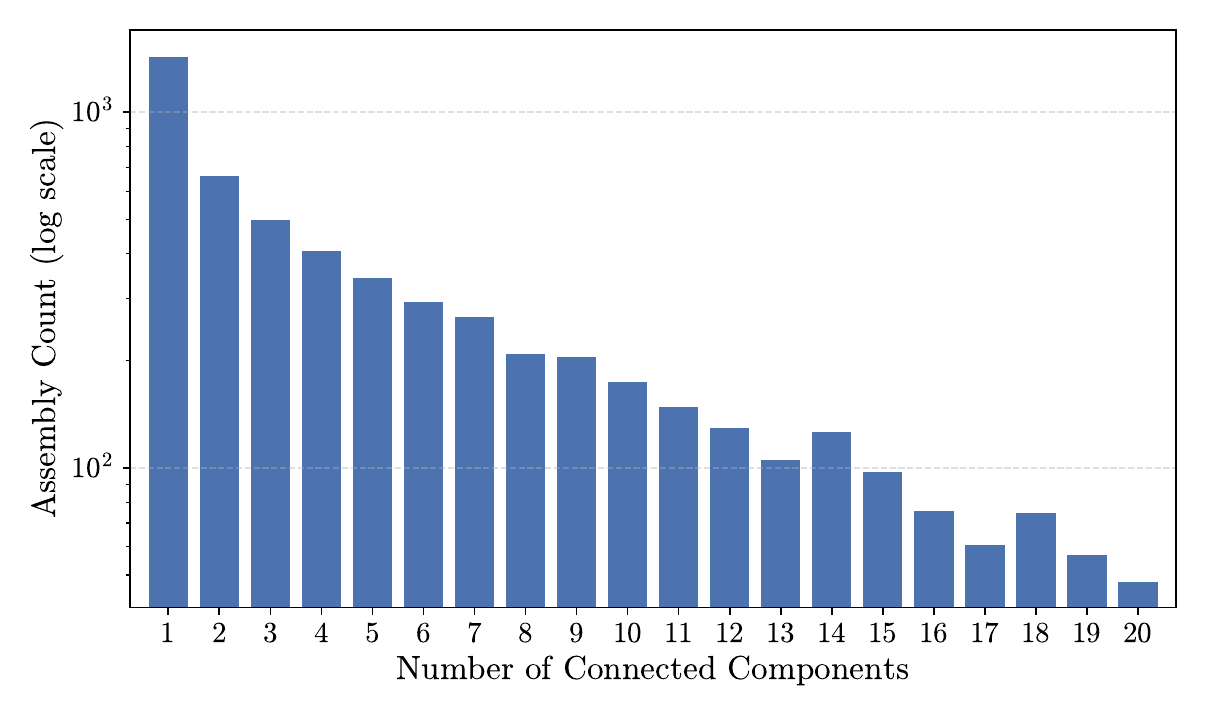}
		\caption{Components per graph}
		\label{fig:num-components}
	\end{subfigure}
	\hfill
	\begin{subfigure}[t]{0.50\textwidth}
		\centering
		\includegraphics[width=\linewidth]{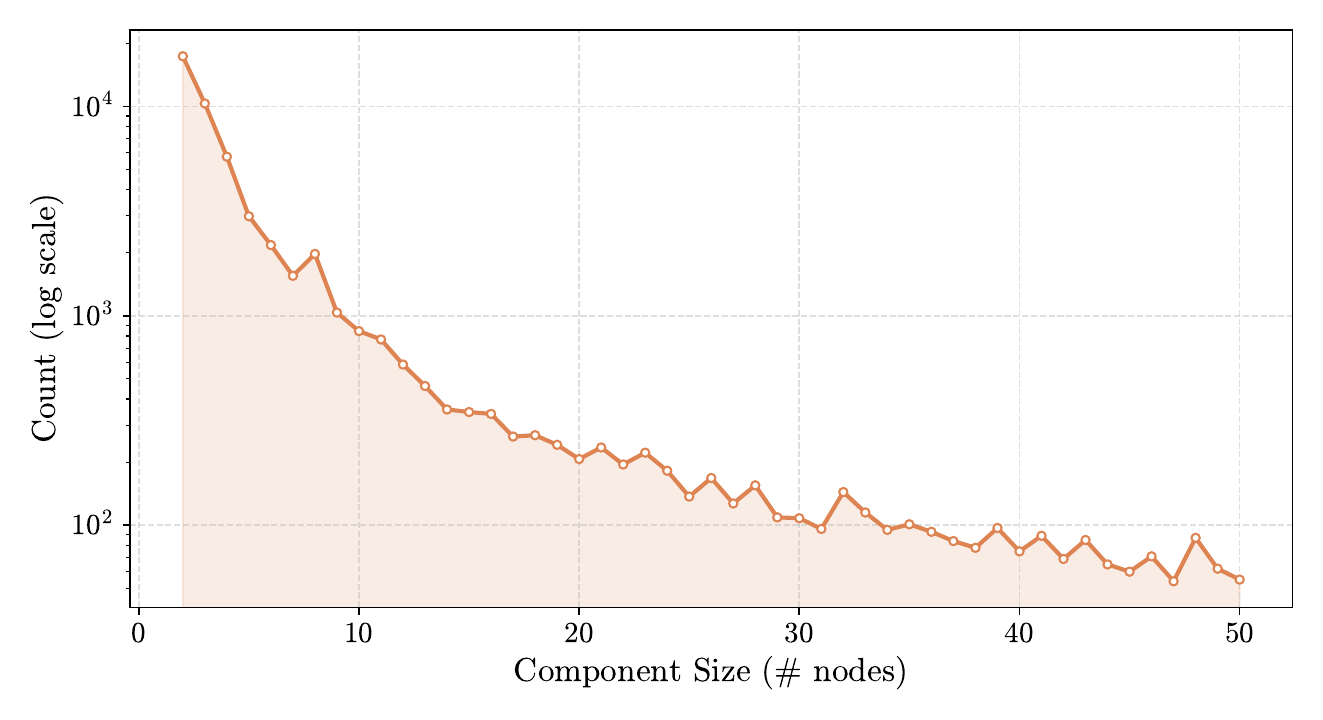}
		\caption{Component size}
		\label{fig:component-size}
	\end{subfigure}
	\caption{
		Constraint-graph connectivity:
		(a) connected-component count per graph and
		(b) component-size distribution.
	}
	\label{fig:connectivity}
\end{figure*}

Figure~\ref{fig:connectivity} presents the number of connected components in each constraint graph and the size distribution of these components.
Most constraint graphs are connected, while some contain multiple components with a long-tailed size distribution.

\subsection{Part Geometry Statistics}
\label{sec:app-geo-stats}

\begin{figure}[t]
	\centering
	\includegraphics[width=\columnwidth]{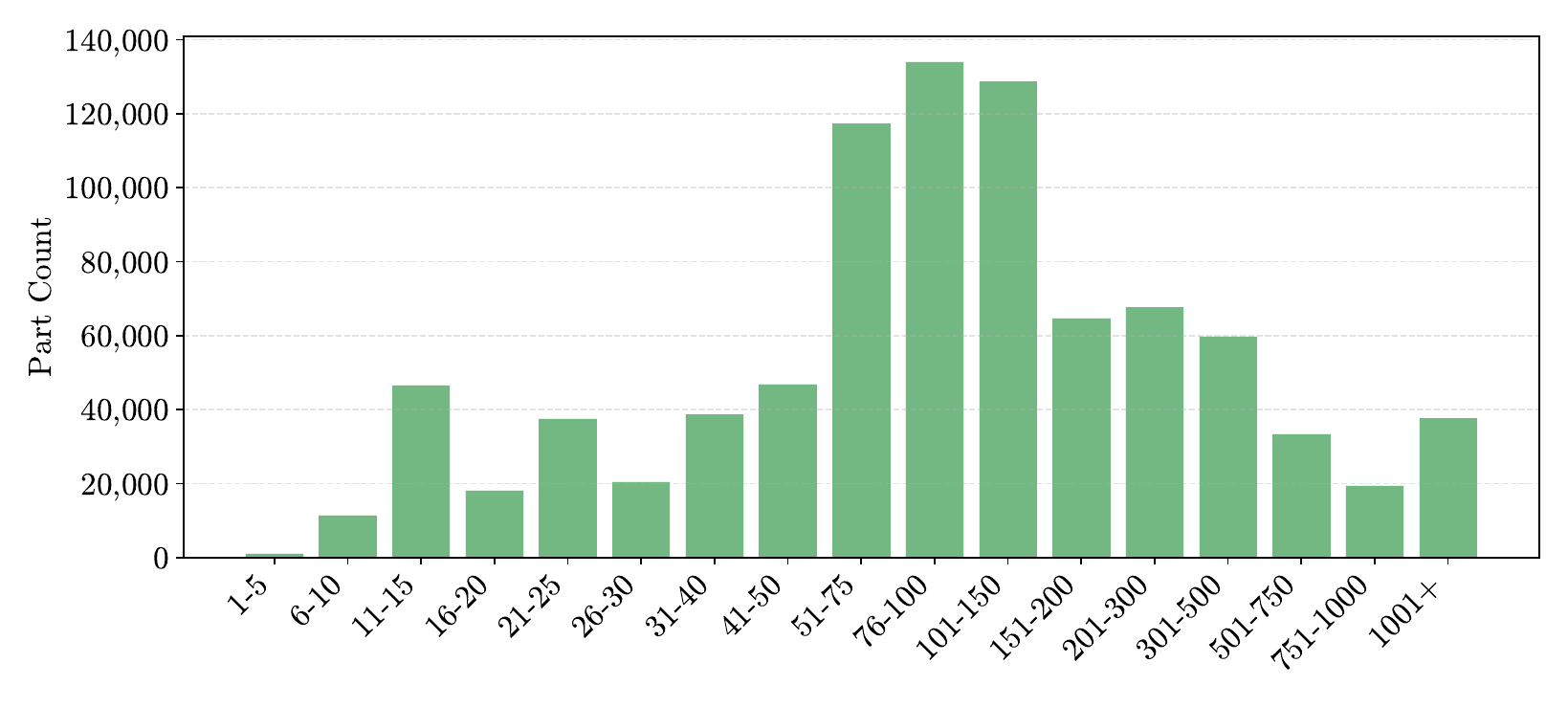}
	\caption{Per-part edge-count distribution using grouped intervals. The corresponding face-count distribution is shown in Figure~\ref{fig:stats_distribution}i of the main paper.}
	\label{fig:edge-count}
\end{figure}

This section analyzes the geometric complexity of parts that participate in at least one retained constraint.
Figure~\ref{fig:edge-count} presents the per-part edge-count distribution, while the corresponding face-count distribution is shown in Figure~\ref{fig:stats_parts} of the main paper.
Both distributions have long tails, showing that the dataset contains geometrically simple parts as well as parts with hundreds or thousands of B-Rep entities.
This variation requires the model input pipeline to accommodate a wide range of B-Rep sizes.

\begin{figure*}[t]
	\centering
	\begin{subfigure}[t]{0.50\textwidth}
		\centering
		\includegraphics[width=\linewidth]{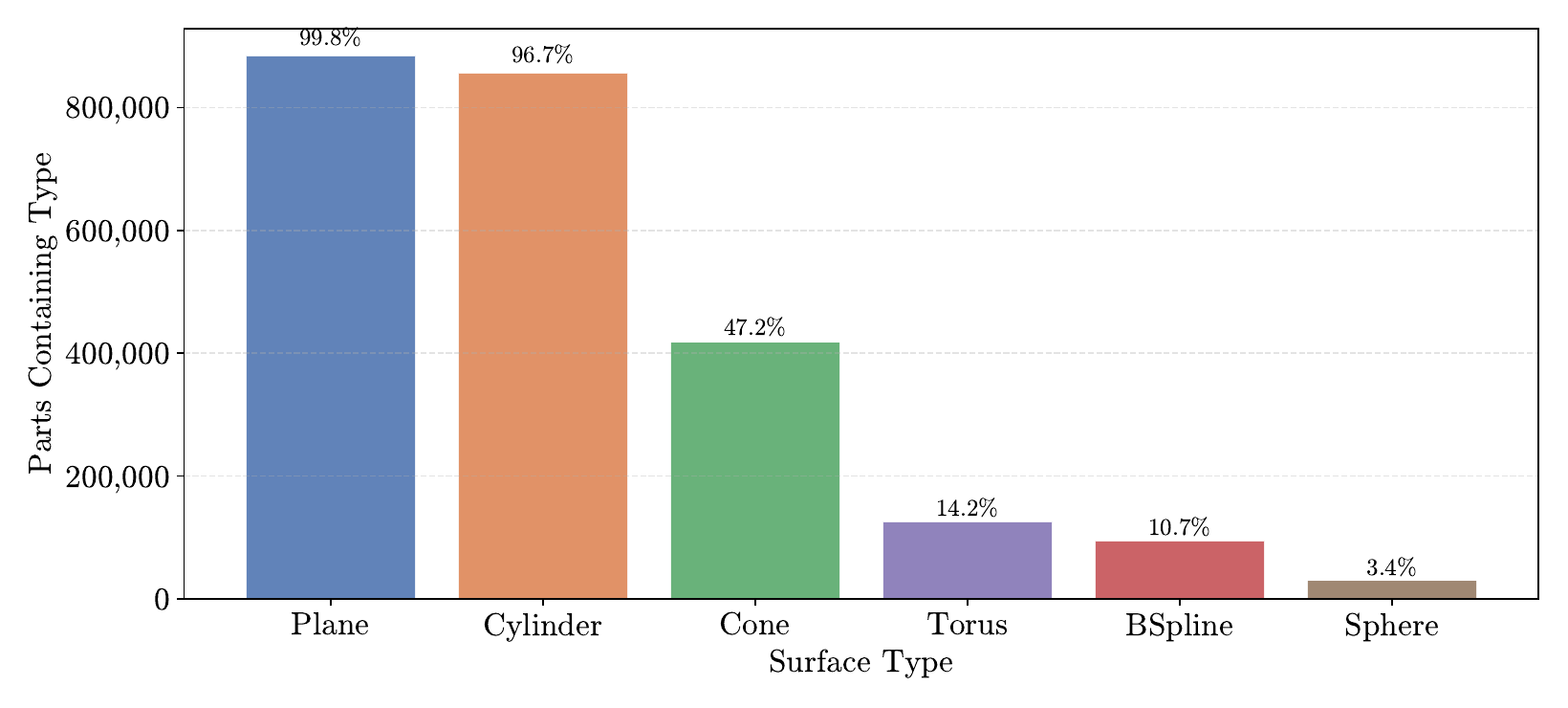}
		\caption{Surface type occurrence}
		\label{fig:surf-occurrence}
	\end{subfigure}
	\hfill
	\begin{subfigure}[t]{0.46\textwidth}
		\centering
		\includegraphics[width=\linewidth]{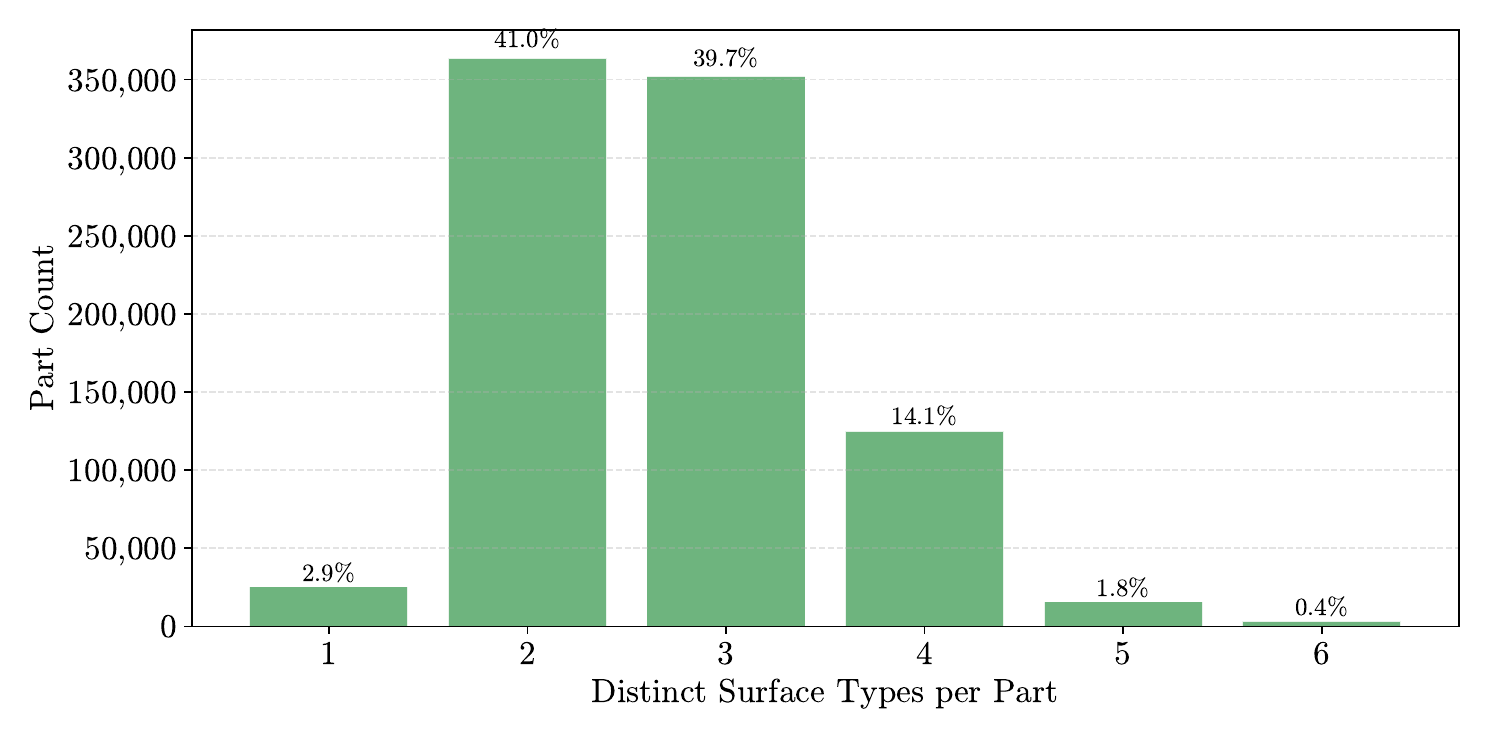}
		\caption{Surface type diversity}
		\label{fig:surf-diversity}
	\end{subfigure}
	\caption{Surface-type composition of parts. (a)~Fraction of parts containing each analytic surface type. (b)~Distribution of the number of distinct surface types per part.}
	\label{fig:surf-type}
\end{figure*}

Figure~\ref{fig:surf-type} presents the occurrence frequency of each surface type and the number of distinct surface types per part.
Planar and cylindrical surfaces are the most common, whereas conical, spherical, toroidal, and freeform surfaces occur less frequently.
Most parts contain two or three distinct surface types, indicating limited geometric diversity within individual parts.

\begin{figure*}[t]
	\centering
	\includegraphics[width=0.75\textwidth]{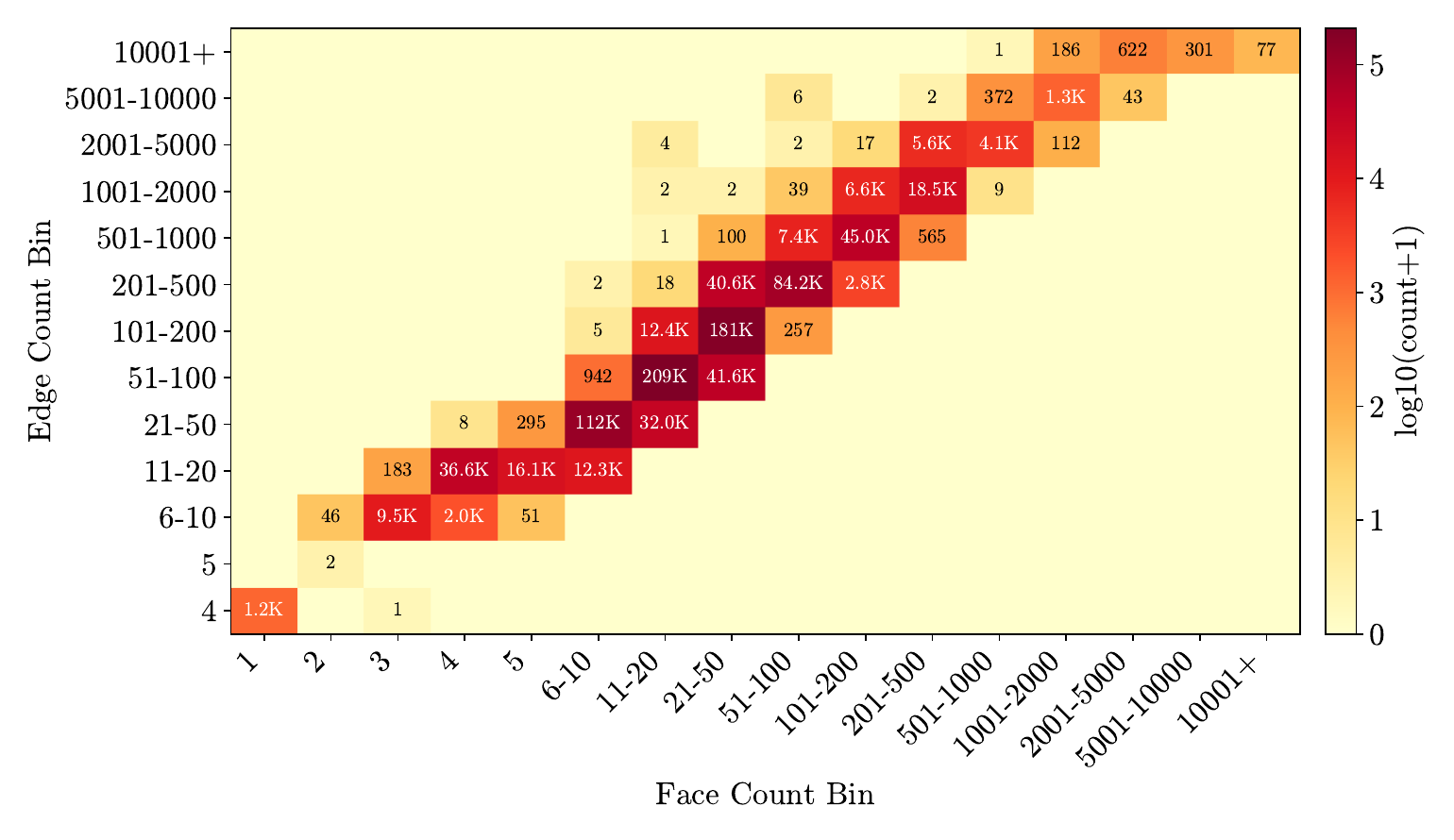}
	\caption{Joint distribution of face count and edge count per part. Color intensity encodes $\log_{10}(\text{count}+1)$; raw counts are annotated in each cell. The distribution concentrates along the diagonal, indicating that the two quantities grow roughly in proportion.}
	\label{fig:face-edge}
\end{figure*}

Figure~\ref{fig:face-edge} presents the joint distribution of face and edge counts using a logarithmic color scale.
The concentration along the diagonal indicates a strong positive relationship between the numbers of faces and edges.

\section{Method Details}
\label{sec:app-method}

This section provides additional architecture details, complete loss definitions, the inference and solver interface, and the implementation settings of \textsc{GeCoNet}.

\subsection{Architecture and Feature Details}
\label{sec:app-architecture}

The implementation sets $r=8$ in Eq.~\eqref{eq:topo-fingerprint}, yielding $\mathbf{t}_i\in\mathbb{R}^{17}$ from eight absolute nonzero-Laplacian components and a normalized nine-bin histogram of edge-adjacent surface types.
The nine bins correspond to planes, cylinders, cones, spheres, tori, elliptical cylinders, elliptical cones, NURBS surfaces, and unknown surfaces.
The nonzero Laplacian modes are ordered by ascending eigenvalue, and if fewer than eight modes are available, the remaining entries are zero-padded.
For a face without edge-adjacent neighbors, the nine-dimensional surface-type histogram is set to the zero vector.
The eigendecomposition is computed using a fixed B-Rep face ordering, and no additional canonicalization is applied to repeated eigenspaces.
The projection matrix $\mathbf{W}_{\mathrm{topo}}$ is initialized to zero so that the fingerprint is introduced gradually without perturbing the initial backbone representation.
Here $\boldsymbol{h}_i$ denotes the normalized nine-bin surface-type histogram of Eq.~\eqref{eq:topo-fingerprint}, and the fingerprint concatenates it with the eight retained Laplacian components.
Each input part is limited to at most $F_{\max}=100$ B-Rep faces.
Part-pair instances containing a part that exceeds this limit are excluded.

\subsubsection{Geometric Features under Independent Local Coordinates}

The two input parts are represented in independent local coordinate systems, and their relative assembly transformation is not available to the model.
Accordingly, geometric descriptors used for matching the two parts are restricted to intrinsic quantities that remain unchanged under independent rigid transformations.

Face centers and representative directions are used only to construct geometric relations between candidate faces within the same part.
Let $\mathbf{p}_i$ and $\widehat{\mathbf{d}}_i$ denote the surface-area centroid and normalized representative direction of face $f_i$ in its local part coordinate system.
For planar and non-analytic faces, $\widehat{\mathbf{d}}_i$ is the oriented surface normal at $\mathbf{p}_i$; for cylindrical, conical, and toroidal faces, it is the analytic axis direction; and for spherical faces, it is the radial direction from the sphere center to $\mathbf{p}_i$.
If no valid direction is available, the corresponding direction-dependent features are set to zero.
For two candidate faces within the same part, we define
\begin{equation}
	\label{eq:intrapart-geometry-app}
	\begin{aligned}
		\Delta\mathbf{p}_{ij}
		&=
		\mathbf{p}_i-\mathbf{p}_j, \\
		\pi_{ij}
		&=
		\Delta\mathbf{p}_{ij}^{\mathsf{T}}
		\widehat{\mathbf{d}}_i, \\
		\delta_{ij}
		&=
		\begin{cases}
			\left\|
			\Delta\mathbf{p}_{ij}
			-
			\pi_{ij}\widehat{\mathbf{d}}_i
			\right\|_2,
			& \chi_i=1, \\
			|\pi_{ij}|,
			& \chi_i=0,
		\end{cases} \\
		\mathbf{u}_{ij}
		&=
		\left[
		\log(\delta_{ij}+\epsilon),
		\widehat{\mathbf{d}}_i^{\mathsf{T}}
		\widehat{\mathbf{d}}_j,
		\log
		\left(
		\|\Delta\mathbf{p}_{ij}\|_2+\epsilon
		\right)
		\right], \\
		\mathbf{b}_{ij}^{\mathrm{self}}
		&=
		\phi_{\mathrm{self}}
		\left(
		\mathbf{u}_{ij}
		\right)
		\in
		\mathbb{R}^{N_h},
	\end{aligned}
\end{equation}
where $\epsilon_{\mathrm{g}}>0$ is a fixed numerical-stability constant used in the logarithmic and ratio features.
The selector $\chi_i$ controls only the definition of $\delta_{ij}$ and is distinct from the surface family used by the type-admissibility mask below.
The resulting multihead bias $\mathbf{b}_{ij}^{\mathrm{self}}$ is applied only to the first self attention layer of each candidate pool.
Because all quantities in Eq.~\eqref{eq:intrapart-geometry-app} are computed within the same part, they remain unchanged under a rigid transformation of that part.
The output layer of $\phi_{\mathrm{self}}$ is initialized to zero so that the initial attention pattern is unaffected by the geometric bias.

For matching between the two parts, each face is represented by a 12-dimensional intrinsic descriptor
\begin{equation}
	\label{eq:intrinsic-face-geometry-app}
	\boldsymbol{\gamma}_i
	=
	\left[
	\boldsymbol{\tau}_i,
	o_i,
	a_i,
	r_i
	\right]
	\in
	\mathbb{R}^{12}.
\end{equation}
where $\boldsymbol{\tau}_i=\operatorname{onehot}(\tau(f_i))\in\{0,1\}^{9}$ encodes the analytic surface type.
The orientation flag $o_i\in\{0,1\}$ encodes the Forward and Reversed B-Rep orientations.
The two input parts are normalized in their local coordinate systems using a shared scale before feature extraction.
The area feature $a_i$ and radius feature $r_i$ are computed from the normalized geometry.
For surfaces with a well-defined analytic radius, $r_i$ stores the normalized radius; otherwise, it is set to zero.

For a candidate pair $(f_{A,i},f_{B,j})$, the invariant pairwise descriptor is defined as
\begin{equation}
	\label{eq:pairwise-geometry-app}
	\begin{aligned}
		\kappa_{ij}
		&=
		\boldsymbol{\tau}_{A,i}^{\mathsf{T}}
		\boldsymbol{\tau}_{B,j}, \\
		\rho_{ij}
		&=
		\frac{
			\min(a_{A,i},a_{B,j})
		}{
			\max(a_{A,i},a_{B,j})+\epsilon
		}, \\
		\boldsymbol{\eta}_{ij}
		&=
		\left[
		\kappa_{ij},
		\rho_{ij},
		|r_{A,i}-r_{B,j}|,
		|o_{A,i}-o_{B,j}|
		\right]
		\in
		\mathbb{R}^{4}, \\
		\mathbf{z}_{ij}
		&=
		\left[
		\boldsymbol{\gamma}_{A,i}
		\mathbin{\|}
		\boldsymbol{\gamma}_{B,j}
		\mathbin{\|}
		\boldsymbol{\eta}_{ij}
		\right]
		\in
		\mathbb{R}^{28}.
	\end{aligned}
\end{equation}
The geometric contribution to the matching logit is produced by a separate multilayer perceptron for each constraint type,
\begin{equation}
	\label{eq:intrinsic-geometric-bias-app}
	b_{ij}^{(t,\mathrm{geo})}
	=
	\beta_t
	\left(
	\mathbf{z}_{ij}
	\right).
\end{equation}
The output layer of each $\beta_t$ is initialized to zero, and the resulting scalar bias is added to the corresponding matching logit at every refinement round.
No center distance, direction dot product, or projected distance is computed between the two parts because these quantities are not comparable across independent local coordinate systems.
The raw intrinsic descriptor $\boldsymbol{\gamma}_i$ is defined in Eq.~\eqref{eq:intrinsic-face-geometry-app}.
The encoder geometric embedding is obtained as
\begin{equation}
	\mathbf{g}_i
	=
	\phi_{\mathrm{geom}}
	\left(
	\boldsymbol{\gamma}_i
	\right)
	\in
	\mathbb{R}^{d_g},
\end{equation}
whereas the relational decoder directly uses $\boldsymbol{\gamma}_i$ to construct the pair descriptor $\mathbf{z}_{ij}$.

\subsubsection{Relational Refinement Guided by Matching Scores}
Let $\mathbf{Q}\in\mathbb{R}^{N_q\times d}$ denote the learnable context queries and let $\mathbf{H}_{AB}=[\bar{\mathbf{H}}_A\mathbin{\|}\bar{\mathbf{H}}_B]$ contain the concatenated valid candidate tokens.
The queries aggregate context from both pools as
\begin{equation}
	\mathbf{C}
	=
	\operatorname{CrossAttn}
	\left(
	\mathbf{Q},
	\mathbf{H}_{AB},
	\mathbf{H}_{AB}
	\right).
\end{equation}
The resulting context is injected into each pool by
\begin{equation}
	\mathbf{H}'_P
	=
	\operatorname{CrossAttn}
	\left(
	\bar{\mathbf{H}}_P,
	\mathbf{C},
	\mathbf{C}
	\right),
	\quad
	P\in\{A,B\}.
\end{equation}
Padding masks are applied in both cross-attention operations.
Each operation is implemented as a standard Transformer block with multi-head cross-attention, residual connections, layer normalization, and a position-wise feed-forward network.
The two blocks do not share parameters with each other: the query-aggregation block and the context-injection block have their own weights.
The context-injection block is applied to both candidate pools with shared weights, so parts $A$ and $B$ are processed by the same function and the architecture treats the two inputs symmetrically at this stage.
Recall that
$\mathcal{T}_{\mathrm{task}}
=
\mathcal{T}
\setminus
\{\textit{distance},\textit{angle}\}$
denotes the five constraint types predicted by the current model.
Each type is predicted by an independent binary matching head, and the corresponding admissibility mask is applied to the matching logits at every refinement round.
Let $\widetilde{M}_{ij}^{(t,\ell)}$ denote the masked matching logit for type $t$ at refinement round $\ell$.
Unless otherwise stated, we write
\begin{equation}
	\widetilde{M}_{ij}^{(t)}
	\triangleq
	\widetilde{M}_{ij}^{(t,L_c)}
\end{equation}
for the final-round masked logit used by the training loss and inference procedure.

Starting from the second refinement round, the largest matching probability from the preceding round is projected into a multihead attention bias,
\begin{equation}
	\label{eq:score-guided-refinement-app}
	\begin{aligned}
		\omega_{ij}^{(\ell)}
		&=
		\max_{t\in\mathcal{T}_{\mathrm{task}}}
		\sigma
		\left(
		\operatorname{sg}
		\left[
		\widetilde{M}_{ij}^{(t,\ell-1)}
		\right]
		\right), \\
		\mathbf{b}_{ij}^{(\ell)}
		&=
		\mathbf{W}_{\mathrm{score}}
		\omega_{ij}^{(\ell)}
		\in
		\mathbb{R}^{N_h},
		\quad
		\ell=2,\ldots,L_c,
	\end{aligned}
\end{equation}
where $\sigma$ is the sigmoid function, $\operatorname{sg}$ denotes the stop gradient operation, and $L_c$ is the number of score-guided cross-attention rounds.
Only the five type-matching logits contribute to this refinement signal, while the alignment logit is excluded.
The projection satisfies $\mathbf{W}_{\mathrm{score}}\in\mathbb{R}^{N_h\times 1}$ and is shared across refinement rounds.
At each score-guided refinement round, the $h$-th component of $\mathbf{b}_{ij}^{(\ell)}$ is added to the query--key score associated with candidate pair $(i,j)$ in attention head $h$.
Padding masks are applied before the attention softmax.

The admissible surface type combinations used by the five matching heads are summarized in Table~\ref{tab:admissible-types}.
\begin{table}[t]
	\centering
	\small
	\begin{tabular}{@{}p{0.24\columnwidth}p{0.68\columnwidth}@{}}
		\toprule
		\textbf{Constraint Type}
		&
		\textbf{Admissible Surface Combinations}
		\\
		\midrule
		Coincident
		&
		Plane with plane, plane with cylinder, and pairs within $\mathcal{R}_{\mathrm{mask}}$
		\\
		Concentric
		&
		Pairs within $\mathcal{R}_{\mathrm{mask}}$
		\\
		Tangent
		&
		All combinations except plane with plane
		\\
		Parallel
		&
		Plane with plane and cylinder with cylinder
		\\
		Perpendicular
		&
		Plane with plane, cylinder with cylinder, and cone with cone
		\\
		\bottomrule
	\end{tabular}
	\caption{Admissible surface type combinations used by the five constraint prediction heads.}
	\label{tab:admissible-types}
\end{table}
For the admissibility mask, let $\mathcal{R}_{\mathrm{mask}}$ contain cylindrical, conical, spherical, and toroidal surfaces.
Elliptical cylinders and elliptical cones are mapped to their circular counterparts before the mask is applied.
The admissibility sets are symmetric with respect to the two input parts and treat each surface-type combination as unordered.
For every constraint type $t\in\mathcal{T}_{\mathrm{task}}$ and surface types $s_1$ and $s_2$,
\begin{equation}
	(s_1,s_2)\in\mathcal{A}_t
	\Longleftrightarrow
	(s_2,s_1)\in\mathcal{A}_t.
\end{equation}
Thus, swapping $P_A$ and $P_B$ does not change whether a surface-type combination is admissible.

\begin{table}[t]
	\centering
	\begin{tabular}{llr}
		\toprule
		\textbf{Symbol} & \textbf{Description} & \textbf{Value} \\
		\midrule
		\multicolumn{3}{l}{\textit{Architecture}} \\
		$d$     & Embedding dimension          & 256 \\
		$L_g$   & Gated message-passing hops   & 3 \\
		$L_s$   & Self-attention layers        & 4 \\
		$L_c$   & Refinement rounds            & 3 \\
		$N_q$   & Context queries              & 16 \\
		$N_h$   & Attention heads              & 8 \\
		$K$     & Proposal budget              & 30 \\
		\midrule
		\multicolumn{3}{l}{
			\textit{Loss (Eq.~\ref{eq:total-loss-main})}
		} \\
		$w_{\mathrm{prop}}$
		& Proposal weight               & 1.0 \\
		$w_{\mathrm{cstr}}$
		& Constraint weight             & 10.0 \\
		$w_{\mathrm{ali}}$
		& Alignment-loss weight         & 1.0 \\
		$w_{\mathrm{pos}}$
		& Proposal positive weight      & 10.0 \\
		$w_{\mathrm{neg}}$
		& Negative loss multiplier      & 0.5 \\
		$\gamma_{\mathrm{foc}}$
		& Focal exponent                & 2.0 \\
		\midrule
		\multicolumn{3}{l}{\textit{Optimization}} \\
		---  & Optimizer                     & AdamW \\
		---  & Learning rate                 & $1\times10^{-4}$ \\
		---  & Batch size                    & 256 \\
		--- & Weight decay               & $1\times10^{-5}$ \\
		--- & LR schedule                   & cosine \\
		--- & Training epochs               & 2000 \\
		--- & Model selection               & best CoverAcc \\
		\bottomrule
	\end{tabular}
	\caption{Hyperparameters of \textsc{GeCoNet}.}
	\label{tab:train-params}
\end{table}

\subsection{Loss Formulation Details}
\label{sec:app-loss}

Following Eq.~\eqref{eq:total-loss-main}, we provide the complete definitions of the proposal, constraint, and alignment losses.
The normalization of each term is specified below.
Padded candidate slots are excluded throughout, and geometrically inadmissible pairs are excluded from the type-matching loss.

\subsubsection{Proposal Loss.}
The proposal loss supervises whether each face participates in any equivalent face pair defined by the training annotations.
Let $\mathcal{F}=\mathcal{F}_A\uplus\mathcal{F}_B$ denote the faces of the two input parts, and let $s_i$ be the proposal logit of face $f_i\in\mathcal{F}$.
Before applying Top-$K$, we set $y_i^{\mathrm{prop}}=1$ if $f_i$ appears in at least one annotated equivalent face pair and $y_i^{\mathrm{prop}}=0$ otherwise.
Because positive proposal faces form only a small fraction of all faces, we use a positive-weighted binary cross-entropy,
\begin{equation}
	\label{eq:proposal-loss-app}
	\begin{aligned}
		p_i^{\mathrm{prop}}
		&=
		\sigma(s_i), \\
		\mathcal{L}_{\mathrm{prop}}
		&=
		-\frac{1}{|\mathcal{F}|}
		\sum_{f_i\in\mathcal{F}}
		\Big[
		w_{\mathrm{pos}}y_i^{\mathrm{prop}}
		\log p_i^{\mathrm{prop}}
		\\
		&\qquad\qquad
		+
		\left(1-y_i^{\mathrm{prop}}\right)
		\log\left(1-p_i^{\mathrm{prop}}\right)
		\Big].
	\end{aligned}
\end{equation}
where $p_i^{\mathrm{prop}}$ is the predicted proposal probability and $w_{\mathrm{pos}}$ increases the contribution of constraint-participating faces.
This loss trains the proposal head to retain likely participating faces before relational decoding.

\subsubsection{Constraint Loss.}
For each constraint type $t\in\mathcal{T}_{\mathrm{task}}$, let $\mathcal{V}_t$ denote the valid candidate pairs after excluding padded and geometrically inadmissible positions.
The positive set $\mathcal{P}_t$ contains every equivalent face pair of a type-$t$ ground-truth constraint that survives in the two Top-$K$ candidate pools.
The negative set is defined as $\mathcal{N}_t=\mathcal{V}_t\setminus\mathcal{P}_t$.
Equivalent face pairs that do not survive the Top-$K$ proposal or the admissibility mask lie outside $\mathcal{V}_t$ and therefore receive no loss.
The predicted probability of a valid pair is
\begin{equation}
	\label{eq:matching-probability-app}
	p_{ij}^{(t)}
	=
	\sigma
	\left(
	\widetilde{M}_{ij}^{(t)}
	\right),
	\quad
	(i,j)\in\mathcal{V}_t.
\end{equation}
The positive loss encourages every annotated positive face pair to receive a high matching probability,
\begin{equation}
	\label{eq:positive-constraint-loss-app}
	\mathcal{L}_{\mathrm{pos}}^{(t)}
	=
	-\frac{1}{\max(1,|\mathcal{P}_t|)}
	\sum_{(i,j)\in\mathcal{P}_t}
	\log p_{ij}^{(t)}.
\end{equation}
To suppress false positives, the negative loss assigns larger weights to non-constraint pairs that receive high matching probabilities,
\begin{equation}
	\label{eq:negative-constraint-loss-app}
	\mathcal{L}_{\mathrm{neg}}^{(t)}
	=
	-\frac{1}{\max(1,|\mathcal{N}_t|)}
	\sum_{(i,j)\in\mathcal{N}_t}
	\left(
	p_{ij}^{(t)}
	\right)^{\gamma_{\mathrm{foc}}}
	\log
	\left(
	1-p_{ij}^{(t)}
	\right),
\end{equation}
where $\gamma_{\mathrm{foc}}$ is the focal exponent.
The complete constraint loss is averaged over the five prediction heads,
\begin{equation}
	\label{eq:constraint-loss-app}
	\mathcal{L}_{\mathrm{cstr}}
	=
	\frac{1}{
		|\mathcal{T}_{\mathrm{task}}|
	}
	\sum_{t\in\mathcal{T}_{\mathrm{task}}}
	\left(
	\mathcal{L}_{\mathrm{pos}}^{(t)}
	+
	w_{\mathrm{neg}}
	\mathcal{L}_{\mathrm{neg}}^{(t)}
	\right),
\end{equation}
where $w_{\mathrm{neg}}$ controls the contribution of negative candidate pairs.
With the convention that an empty sum is zero, either loss term evaluates to zero when its corresponding set is empty.

\subsubsection{Alignment Loss.}
Let $\mathcal{P}_{\mathrm{ali}}$ denote the set of ground-truth positive face pairs retained in the candidate pools.
For each $(i,j)\in\mathcal{P}_{\mathrm{ali}}$, let $y_{ij}^{\mathrm{ali}}\in\{0,1\}$ be the binary alignment target, where $0$ and $1$ denote \textsc{Aligned} and \textsc{Anti-Aligned}, respectively.
Consistent with Eq.~\eqref{eq:ali-logit}, the predicted \textsc{Anti-Aligned} probability is
\begin{equation}
	\label{eq:alignment-probability-app}
	p_{ij}^{\mathrm{ali}}
	=
	\sigma(D_{ij}).
\end{equation}
The alignment loss is the binary cross-entropy over all retained positive face pairs,
\begin{equation}
	\label{eq:alignment-loss-app}
	\begin{aligned}
		\mathcal{L}_{\mathrm{ali}}
		&=
		-\frac{1}{\max(1,|\mathcal{P}_{\mathrm{ali}}|)}
		\sum_{(i,j)\in\mathcal{P}_{\mathrm{ali}}}
		\Bigl[
		y_{ij}^{\mathrm{ali}}
		\log p_{ij}^{\mathrm{ali}}
		\\
		&\qquad\qquad
		+
		(1-y_{ij}^{\mathrm{ali}})
		\log(1-p_{ij}^{\mathrm{ali}})
		\Bigr].
	\end{aligned}
\end{equation}
The type-shared alignment head is supervised on positive pairs from all five task types.
Negative candidate pairs receive no alignment loss because they do not represent annotated constraint instances.
With the convention that an empty sum is zero, $\mathcal{L}_{\mathrm{ali}}=0$ when $\mathcal{P}_{\mathrm{ali}}$ is empty.

The three losses are combined according to Eq.~\eqref{eq:total-loss-main},
and their weights are reported in Table~\ref{tab:train-params} together
with the architecture hyperparameters.

\subsection{Constraint-Set Selection for GCS}
\label{sec:app-solver}

Following the inference procedure in the main text, all non-null predictions and their confidence scores form the candidate constraint set $\hat{\mathcal{C}}$.
Because $\hat{\mathcal{C}}$ may contain redundant, equivalent, or mutually incompatible constraints, a subset-selection solver selects a geometrically consistent subset $\hat{\mathcal{C}}_{\mathrm{sol}}\subseteq\hat{\mathcal{C}}$ for GCS-based assembly.
The solver evaluates candidate subsets using geometric-consistency checks and returns the highest-scoring feasible subset.

\begin{table*}[t]
	\centering
	\begin{tabular}{
			@{\extracolsep{\fill}}lccccccc@{}
		}
		\toprule
		&
		&
		\multicolumn{1}{c}{\textbf{Candidate}}
		&
		\multicolumn{5}{c}{
			\textbf{Metrics} (\%)
		}
		\\
		\cmidrule(lr){3-3}
		\cmidrule(l){4-8}
		\textbf{Model}
		&
		$\boldsymbol{K}$
		&
		\textbf{Surv.@$\boldsymbol{K}$}
		&
		\textbf{P}
		&
		\textbf{R}
		&
		\textbf{micro-F1}
		&
		\textbf{macro-F1}
		&
		\textbf{CoverAcc}
		\\
		\midrule
		
		\multirow{7}{*}{\textsc{GeCoNet} + AAGNet}
		& 5  & 49.2 & \textbf{26.06} & 25.11 & 25.58 & 20.52 & 10.49 \\
		& 10 & 75.4 & 21.77 & 51.55 & \textbf{30.61} & 31.19 & 31.27 \\
		& 15 & 88.4 & 20.03 & 64.43 & 30.56 & 33.85 & 44.54 \\
		& 20 & 94.8 & 18.55 & 69.72 & 29.30 & 34.08 & 50.04 \\
		& 25 & 97.8 & 17.93 & 72.16 & 28.73 & \textbf{34.20} & 53.20 \\
		& 30 & 99.2 & 17.73 & 73.02 & 28.53 & 34.19 & 54.48 \\
		& 35 & 99.7 & 17.52 & \textbf{73.13} & 28.27 & 34.01 & \textbf{54.78} \\
		\bottomrule
	\end{tabular}
	\caption{
		Sensitivity to the inference-time proposal budget $K$ for
		\textsc{GeCoNet} with AAGNet.
		Surv.@$K$ is the constraint-level proposal survival rate;
		all other metrics use TFA matching at $\theta=0.7$.
		The same $K=30$ checkpoint is used throughout, and $K=30$ is the budget used in the main experiments.
		For each metric column, the best value across budgets is shown in \textbf{bold}; note that no single budget is best on all metrics.
	}
	\label{tab:topk_sweep_full}
\end{table*}

\section{Experimental Details and Additional Results}
\label{sec:app-experiments}

This section provides the formal evaluation protocol, proposal-budget sensitivity, input-complexity analysis, and additional qualitative examples using the same data split and evaluation settings as the main experiments.

\subsection{Evaluation Metrics}
\label{sec:app-metrics}

We evaluate each predicted constraint by its type, participating face pair, and alignment attribute.
Let $\mathcal{C}_b^{*}$ and $\widehat{\mathcal{C}}_b$ denote the ground-truth and predicted constraint sets for test instance $b$, respectively.

\subsubsection{Matching Protocol.}
Each ground-truth constraint $c\in\mathcal{C}_b^{*}$ is represented by its type $t_c$, its referenced faces $(f_{A,c},f_{B,c})$, and its native alignment attribute.

\paragraph{Construction of Equivalent Face Pairs.}
We define a constraint-type-agnostic equivalence relation on the faces of each part: two axial faces are equivalent if coaxial, and two planar faces are equivalent if coplanar, tested by exact comparison of their analytic surface parameters without geometric tolerance; faces of different surface categories are never equivalent.
Let $E(f)$ denote the equivalence class of face $f$ within its part.
For each equivalent face pair, let $d_c(f_A,f_B)$ denote the native alignment attribute after accounting for the orientations of $f_A$ and $f_B$ relative to the referenced faces.
We define the equivalent face-pair and alignment set as
\begin{equation}
	\label{eq:equivalence-set}
	\begin{aligned}
		\widetilde{\mathcal{Q}}_c
		=
		&\bigl\{(f_A,f_B,d_c(f_A,f_B))\ \big|\;
		f_A\in E(f_{A,c}),\\[-2pt]	&\;
		f_B\in E(f_{B,c}),	
		\bigl(\tau(f_A),\tau(f_B)\bigr)
		\in\mathcal{A}_{t_c}
		\bigr\}.
	\end{aligned}
\end{equation}
Here, $\tau(f)$ denotes the analytic surface type of face $f$.
The corresponding face-pair set is the projection
\begin{equation}
	\mathcal{Q}_c
	=
	\left\{
	(f_A,f_B)
	\;\middle|\;
	\exists d:\,(f_A,f_B,d)\in\widetilde{\mathcal{Q}}_c
	\right\}.
\end{equation}
For \emph{parallel} and \emph{perpendicular}, coplanarity is stricter than the purely orientational requirement, making $\mathcal{Q}_c$ conservative and the reported metrics a lower bound.

A prediction $\hat{c}\in\widehat{\mathcal{C}}_b$ matches $c$ under the type and face criterion if
\begin{equation}
	\label{eq:type-face-match-app}
	\hat{c}\sim_{\mathrm{TF}}c
	\quad\Longleftrightarrow\quad
	\hat{t}_{\hat{c}}=t_c
	\ \land\
	\left(
	\hat{f}_{A,\hat{c}},
	\hat{f}_{B,\hat{c}}
	\right)
	\in\mathcal{Q}_c.
\end{equation}
Under the type, face, and alignment criterion, a match additionally requires the alignment attribute associated with that equivalent face pair,
\begin{equation}
	\label{eq:type-face-alignment-match-app}
	\hat{c}\sim_{\mathrm{TFA}}c
	\quad\Longleftrightarrow\quad
	\hat{t}_{\hat{c}}=t_c
	\ \land\
	\left(
	\hat{f}_{A,\hat{c}},
	\hat{f}_{B,\hat{c}},
	\hat{d}_{\hat{c}}
	\right)
	\in\widetilde{\mathcal{Q}}_c.
\end{equation}
Predictions and ground-truth constraints are matched one to one, so each prediction can account for at most one ground-truth constraint and each ground-truth constraint can be recovered at most once.
Unmatched predictions are counted as false positives, while unmatched ground-truth constraints are counted as false negatives.
Unless otherwise stated, the reported metrics use the stricter type, face, and alignment criterion in Eq.~\eqref{eq:type-face-alignment-match-app}, denoted TFA.
The type and face criterion of Eq.~\eqref{eq:type-face-match-app} is used only where it is explicitly labeled TF.

\subsubsection{Precision, Recall, and F1.}
For each constraint type $t\in\mathcal{T}_{\mathrm{task}}$, let $\mathrm{TP}_t$, $\mathrm{FP}_t$, and $\mathrm{FN}_t$ denote the numbers of true positives, false positives, and false negatives over the complete test set.
The per-type metrics are
\begin{equation}
	\label{eq:per-type-prf-app}
	\begin{aligned}
		P_t
		&=
		\frac{\mathrm{TP}_t}
		{\mathrm{TP}_t+\mathrm{FP}_t+\epsilon},
		\\
		R_t
		&=
		\frac{\mathrm{TP}_t}
		{\mathrm{TP}_t+\mathrm{FN}_t+\epsilon},
		\\
		F_{1,t}
		&=
		\frac{2P_tR_t}
		{P_t+R_t+\epsilon},
	\end{aligned}
\end{equation}
where $\epsilon$ prevents division by zero.
Under this convention, a constraint type with no predictions and no ground-truth instances in the test set receives $P_t=R_t=F_{1,t}=0$.

Micro precision and recall aggregate the counts over all five constraint types,
\begin{equation}
	\label{eq:micro-pr-app}
	\begin{aligned}
		P_{\mathrm{micro}}
		&=
		\frac{\sum_t\mathrm{TP}_t}
		{\sum_t(\mathrm{TP}_t+\mathrm{FP}_t)+\epsilon},
		\\
		R_{\mathrm{micro}}
		&=
		\frac{\sum_t\mathrm{TP}_t}
		{\sum_t(\mathrm{TP}_t+\mathrm{FN}_t)+\epsilon}.
	\end{aligned}
\end{equation}
Let $\mathcal{B}$ denote the set of evaluated part-pair instances, each containing at least one ground-truth constraint, and let $P_b$ and $R_b$ denote the precision and recall computed within instance $b$ alone under TFA matching, aggregated over all five constraint types.
The micro-F1 and assembly-macro F1 (macro-F1) scores are
\begin{equation}
	\label{eq:micro-macro-f1-app}
	\begin{aligned}
		F_{1,\mathrm{micro}}
		&=
		\frac{
			2P_{\mathrm{micro}}R_{\mathrm{micro}}
		}{
			P_{\mathrm{micro}}+R_{\mathrm{micro}}+\epsilon
		},
		\\
		F_{1,\mathrm{macro}}
		&=
		\frac{1}{|\mathcal{B}|}
		\sum_{b\in\mathcal{B}}
		\frac{
			2P_bR_b
		}{
			P_b+R_b+\epsilon
		}.
	\end{aligned}
\end{equation}
Micro-F1 aggregates all matched constraints globally, whereas assembly-macro F1 gives each evaluated part-pair instance equal weight.

\subsubsection{Coverage Accuracy.}
Let $\mathcal{B}$ denote the set of evaluated test instances, each containing at least one ground-truth constraint, and let $\mathrm{TP}_{b}^{(q)}$ be the number of ground-truth constraints recovered under matching criterion $q$.
Coverage accuracy is defined as
\begin{equation}
	\label{eq:coveracc-app}
	\operatorname{CoverAcc}_{q}
	=
	\frac{1}{|\mathcal{B}|}
	\sum_{b\in\mathcal{B}}
	\mathbb{1}
	\left[
	\mathrm{TP}_{b}^{(q)}
	=
	|\mathcal{C}_{b}^{*}|
	\right],
\end{equation}
where $q\in\{\mathrm{TF},\mathrm{TFA}\}$, $\mathrm{TF}$ denotes matching by constraint type and face pair, while $\mathrm{TFA}$ additionally requires the alignment attribute to be correct.
Thus, $\operatorname{CoverAcc}_{\mathrm{TF}}$ measures complete recovery of the reference constraints without considering alignment, whereas $\operatorname{CoverAcc}_{\mathrm{TFA}}$ applies the stricter type, face, and alignment criterion.
CoverAcc does not penalize unmatched predictions directly, so it is reported together with precision and F1 to reflect false-positive behavior.

\paragraph{Constraint Accuracy at $N$.}
For each test instance $b$ and constraint type $t$, we rank all valid candidate face pairs in descending order of their masked matching scores.
Each ranked candidate, together with its type and predicted alignment attribute, forms a candidate constraint prediction $\hat{c}$.
Let $\mathcal{R}_{b,t}^{N}$ denote the top $N$ candidate constraint predictions of type $t$ for test instance $b$, before applying the prediction threshold.
Constraint accuracy at $N$ is defined as
\begin{equation}
	\label{eq:can-app}
	\begin{aligned}
		\operatorname{CA@}N
		&=
		\frac{1}{
			\sum_{b\in\mathcal{B}}
			|\mathcal{C}_b^{*}|
		}
		\sum_{b\in\mathcal{B}}
		\sum_{c\in\mathcal{C}_b^{*}}
		\\[-2pt]
		&\quad
		\mathbb{1}
		\left[
		\exists\,\hat{c}
		\in
		\mathcal{R}_{b,t_c}^{N}
		\ \text{s.t.}\
		\hat{c}
		\sim_{\mathrm{TFA}}
		c
		\right].
	\end{aligned}
\end{equation}
A ground-truth constraint is counted as correct only if at least one of the top $N$ candidates simultaneously matches its constraint type, an equivalent face pair, and its alignment attribute.
Unlike thresholded precision, recall, and F1, $\operatorname{CA@}N$ evaluates the ranking quality of the matching scores before the prediction threshold is applied.
We report $\operatorname{CA@}3$ by setting $N=3$.

\begin{table*}[t]
	\centering
	\begin{tabular}{@{}lccccccccc@{}}
		\toprule
		\textbf{Model}
		&
		\multicolumn{7}{c}{$\boldsymbol{K}$}
		&
		$\boldsymbol{\Delta_{30\to35}}$
		&
		$\boldsymbol{K^\star}$
		\\
		\cmidrule(lr){2-8}
		& 5 & 10 & 15 & 20 & 25 & 30 & 35 & & \\
		\midrule
		
		\textsc{GeCoNet} + JoinABLe
		& 12.41
		& 23.06
		& 38.32
		& 44.75
		& 47.93
		& 47.82
		& \textbf{47.99}
		& $+0.17$
		& 25
		\\
		
		\textsc{GeCoNet} + UV-Net
		& 6.45
		& 31.06
		& 44.67
		& 50.77
		& 53.12
		& 53.63
		& \textbf{54.12}
		& $+0.49$
		& 25
		\\
		
		\textsc{GeCoNet} + BRepNet
		& 7.47
		& 22.65
		& 34.64
		& 43.22
		& 47.99
		& 49.32
		& \textbf{49.56}
		& $+0.24$
		& 30
		\\
		
		\textsc{GeCoNet} + BRT
		& 14.55
		& 31.87
		& 43.00
		& 47.53
		& 48.81
		& 49.15
		& \textbf{49.32}
		& $+0.17$
		& 25
		\\
		
		\textsc{GeCoNet} + HCADNet
		& 14.32
		& 37.04
		& 46.55
		& 50.83
		& 51.94
		& \textbf{52.69}
		& \textbf{52.69}
		& $+0.00$
		& 25
		\\
		
		\textsc{GeCoNet} + AAGNet
		& 10.49
		& 31.27
		& 44.54
		& 50.04
		& 53.20
		& 54.48
		& \textbf{54.78}
		& $+0.30$
		& 30
		\\
		
		\bottomrule
	\end{tabular}
	
	\caption{
		TFA CoverAcc at $\theta=0.7$ across inference-time proposal budgets.
		$\Delta_{30\to35}
		=
		\mathrm{CoverAcc}(35)
		-
		\mathrm{CoverAcc}(30)$
		is the percentage-point change from $K=30$ to $K=35$.
		$K^\star$ is the smallest budget within one percentage point of the best TFA CoverAcc for each backbone.
		Row-best values are shown in \textbf{bold}.
	}
	\label{tab:topk_sweep_cover}
\end{table*}

\begin{table*}[t]
	\centering
	\begin{tabular}{@{}l r ccccc@{}}
		\toprule
		\textbf{Complexity Group}
		&
		\textbf{Instance Share}
		&
		\textbf{Surv.@30}
		&
		\textbf{F1$_{\mathrm{micro}}$}
		&
		\textbf{F1$_{\mathrm{macro}}$}
		&
		\textbf{CoverAcc}
		&
		\textbf{CA@3}
		\\
		\midrule
		\multicolumn{7}{@{}l}{\textit{Total face count}} \\
		Q1, lowest & 27.4\% & 100.00 & 40.60 & 47.31 & 68.38 & 61.37 \\
		Q2 & 23.3\% & 100.00 & 27.75 & 32.35 & 53.93 & 44.24 \\
		Q3 & 25.3\% & 99.92 & 25.74 & 29.69 & 53.55 & 42.91 \\
		Q4, highest & 24.0\% & 96.91 & 22.52 & 25.75 & 40.14 & 31.26 \\
		\midrule
		\multicolumn{7}{@{}l}{\textit{Number of ground-truth constraints}} \\
		1 constraint & 12.2\% & 97.91 & 9.32 & 13.54 & 49.13 & 35.54 \\
		2 constraints & 77.0\% & 99.47 & 32.81 & 38.53 & 58.48 & 51.39 \\
		$\geq 3$ constraints & 10.8\% & 98.55 & 25.17 & 26.66 & 32.02 & 14.62 \\
		\bottomrule
	\end{tabular}
	\caption{
		Performance across different levels of input complexity.
		Face-count groups correspond to total-face-count intervals
		6--29, 30--38, 39--49, and 50--96, respectively.
		Surv.@30 denotes constraint-level proposal survival at $K=30$.
		F1 and CoverAcc use TFA matching at $\theta=0.7$, whereas CA@3
		uses TFA matching without thresholding.
		Instance shares and performance metrics are reported as percentages.
	}
	\label{tab:input-complexity}
\end{table*}

\subsection{Compared Methods}
\label{sec:app-compared-methods}

Because existing methods do not directly predict primitive geometric constraints between two unposed B-Rep parts, we construct geometry baselines and controlled learning baselines for comparison.
All methods use the same five constraint types, data split, matching protocol, and validation based threshold selection.

\subsubsection{Geometry Baselines.}
\begin{itemize}
	\item \textbf{Geometry compatible random.}
	This baseline randomly scores face pairs that satisfy the surface type admissibility rules of each constraint type.
	
	\item \textbf{Surface type heuristic.}
	This baseline ranks face pairs using manually defined associations between analytic surface types and constraint types.
	
	\item \textbf{Frequency prior.}
	This baseline scores each constraint type and surface type combination using its empirical frequency in the training set.
	
	\item \textbf{Geometric $k$-NN.}
	This baseline classifies each face pair using the nearest training examples in the intrinsic geometric feature space.
\end{itemize}

\subsubsection{Learning Baselines.}
\begin{itemize}
	\item \textbf{Dense geometric MLP.}
	This baseline independently classifies all face pairs using only their intrinsic geometric descriptors.
	
	\item \textbf{Dense AAGNet MLP.}
	This baseline independently classifies all face pairs using the face embeddings produced by AAGNet~\cite{Wu2024AAGNet}.
	
	\item \textbf{Top-$K$ pairwise classifier.}
	This baseline uses the same encoder and face proposal as \textsc{GeCoNet}, but replaces the relational decoder with an independent pairwise MLP.
	
	\item \textbf{Adapted JoinABLe.}
	This baseline adapts JoinABLe~\cite{Willis2022Joinable} to predict the five primitive constraint types between B-Rep face pairs.
\end{itemize}

\subsection{Sensitivity to the Face Proposal Budget}
\label{sec:app-topk}
\subsubsection{Encoder Variants and Oracle Proposal.}
\begin{itemize}
	\item \textbf{B-Rep encoder variants.}
	We combine the same \textsc{GeCoNet} architecture with UV-Net~\cite{Jayaraman2021UvNet}, BRepNet~\cite{Lambourne2021BrepNET}, BRT~\cite{Zou2025Bringing}, HCADNet~\cite{Colligan2022Hierarchical}, JoinABLe~\cite{Willis2022Joinable}, and AAGNet~\cite{Wu2024AAGNet}.
	
	\item \textbf{Oracle proposal.}
	This diagnostic variant ensures that all ground-truth participating faces enter the candidate pools without revealing their pairings or constraint types.
\end{itemize}

We vary the inference-time proposal budget over
$K\in\{5,10,15,20,25,30,35\}$ while reusing the checkpoint trained
with $K=30$.
Surv.@$K$ is the fraction of ground-truth constraints for which at
least one equivalent face pair remains in the candidate pools and
therefore represents the proposal-stage recall ceiling.

As shown in Tables~\ref{tab:topk_sweep_full}
and~\ref{tab:topk_sweep_cover}, increasing $K$ mainly improves
Surv.@$K$, recall, and TFA CoverAcc for $K\leq20$, with substantially
smaller gains beyond $K=25$.
At $K=30$, AAGNet retains 99.2\% of the ground-truth constraints and
achieves 54.48\% CoverAcc; increasing $K$ to 35 raises CoverAcc by only
0.30 points.
Across all six encoders, the corresponding gain is at most 0.49 points.

Larger candidate pools introduce more negative pairs and increase the
decoding grid to $K^2$.
We therefore select $K=30$ on the validation set using recall and
CoverAcc and apply it uniformly to all methods.
For AAGNet, compared with the micro-F1-optimal $K=10$, this choice
reduces micro-F1 by 2.08 points but improves CoverAcc by 23.21 points,
favoring complete constraint-set recovery while preserving a common
evaluation budget.

\begin{figure*}[t]
	\centering
	\includegraphics[width=\textwidth]{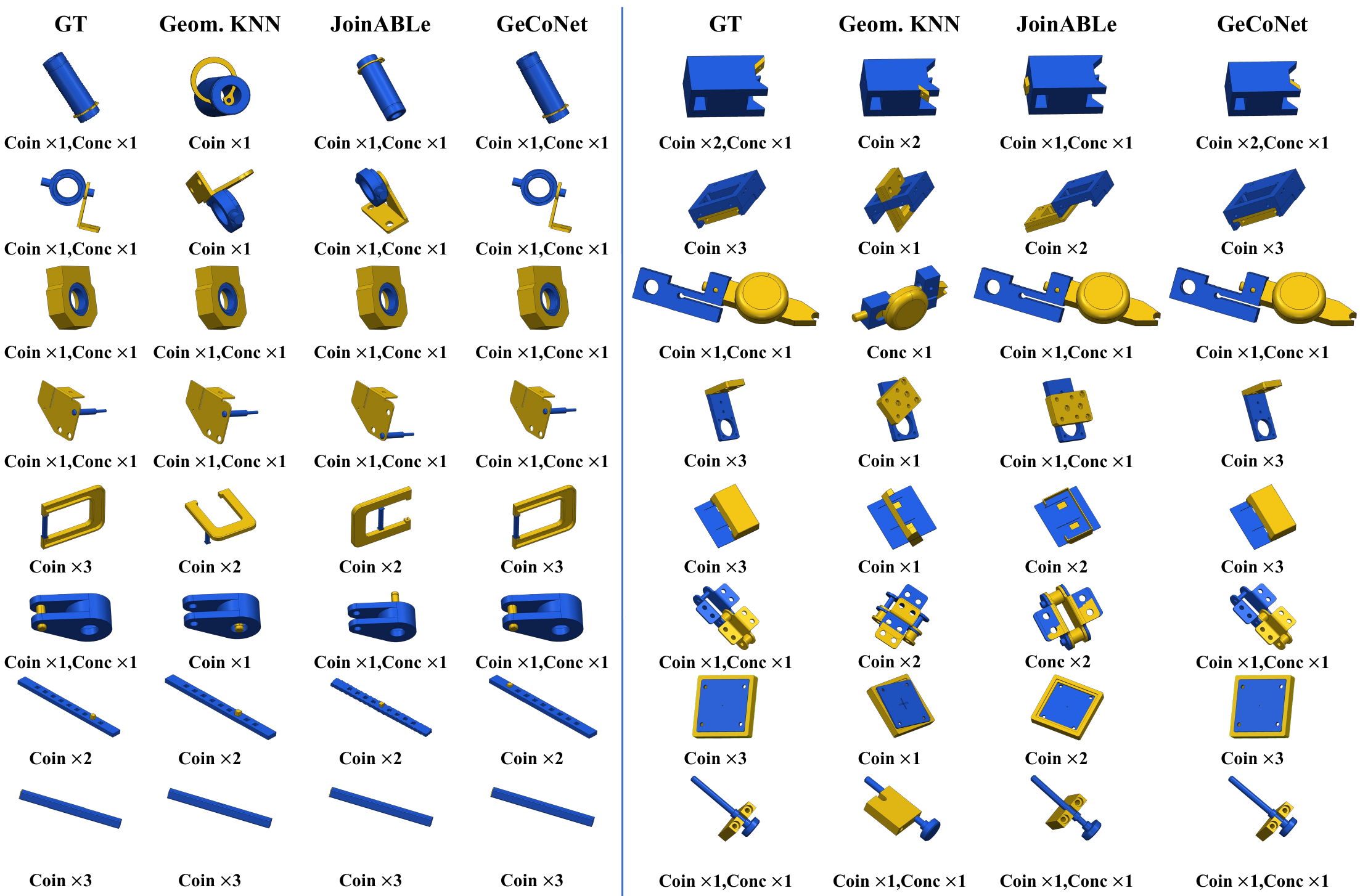}
	\caption{
		Qualitative assemblies obtained from ground-truth constraints and
		predictions by geometric $k$-NN, JoinABLe, and \textsc{GeCoNet}.
		Labels beneath each result report the applied constraint types and counts.
	}
	\label{fig:assembly-comparison}
\end{figure*}
\subsection{Performance across Input Complexity}
\label{sec:app-input-complexity}

We analyze input complexity without retraining the model.
Test instances are grouped by the total face count of the two parts,
\begin{equation}
	\label{eq:total-face-count-app}
	n_b^{\mathrm{face}}
	=
	|\mathcal{F}_{A,b}|
	+
	|\mathcal{F}_{B,b}|,
\end{equation}
and by whether they contain one, two, or at least three ground-truth constraints.
The face-count groups are defined by the quartiles of
$n_b^{\mathrm{face}}$.
Surv.@30 measures constraint-level proposal survival, while the
remaining metrics evaluate the complete prediction pipeline.

From the lowest to the highest face-count quartile, Surv.@30 decreases
from 100.00\% to 96.91\%, whereas micro-F1 drops from 40.60\% to
22.52\% and CoverAcc from 68.38\% to 40.14\%.
The relatively stable proposal survival suggests that the degradation
mainly occurs after candidate selection, where more geometrically
similar face pairs must be distinguished.

Single-constraint instances obtain 9.32\% micro-F1 but 49.13\%
CoverAcc, compared with 32.81\% micro-F1 for two-constraint instances.
Because CoverAcc does not penalize additional predictions, this gap is
consistent with a stronger false-positive penalty on single-constraint
instances.
It also exposes a limitation of independent thresholding: the model
does not explicitly estimate the constraint-set cardinality, motivating
joint or cardinality-aware subset selection.

\subsection{Assembly Results from Predicted Constraints}
\label{sec:app-assembly-results}

To examine whether the predicted primitive constraints can support downstream CAD assembly, we apply the constraint sets produced by different methods to the same geometric constraint solver.
For each test instance, part $P_A$ is fixed as the reference part, while the pose of $P_B$ is optimized from the same initial configuration using identical solver settings.
The models do not observe the ground-truth relative pose during constraint prediction.

Figure~\ref{fig:assembly-comparison} compares assemblies obtained from the ground-truth constraints and from constraints predicted by geometric $k$-NN, JoinABLe, and \textsc{GeCoNet}.
The labels beneath each result report the applied constraint types and counts.
These examples qualitatively illustrate how differences in the predicted constraint sets affect the resulting assemblies.
Because multiple constraint sets may describe geometrically equivalent assemblies, visual agreement with the reference configuration does not require exact recovery of the designer-authored constraint set.

\end{document}